\pdfoutput=1
\documentclass[10pt,letterpaper]{article}

\usepackage[margin=1.0in, headheight=20pt]{geometry}
\usepackage[utf8]{inputenc}
\usepackage[T1]{fontenc}
\usepackage{lmodern}
\input{t1lmr.fd}
\input{t1lmss.fd}
\DeclareFontShape{T1}{lmr}{bx}{sc}{<->ssub*lmr/bx/n}{}
\DeclareFontShape{T1}{lmss}{bx}{sc}{<->ssub*lmss/bx/n}{}
\usepackage{microtype}
\usepackage{setspace}
\usepackage{amsmath,amssymb,amsfonts}
\usepackage{pifont}

\usepackage{booktabs}
\usepackage{multirow}
\usepackage{array}
\usepackage{colortbl}
\usepackage{enumitem}
\usepackage{graphicx}
\usepackage{subcaption}
\usepackage{placeins}

\usepackage{fancyhdr}
\usepackage{url}

\usepackage{algorithm}
\usepackage{algpseudocode}

\usepackage[dvipsnames,table]{xcolor}
\usepackage{tikz}
\usetikzlibrary{arrows.meta,positioning,shapes.geometric,fit,calc,backgrounds,patterns,patterns.meta}

\usepackage[numbers,sort&compress]{natbib}
\usepackage{hyperref}

\definecolor{Navy}{HTML}{1C3E63}
\definecolor{Teal}{HTML}{24578A}
\definecolor{Coral}{HTML}{B83B3B}
\definecolor{Amber}{HTML}{C87A30}
\definecolor{Slate}{HTML}{525C68}
\definecolor{LightBg}{HTML}{F6F8FA}
\definecolor{TealBg}{HTML}{EEF4FA}
\definecolor{CoralBg}{HTML}{FCF3F3}
\definecolor{RuleGray}{HTML}{D0D7E0}
\definecolor{MidGray}{HTML}{8A94A0}

\hypersetup{
    colorlinks=true,
    linkcolor=Navy,
    citecolor=Teal,
    urlcolor=Navy,
    pdftitle={ModelRx: A Structured and Auditable Weight-Space Programming Framework for LLM Repair},
    pdfauthor={Erenkai Zhu, Yang Li, Xiaoxing Wang, Zehao Lin, Yuexian Li, Kai Chen, Junchi Yan}
}

\renewcommand{\headrulewidth}{0.4pt}
\renewcommand{\headrule}{\hbox to\headwidth{\color{RuleGray}\leaders\hrule height \headrulewidth\hfill}}
\makeatletter
\renewcommand\section{\@startsection{section}{1}{\z@}%
  {-2.6ex \@plus -0.6ex \@minus -.2ex}%
  {1.2ex \@plus .2ex}%
  {\normalfont\large\sffamily\bfseries\color{Navy}}}
\renewcommand\subsection{\@startsection{subsection}{2}{\z@}%
  {-2.0ex \@plus -0.5ex \@minus -.2ex}%
  {0.8ex \@plus .2ex}%
  {\normalfont\normalsize\sffamily\bfseries\color{Navy!88!black}}}
\renewcommand\subsubsection{\@startsection{subsubsection}{3}{\z@}%
  {-1.5ex \@plus -0.3ex \@minus -.2ex}%
  {0.5ex \@plus .2ex}%
  {\normalfont\small\sffamily\bfseries\color{Navy!82!black}}}
\makeatother

\AtBeginDocument{\thickmuskip=5mu plus 0.5mu minus 1mu\medmuskip=4mu plus 0.5mu minus 1mu}
\makeatletter
\newcommand{\modelrx}{\texorpdfstring{\mbox{\ifx\f@series\bfdefault ModelRx\else\textsc{ModelRx}\fi}}{ModelRx}}
\makeatother
\newcommand{\pp}{\,\text{pp}}
\newcommand{\cmark}{\textcolor{Teal}{\ding{51}}}
\newcommand{\xmark}{\textcolor{Coral}{\ding{55}}}
\newcommand{\wmark}{\textcolor{Coral}{\textbf{!}}}

\newcommand{\pos}[1]{\textcolor{Teal}{\textbf{#1}}}
\newcommand{\negv}[1]{\textcolor{Coral}{\textbf{#1}}}
\newcommand{\code}[1]{\texttt{\small #1}}

\newenvironment{abstractbox}{%
  \par\smallskip\noindent
  \begin{tikzpicture}
    \node[fill=LightBg, draw=Navy!20, line width=0.6pt, rounded corners=4pt,
          inner sep=10pt, align=justify, text width=\dimexpr\textwidth-22pt\relax] (box) \bgroup
        {\centering\sffamily\bfseries\color{Navy} Abstract\par}\smallskip
        \small
}{%
    \egroup;
  \end{tikzpicture}\par\medskip
}

\begin{document}

\thispagestyle{plain}
\begin{center}
  {\LARGE\sffamily\bfseries\color{Navy}
    ModelRx: A Structured and Auditable Weight-Space\\[3pt]
    Programming Framework for LLM Repair\par}
  \vspace{7pt}
  {\normalsize\sffamily
    \textbf{Erenkai Zhu}$^{1}$,\;
    \textbf{Yang Li}$^{1}$,\;
    \textbf{Xiaoxing Wang}$^{1}$,\;
    \textbf{Zehao Lin}$^{2}$,\;
    \textbf{Yuexian Li}$^{1}$,\;
    \textbf{Kai Chen}$^{2}$,\;
    \textbf{Junchi Yan}$^{1,\dagger}$\par}
  \vspace{3pt}
  {\small\sffamily\color{Slate}
    $^{1}$Shanghai Jiao Tong University \qquad $^{2}$MemTensor (Shanghai) Technology Co., Ltd.\par}
  \vspace{2pt}
  {\footnotesize\ttfamily\color{Slate}
    \{erz21, yanjunchi\}@sjtu.edu.cn\par}
\end{center}
\begin{NoHyper}
\begingroup
\renewcommand\thefootnote{$\dagger$}%
\footnotetext{Corresponding author (\texttt{yanjunchi@sjtu.edu.cn}).}%
\endgroup
\end{NoHyper}
\vspace{-2pt}

\begin{abstractbox}
Weight-Space Programming (WSP) repairs recurring LLM failure modes, such as overthinking loops, factual hallucination, and language/formatting errors, via localized weight edits. Yet early agent workflows use ad-hoc search without triage or auditability, lose stability beyond small models, and risk hidden regressions on unmonitored capabilities. We present \textbf{\modelrx}, a structured, auditable WSP framework. First, pre-edit checks test if non-weight controls suffice and failure states separate from healthy ones before editing. Second, to intervene conditionally without hooks, we compile each fix into a self-gated MLP neuron firing on failure states yet near-silent on healthy inputs, merged into standalone weights with safeguards up to $31\text{B}$. Third, code-enforced acceptance and post-export disk checks gate releases on multi-task floors, blocking regressions. Across $11$ dense models ($0.8\text{B}$--$31\text{B}$, three families), $13$ final checkpoints each fix $2$--$4$ behaviors via $2$--$13$ neurons ($\mathord{\le}0.0025\%$ of weights). All pass acceptance, $12/13$ clear initial disk checks alongside five blocked candidates and two caveats, while an independent agent lifts external $32\text{k}$ \textsc{IMO-AnswerBench} $+10.1$--$+18.5\pp$ on Ministral-3. On four Qwen3.5-2B and Ministral-3-8B benchmarks, \modelrx{} is the only tested weight-edit/LoRA method meeting prespecified target and capability checks on all four tasks, leads hook-based \textsc{CAST} on reasoning ($+4.3$--$+9.8\pp$, matched eager $+5.3$--$+8.6\pp$), and runs $1.28\times$--$2.65\times$ faster via native CUDA graphs. In fixed-pool selection ($112$ candidates), it yields $98.4\%$--$100\%$ valid outcomes at matched GPU budgets with no observed regressions on evaluated panels (vs.\ $90\%$--$100\%$ 8B unseen-QA failure under unstructured search).
\end{abstractbox}

\begin{figure}[!h]
\centering
\vspace{2pt}
\includegraphics[width=\textwidth]{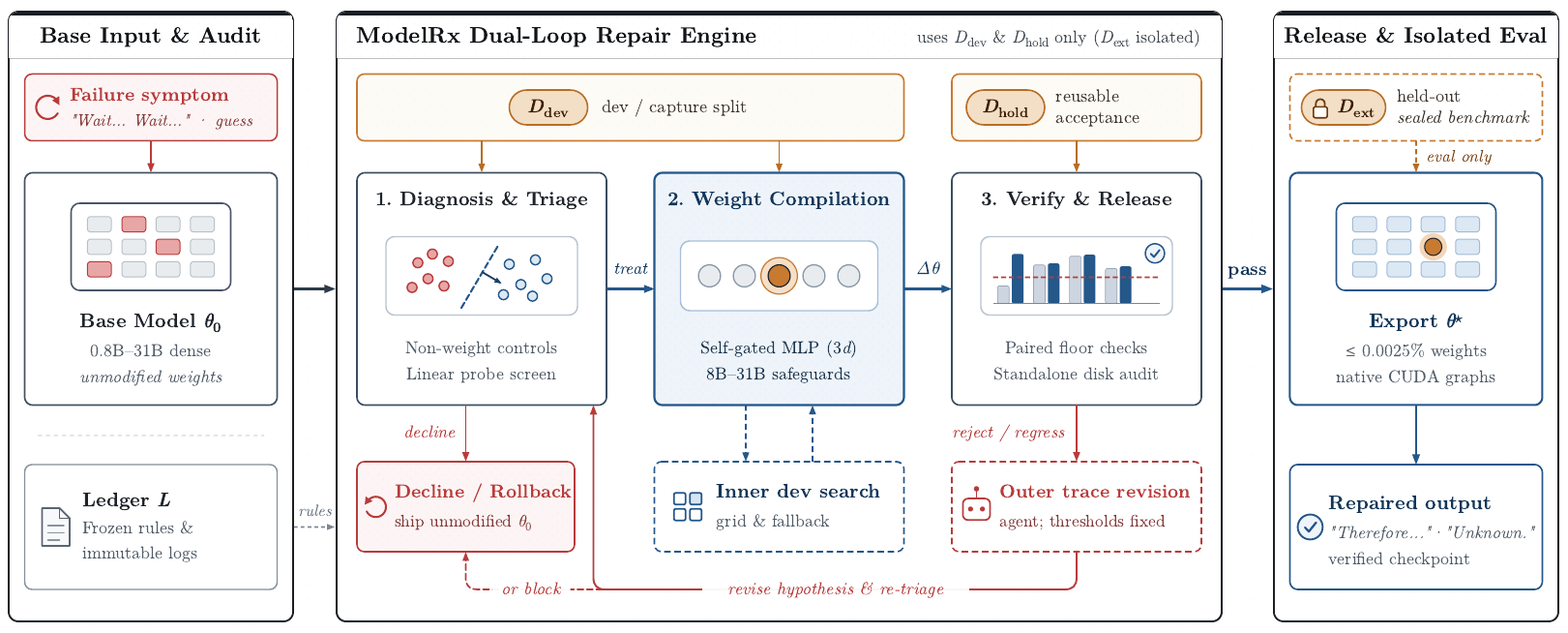}
\vspace{-4pt}
\caption{\textbf{The \modelrx{} three-stage diagnosis--compilation--verification workflow.} Failures on base weights $\theta_0$ undergo non-weight triage and linear probe screening (Stage~1), self-gated MLP compilation with $8\text{B}$--$31\text{B}$ safeguards (Stage~2), and paired floor checks plus standalone disk auditing (Stage~3) to export $\theta^\star$ ($\le 0.0025\%$ weights, native CUDA graphs). Splits separate development ($\mathcal{D}_{\text{dev}}$), reusable acceptance ($\mathcal{D}_{\text{hold}}$), and held-out external tests ($\mathcal{D}_{\text{ext}}$). Failures never relax thresholds in ledger $\mathcal{L}$ and trigger inner fallback, agent revision, or rollback to $\theta_0$.}
\label{fig:workflow}
\vspace{-4pt}
\end{figure}

\section{Introduction}
\label{sec:intro}

Post-training via SFT, RL, and distillation yields highly capable reasoning models while leaving recurring operational failure modes, such as prolonged self-verification loops \citep{pipis2025wait}, uncalibrated factual guessing, sycophancy \citep{sharma2024sycophancy}, omitted answer formatting, and cross-language leakage, that are expensive to fix through retraining. Post-hoc alternatives include inference-time activation steering \citep{li2023iti,turner2023actadd,zou2023repe,lee2025cast,wu2025axbench,siu2026steeringsafety}, logit biasing \citep{wang2025nowait}, localized or compiled weight editing \citep{meng2022rome,arditi2024refusal,wang2025modelsurgery,sun2025thinkedit,sun2026steer2edit,yin2026nullspace,lazaridis2026oneneuron}, and \textbf{Weight-Space Programming (WSP)}, in which LLM agents inspect model internals and patch weights without gradients \citep{takehi2026weightspace,mehta2026iwsp,tyser2026hand,hu2026exploring,yang2026loop,marasini2026weightbench,skianis2026wsp}. Early WSP studies show that editing a tiny fraction of MLP parameters can curb repetition loops and improve single-sample reliability while preserving stock inference engines \citep{takehi2026weightspace,tyser2026hand,yang2026loop}.

Yet turning ad-hoc WSP exploration into reliable post-hoc repair runs into three concrete barriers:
\begin{itemize}[leftmargin=16pt, itemsep=2pt, topsep=2pt]
    \item \textbf{High trajectory variance and missing editability triage.} Unstructured agent exploration suffers from high run-to-run brittleness, failing to produce a verified edit in $6/16$ trajectories \citep{hu2026exploring}. Without pre-edit triage, agents also struggle to recognize impossible edits \citep{marasini2026weightbench}, lean on memorized priors when reading raw weights \citep{ahmed2026reason}, and spend weight mutations on failures that simple prompt or decoding controls already resolve \citep{yang2026loop,wu2025axbench}.
    \item \textbf{Cross-architecture instability beyond small models.} Prior WSP studies largely remain confined to small single-family models ($0.8\text{B}$--$9\text{B}$, with \textsc{WeightBench} noting difficulty patching $7\text{B}$ LLMs \citep{marasini2026weightbench}). Scaling past $8\text{B}$ or moving from SwiGLU to GeGLU models with post-FFN RMSNorm and logit softcapping exposes geometric pitfalls absent at smaller scales, including overwriting dormant high-norm neurons, nonlinear attenuation of weight edits, extreme outlier scaling across normalization layers, and interference between early and late segments of long reasoning chains.
    \item \textbf{Hidden regressions on unmonitored capabilities.} Echoing broader evidence of cross-task collapse under sparse weight edits and steering \citep{yang2024butterfly,siu2026steeringsafety,hu2026exploring}, optimizing a target benchmark in isolation routinely ships edits that pass local checks while silently breaking harder reasoning or unseen QA distributions. On Ministral-3-3B, rewriting a single terminal-layer MLP neuron raised $16\text{k}$ MATH validation accuracy by $+6.2\pp$ ($74.1\%\to 80.2\%$), yet reduced $32\text{k}$ AIME accuracy by $17.9\pp$ ($51.7\%\to 33.8\%$) by closing deep derivations prematurely.
\end{itemize}

Taken together, these failures show that a single target metric cannot define repair quality. Our goal is therefore not to maximize an isolated benchmark score, but to determine whether an observed failure warrants a weight edit and to decide whether to ship a patch under the joint constraints of target improvement, preserved off-target capabilities, and standalone post-export verification. Under this formulation, explicitly declining an edit when non-weight fixes suffice or when no safe patch exists is a first-class valid outcome, making editability diagnosis and release verification integral parts of the repair method rather than engineering wrappers around an editing rule.

We realize this formulation in \textbf{\modelrx} (Figure~\ref{fig:workflow}), a structured and auditable WSP framework that decouples a \emph{fixed evaluation protocol} from \emph{model-specific diagnostic routes} across three stages aligned with these three decisions. First, to decide \emph{whether to edit}, Stage~1 screens each base model with non-weight controls and linear probe checks before mutating any parameter, filtering out prompt artifacts and issuing explicit \emph{decline-to-edit} exits when weight edits are unwarranted. Second, to determine \emph{how to edit conditionally}, Stage~2 compiles conditional interventions into self-gated rectified quadratic MLP neurons merged directly into standalone weights, preserving stock inference engines and native CUDA graphs while adding scale-aware calibration and geometric safeguards needed from $8\text{B}$ to $31\text{B}$. Third, to decide \emph{whether to ship}, Stage~3 pairs an outer-loop trace-diagnosing agent with code-enforced acceptance floors and authoritative standalone disk verification logged in an immutable ledger, rolling back to the unmodified base model rather than relaxing thresholds whenever a candidate regresses.

\paragraph{Contributions.}
\begin{enumerate}[leftmargin=18pt, itemsep=2.5pt, topsep=3pt]
    \item \textbf{Constrained repair selection and release reliability (\S\ref{sec:method}).} Rather than treating every failure as editable or selecting whichever patch maximizes a single metric, we formulate WSP as constrained repair selection with release governance locked outside agent control. Specifically, pre-edit non-weight controls and state-separability screening decide \emph{when not to edit}, while complementary development capability floors, isolated holdout fallback, and standalone post-export checks independently prevent unseen-benchmark collapse and dev-split overfitting, reliably delivering repairs worth keeping under equal compute budgets (\S\ref{sec:exp_analysis_wf}).
    \item \textbf{Self-gated compiled operator (\S\ref{sec:toolbox}).} To enable reliable, hook-free repair, we introduce a self-gated rectified quadratic MLP neuron that merges conditional interventions directly into standalone weights for stock-engine deployment. Specifically, we pair this operator with architecture-aware dose calibration and three geometric safeguards involving low-norm slot filtering, floored channel rescaling, and dual trace-position specialists, stabilizing scaling across SwiGLU and GeGLU models up to $31\text{B}$.
    \item \textbf{Empirical comparison and cross-family scaling (\S\ref{sec:experiments}).} Against five weight-editing, LoRA, and runtime-hook baselines, \modelrx{} is the only tested weight-modification method that passes every prespecified target and capability-preservation floor (protecting general reasoning and known-fact recall), outperforming runtime-hook \textsc{CAST} by $+4.3$ to $+9.8\pp$ on reasoning while running $1.28\times$--$2.65\times$ faster in end-to-end serving via native CUDA graphs. Beyond prior small-model single-behavior edits, it scales hook-free repair across three dense model families up to $31\text{B}$ ($11$ base models, $\le 0.0025\%$ edited weights), fixing $2$--$4$ failure modes simultaneously in one standalone checkpoint, lifting selection-excluded $32\text{k}$ \textsc{IMO-AnswerBench} by up to $+18.5\pp$ (and \textsc{AIME} up to $+20.0\pp$), and cutting \textsc{SimpleQA} wrong answers by up to $64.8\pp$.
\end{enumerate}

\section{Related Work}
\label{sec:related}

\modelrx{} builds on four lines of work (weight-space programming, localized and compiled weight editing, activation steering, and inference-time reasoning control) and unifies them inside a structured diagnosis--compilation--verification pipeline.

\paragraph{Weight-space programming and LLM agents as optimizers.}
LLM-guided iterative optimization recently expanded from prompt search \citep{yang2024opro} into weight space. \textbf{Sparks of Weight-Space Programming} \citep{takehi2026weightspace} repaired Qwen3.5-0.8B looping via $131\text{k}$-parameter direction ablation while noting failure boundaries on non-looping Gemma-3-270M, and \textbf{iWSP} \citep{mehta2026iwsp} synthesizes small models from scratch. Follow-up audits clarify key operational boundaries. \citet{ahmed2026reason} expose limits of zero-shot raw-weight reasoning, \textbf{\textsc{WeightLoop}} \citep{li2026weightloop} grounds edits in experimental feedback loops, and \citet{hu2026exploring} audit unstructured WSP across $16$ trajectories on Qwen3.5-0.8B and 9B against LoRA \citep{hu2022lora}, documenting localized math gains alongside high trajectory variance ($6/16$ runs reverting to unmodified weights) and uneven side effects. Concurrent studies further show that Qwen3.5 loop-repair edits largely unlock single-sample reliability within existing decoding reach \citep{yang2026loop}, that early WSP gains often stem from format or termination fixes rivaled by constrained decoding \citep{ding2026grpo}, that frontier agents struggle to patch $7\text{B}$ models or recognize impossible edits on \textbf{\textsc{WeightBench}} \citep{marasini2026weightbench}, and that quiet-MLP edits can bind to surface prompt cues \citep{skianis2026wsp}. \modelrx{} directly addresses these boundaries through non-weight editability triage, explicit refusal verdicts, scale-tested geometric safeguards up to $31\text{B}$, and multi-stage post-export verification, extending weight compilation beyond format or termination fixes to factual abstention, cross-language control, sycophancy, and $31\text{B}$ rumination without external decoding wrappers.

\paragraph{Concurrent quiet-neuron state-gate programming.}
Closest in quiet-neuron operator design is the concurrent work of \textbf{Tyser et al.} \citep{tyser2026hand} (Nov.\ 17, 2026), which edits mid-layer quiet MLP neurons on a single INT4 Gemma-4-E4B coding agent via a LoRA adapter, pairing a reference vector $q$ with a ridge gate ($\text{gate} = 4(r - \theta q)/(1-\theta)$, $\text{up} = q$) and checking single-task solve-rate predictions against random controls. In contrast, \modelrx{} drops the reference vector $q$ by reusing $w$ across both projections in standalone weights, adds three $8\text{B}$--$31\text{B}$ geometric safeguards (\S\ref{sec:toolbox}), and introduces pre-edit non-weight triage, off-target capability floors, isolated holdout fallback, and standalone post-export verification across three model families up to $31\text{B}$. We compare a same-slot Tyser-style threshold gate head-to-head against \modelrx{} in \S\ref{sec:controls}.

\paragraph{Compiled weight editing, localized surgery, and sparse loop repair.}
Viewing MLP layers as key--value memories \citep{geva2021ffn} enabled localized factual editing (ROME \citep{meng2022rome}) and single-direction refusal ablation \citep{arditi2024refusal}. Because causal localization does not necessarily predict the most effective edit site \citep{hase2023localization}, we treat terminal quiet neurons as tractable control loci rather than claiming native feature localization. Similarly, evidence of sparse-edit model collapse \citep{yang2024butterfly} motivates our multi-panel post-export checks. Recent methods compile steering or behavioral updates directly into weights:
\begin{itemize}[leftmargin=16pt, itemsep=1.5pt, topsep=2pt]
    \item \textbf{\textsc{Steer2Edit}} \citep{sun2026steer2edit} turns steering signals into training-free rank-1 updates distributed across attention heads and MLP layers via component selection while keeping stock-engine compatibility.
    \item \textbf{Null-space Compilation} \citep{yin2026nullspace} embeds trigger-conditioned steering into weights under null-space constraints for stealthy backdoors, whereas \modelrx{} targets naturally occurring autoregressive failure states.
    \item \textbf{\textsc{Model Surgery}} \citep{wang2025modelsurgery} shifts probe-aligned \code{gate\_proj} rows across layers ($\sim 67\text{M}$ parameters in its original multi-behavior setup), while \textbf{\textsc{ThinkEdit}} \citep{sun2025thinkedit} modifies attention-head output projections to curb overly short reasoning.
    \item \textbf{One-neuron repetition repair} \citep{lazaridis2026oneneuron} studies sparse neuron edits for verbatim repetition loops (including on Gemma-4), showing where suppressing loops shifts error modes without creating missing knowledge.
\end{itemize}

\paragraph{Activation steering and inference-time reasoning control.}
Inference-time steering shifts hidden states without changing weights, including ITI \citep{li2023iti}, Activation Addition \citep{turner2023actadd}, and Representation Engineering \citep{zou2023repe}. \textbf{\textsc{CAST}} \citep{lee2025cast} gates a steering vector by an independent condition vector. While its published setup evaluates the condition at prefill for safety refusal, conditional hooks extend naturally to autoregressive decode states. Crucially, \textbf{\textsc{AxBench}} \citep{wu2025axbench} shows that prompting often rivals or beats steering on concept control, motivating our pre-edit prompt controls, and \textbf{\textsc{SteeringSafety}} \citep{siu2026steeringsafety} reveals pervasive cross-axis regressions across nine safety axes, motivating multi-panel verification. Complementary test-time reasoning controls insert or suppress ``Wait'' tokens without altering weights \citep{muennighoff2025s1,wang2025nowait,pipis2025wait}. In \modelrx{}, logit-bias sweeps, single-token prefills, and budget forcing serve as lightweight non-weight diagnostic probes during triage and as controlled ablations in \S\ref{sec:exp_analysis_diag}--\S\ref{sec:exp_analysis_safeguards}.

\section{Method: The \modelrx{} Framework}
\label{sec:method}

Rather than treating weight-space programming as open-ended parameter search, \modelrx{} structures post-hoc LLM repair into a constrained, auditable pipeline of \emph{diagnosis}, \emph{compilation}, and \emph{verification}. Below we formalize the repair objective and dual-loop architecture (\S\ref{sec:protocol}), then detail the three core modules (\S\ref{sec:pipeline}) that directly address the three barriers identified in \S\ref{sec:intro}.

\subsection{Problem Formulation and Framework Overview}
\label{sec:protocol}

\paragraph{Constrained sparse-repair objective.}
Given a base model $\theta_0$ (with architecture profile $\mathcal{F}$), an observed failure behavior measured by target metric $M_{\text{tgt}}$, and a prespecified suite of multi-task capability and selectivity guardrails $\{M_j\}_{j=1}^{K}$, \modelrx{} seeks a sparse parameter edit $\Delta\theta$ over a small set of MLP neurons (following a minimal-intervention design principle rather than explicit global cardinality minimization) such that the standalone exported checkpoint $\theta^\star = \theta_0 + \Delta\theta$ satisfies
\begin{equation}
z_{\text{tgt}}(\theta^\star, \theta_0) \ge \tau_{\text{tgt}} \qquad \text{and} \qquad z_j(\theta^\star, \theta_0) > -2.0 \;\;\forall\, j \in \{1,\dots,K\}
\label{eq:objective}
\end{equation}
alongside case-specific selectivity caps (such as factual recall loss and wrong-to-correct ratio). Crucially, returning the unmodified base model $\theta_0$ is a first-class valid outcome whenever a failure is resolvable without weight edits, cannot be separated by a linear probe, or lacks any candidate clearing all constraints.

\paragraph{Artifact flow, fixed invariants, and dual-loop optimization.}
Every repair case progresses through four typed artifacts,
\[
\text{failure traces} \;\to\; \text{intervention hypothesis} \;\to\; \text{compiled edit } \Delta\theta \;\to\; \text{accept } (\theta^\star) \text{ or reject } (\theta_0).
\]
Because post-training recipes produce qualitatively different failure profiles across families (\S\ref{sec:exp_analysis_diag}), hard-coding a single edit recipe invites misdiagnosis. \modelrx{} therefore decouples four \emph{fixed verification invariants} from \emph{model-specific adaptive routes}. These invariants are (i)~strict role separation across development splits ($\mathcal{D}_{\text{dev}}$), reusable acceptance splits ($\mathcal{D}_{\text{hold}}$), and selection-excluded external tests ($\mathcal{D}_{\text{ext}}$), (ii)~prespecified acceptance thresholds enforced in code without post-hoc relaxation, (iii)~mandatory standalone disk verification after weight export, and (iv)~an immutable ledger $\mathcal{L}$ recording every hypothesis, edit, exploratory revision, and rejection.

Execution operates in a \textbf{dual-loop optimizer} (Figure~\ref{fig:workflow}, with pseudocode in Algorithm~\ref{alg:modelrx}, Appendix~\ref{app:algo}). In the \textbf{inner loop}, programmatic search sweeps layer depth, intervention strength (\code{boost}), class weights ($w_{\text{pos}}$), and reference quantiles ($q$) strictly on $\mathcal{D}_{\text{dev}}$, subject to single-step activation audits (checking that the gate fires on failed states and stays quiet on healthy ones, \S\ref{sec:guardrails}) and dev capability floors. During acceptance evaluation on $\mathcal{D}_{\text{hold}}$, any guardrail violation triggers automatic fallback to the next dev-passing candidate (up to \code{max\_tries}). Because automated fallback and iterative debugging can query $\mathcal{D}_{\text{hold}}$ more than once over a case's lifecycle, $\mathcal{D}_{\text{hold}}$ acts as a \emph{reusable acceptance split}, whereas $\mathcal{D}_{\text{ext}}$ is held out for finalized checkpoints. In the \textbf{outer loop}, whenever all candidates fail an audit, acceptance check, or post-export verification, thresholds are never relaxed. Instead, an LLM agent inspects raw failure traces, revises the state labeler, target tokens, or negative examples in $\mathcal{L}$, and initiates the next iteration.

\subsection{Diagnosis--Compilation--Verification Pipeline}
\label{sec:pipeline}

\subsubsection{Diagnosis and Editability Triage}
\label{sec:checkup}
\label{sec:triage}

Before modifying any parameter, \modelrx{} runs a standardized initial diagnostic suite and non-weight screening on $\mathcal{D}_{\text{dev}}$ (Algorithm~\ref{alg:modelrx}, lines~1--6). Rather than applying an unguided checklist, diagnosis answers three sequential, decision-changing questions (full failure taxonomy in Appendix Table~\ref{tab:taxonomy}):

\begin{enumerate}[leftmargin=18pt, itemsep=2pt, topsep=2pt]
    \item \textbf{Is weight editing actually needed? (Environment checks, baseline profile, and non-weight controls).} Environment smoke checks first verify chat/thinking templates, tied vs.\ untied \code{lm\_head} alignment, long-context HF-vs-vLLM logprob parity, and exact in-place weight hot-swap restoration (catching a silent untied-\code{lm\_head} mismatch on Ministral-3-8B, \S\ref{sec:exp_analysis_safeguards}). We then partition benchmarks into $(\mathcal{D}_{\text{dev}}, \mathcal{D}_{\text{hold}}, \mathcal{D}_{\text{ext}})$ and record a baseline capability profile across reasoning, code, instruction following, no-thinking floors, and language/sycophancy panels, while the agent inspects raw failed traces on $\mathcal{D}_{\text{dev}}$ to distinguish superficially similar error modes (e.g., mid-derivation truncation vs.\ finished-but-wrong solutions vs.\ omitted answer boxes). Lightweight prompt reformulations and decoding controls next test non-weight resolvability. If a plain prompt fix removes the failure (e.g., Ministral-3-3B abstention dropping from $79.0\%$ to $0.4\%$ under a neutral prompt, \S\ref{sec:exp_analysis_diag}), the symptom is classified as a prompt artifact and declined in weight space.
    \item \textbf{Can a linear probe separate the failure state? (State labeling and probe gating).} For failures surviving non-weight screening, we construct labeled development activation pairs $\{(x_i, y_i, \omega_i)\}$ with positive failure states ($y_i = +1$), healthy negative states ($y_i = -1$), and hard negative examples (healthy states near the failure boundary, verified for $\ge 95\%$ token-boundary reachability on real prefixes) and scan layer-wise ridge probes. We require out-of-sample probe $\text{AUROC} \ge 0.85$. Failures below this probe threshold (e.g., Gemma-4-E4B finished-but-wrong hard math or hidden uncertainty on IMO traces, \S\ref{sec:exp_analysis_diag}) exit with an explicit \emph{decline-to-edit} verdict as operational boundaries rather than claims of zero latent capability.
    \item \textbf{Does a valid corrective lever exist? (Non-weight trials and conflict screening).} Cheap non-weight interventions, including logit-bias sweeps, single-token prefill injections, and forced-closure controls, verify that promoting target tokens $\mathcal{P}$ over suppress tokens $\mathcal{S}$ moves behavior in the desired direction and reveal whether boosting $\mathcal{P}$ interferes with valid answers (distinguishing low-conflict wrap-up cues from high-conflict factual abstention). We additionally screen interventions whose viability depends on sufficient baseline task competence, for example declining multiple-choice sycophancy edits on models below an empirical baseline MMLU-Pro threshold ($\approx 0.50$, \S\ref{sec:exp_analysis_diag}).
\end{enumerate}

Stage~1 outputs either a concrete \emph{intervention hypothesis} (state labels, hard negative examples, target/suppress tokens, and delivery mechanism) or an explicit \emph{decline-to-edit} exit returning $\theta_0$.

\subsubsection{Compiling Conditional Interventions into Weights}
\label{sec:toolbox}

\begin{figure}[t]
\centering
\includegraphics[width=\textwidth]{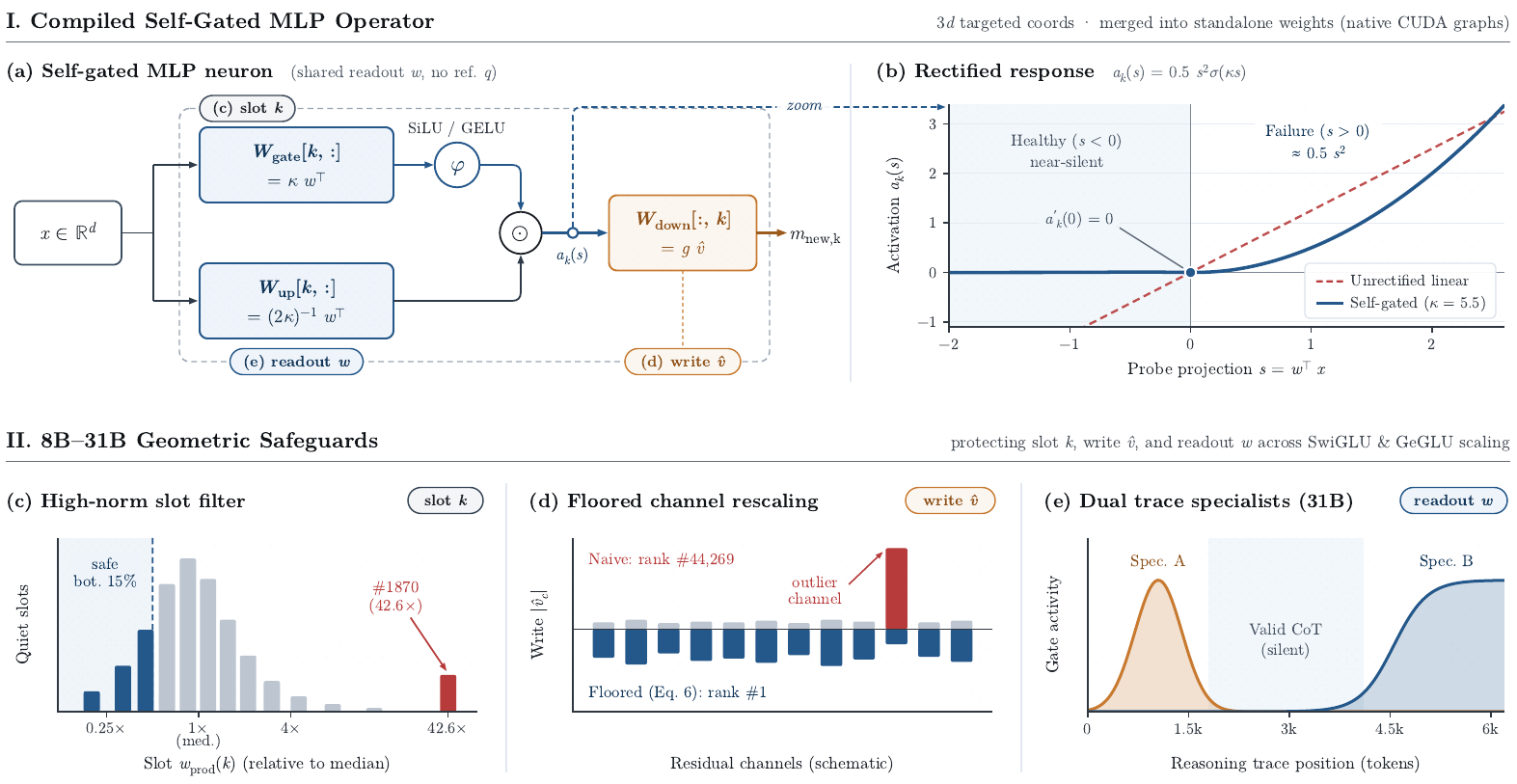}
\vspace{-4pt}
\caption{\textbf{Compiled self-gated MLP operator and $8\text{B}$--$31\text{B}$ geometric safeguards.} \textbf{(a)}~\modelrx{} rewrites one quiet MLP slot ($3d$ coordinates) by sharing the linear state readout $w$ across both \code{gate\_proj} and \code{up\_proj} and writing $m_{\text{new},k} = a_k(s) g\hat{v}$ along the unembedding token-contrast direction $\hat{v}$ (Eqs.~\eqref{eq:write_dir} and~\eqref{eq:inv_nw_wp}), while net perturbation $\Delta m$ also subtracts the overwritten slot's baseline (Eq.~\eqref{eq:controller}). \textbf{(b)}~For SiLU ($\kappa{=}5.5$), the rectified quadratic response $a_k(s)=\frac{1}{2}s^2\sigma(\kappa s)$ stays near silent across healthy negative states ($s<0$) with zero slope at $s{=}0$, avoiding the negative-state leakage of unrectified rank-1 updates. \textbf{(c)--(e)}~Three schematic safeguards stabilize scaling up to $31\text{B}$ (\S\ref{sec:toolbox}), comprising bottom-$15\%$ weight-product ($w_{\text{prod}}$) slot pre-filtering avoiding dormant high-norm experts (e.g., Ministral-8B L31 \#1870 at $42.6\times$ median), floored inverse diagonal channel rescaling (Eq.~\eqref{eq:inv_nw_wp}, lifting Gemma-4-31B \code{Unknown} from rank $\#44{,}269$ to $\#1$), and trace-position dual-specialist splitting protecting valid mid-trace derivations.}
\label{fig:mechanism}
\end{figure}

To deploy directly on stock inference engines and scale cleanly across architectures up to $31\text{B}$, \modelrx{} compiles each diagnosed hypothesis into an explicit conditional controller inside a gated MLP layer $\ell$ (Figure~\ref{fig:mechanism}),
\begin{equation}
\Delta m(x) \;=\; \underbrace{a_k(w^\top x)\cdot g \cdot \hat{v}}_{\text{new compiled write}} \;-\; \underbrace{a_{\text{old},k}(x)\,W_{\text{down,old}}[:,k]}_{\text{removed slot baseline}},
\label{eq:controller}
\end{equation}
where $x \in \mathbb{R}^d$ is the normalized MLP input and $a_{\text{old},k}(x)\,W_{\text{down,old}}[:,k]$ is the existing baseline contribution removed when overwriting slot $k$. Decoupling \emph{what direction to push} ($\hat{v}$) from \emph{when to fire} ($a_k$) allows delivery mechanisms to be tested independently (\S\ref{sec:exp_analysis_safeguards}), while keeping the removed baseline explicit highlights why slot selection matters even when the new neuron is silent (\S\ref{sec:exp_analysis_verif}). Implementing Eq.~\eqref{eq:controller} reliably across SwiGLU and GeGLU models from $0.8\text{B}$ to $31\text{B}$ rests on five components.

\paragraph{1. State readout and unembedding write direction.}
Given development activation states $\{(x_i, y_i, \omega_i)\}$ with symmetric class-weight normalization prior to optional $(w_{\text{pos}}, w_{\text{neg}})$ scaling, we fit a weighted ridge readout
\begin{equation}
w = \Big(X^\top \Omega X + \lambda \bar{a}\, I_d\Big)^{-1} X^\top \Omega y, \qquad \bar{a} = \frac{1}{d}\operatorname{tr}(X^\top \Omega X).
\label{eq:probe}
\end{equation}
Let $U \in \mathbb{R}^{|V|\times d}$ be the unembedding matrix (tied or untied \code{lm\_head}), $w_{\text{final}} \in \mathbb{R}^d$ the final RMSNorm weight, and $\delta_{\text{norm}} \in \{0,1\}$ its offset ($\delta_{\text{norm}}=1$ for zero-centered $y=(x/\text{rms}(x))\odot(1+w)$ in Qwen3.5, and $\delta_{\text{norm}}=0$ in Mistral-3 and Gemma-4), giving effective scale $\gamma_{\text{final}} = \delta_{\text{norm}} + w_{\text{final}}$. For push tokens $\mathcal{P}$ and suppress tokens $\mathcal{S}$ (explicit or top-$15$ next tokens at positive dev states), the residual-space write direction is
\begin{equation}
\Delta u = \frac{1}{|\mathcal{P}|}\sum_{t\in\mathcal{P}} U_t - \frac{1}{|\mathcal{S}|}\sum_{t\in\mathcal{S}} U_t, \qquad v = \gamma_{\text{final}} \odot \Delta u, \qquad \hat{v} = \frac{v}{\|v\|_2}.
\label{eq:write_dir}
\end{equation}

\paragraph{2. Self-gated quadratic neuron compilation (standalone weight merge).}
In a gated MLP $m(x) = W_{\text{down}}\big(\phi(W_{\text{gate}} x) \odot (W_{\text{up}} x)\big)$ with $\phi \in \{\text{SiLU}, \text{GELU}_{\tanh}\}$, we overwrite row $k$ of $W_{\text{gate}}$ and $W_{\text{up}}$ plus column $k$ of $W_{\text{down}}$ on a quiet slot $k \in \{1,\dots,d_{\text{ff}}\}$ ($3d$ targeted coordinates per neuron),
\begin{equation}
W_{\text{gate}}[k,:] = \kappa\, w^\top, \qquad W_{\text{up}}[k,:] = \frac{1}{2\kappa}\, w^\top, \qquad W_{\text{down}}[:,k] = g\, \hat{v},
\label{eq:gate_write}
\end{equation}
with $\kappa = 5.5$. Writing $s = w^\top x$, the SiLU activation is $a_k(s) = \text{SiLU}(\kappa s)\cdot \frac{s}{2\kappa} = \frac{1}{2} s^2 \sigma(\kappa s)$ (and analogously for GeGLU), tracking $\frac{1}{2}\max(0, s)^2$ for large $|s|$ with zero slope at $s{=}0$ so small perturbations near the decision boundary do not misfire (Figure~\ref{fig:mechanism}b). On healthy states ($s < 0$), $a_k(s)$ has a negligible peak of $\approx 0.0080$ at $\kappa=5.5$ (compared to $12.5$ at $s=5$). In practice, we also verify on cached healthy activations that the edited neuron rarely triggers (\S\ref{sec:guardrails}). On standard pre-norm SwiGLU models, we initialize $g$ via a frozen-RMSNorm diagonal approximation at median scale $\text{rms}_{\text{ref}}$, setting $\text{lpa} = \langle (\hat{v}/\text{rms}_{\text{ref}})\odot\gamma_{\text{final}},\, \Delta u\rangle$ and $g = B / (a_{\text{ref}} \cdot \text{lpa})$, where $a_{\text{ref}} = a_k(s_q)$ at the $q$-th quantile ($q=0.5$) of positive dev probe scores, giving an interpretable scalar strength $B$ (\textbf{boost}, the targeted logit-gap shift). Merging directly into standalone weights avoids runtime hooks or adapter dispatch and preserves native CUDA graphs.

\paragraph{3. Slot selection and high-norm protection.}
We select an unoccupied low-impact slot $k$ minimizing $\mathbb{E}[|a_k|]\|W_{\text{down}}[:,k]\|_2 + Q_{0.99}(|a_k|)\|W_{\text{down}}[:,k]\|_2$. However, ranking solely by calibration activation impact can overwrite high-norm domain experts that happen to stay dormant under $\text{SiLU}(-z)\to 0$ on calibration prompts (e.g., Ministral-3-8B L31 \#1870 had $w_{\text{prod}} = 2.645$, $42.6\times$ the layer median, \S\ref{sec:exp_analysis_safeguards}). Pre-filtering candidates to the bottom $15\%$ of weight-product norm $w_{\text{prod}}(k) = \|W_{\text{down}}[:,k]\|_2\|W_{\text{gate}}[k,:]\|_2\|W_{\text{up}}[k,:]\|_2$ (Figure~\ref{fig:mechanism}c) before impact ranking protects dormant experts from collateral overwrite.

\paragraph{4. Architecture-aware dose and channel calibration.}
Architectures such as Gemma-4 break linearized SwiGLU assumptions in two ways (Figure~\ref{fig:mechanism}d):
\begin{itemize}[leftmargin=16pt, itemsep=1.5pt, topsep=2pt]
    \item \textbf{Numerical forward dose calibration.} A \code{post\_feedforward\_layernorm} that nonlinearly compresses large MLP writes, per-layer residual scalars $s_j$, and logit softcapping $C_{\text{cap}}\tanh(z/C_{\text{cap}})$ ($C_{\text{cap}}=30$) reduce linearized closed-form gains to only $39$--$46\%$ of the target post-softcap logit shift, requiring $2.8\times$--$7.9\times$ larger \code{down\_proj} multipliers $\eta$. We instead evaluate the $q$-th quantile of the \emph{actual post-softcap logit-gap shift} $\Delta_q(\eta)$ on positive dev states across $\eta \in [2^{-6}, 2^{6}]$ via log-space binary search (capping at $2^6$ when saturated), followed by full-forward re-auditing and HF-vs-vLLM logit parity checks.
    \item \textbf{Floored inverse diagonal channel rescaling.} Under a terminal post-FFN RMSNorm, the first-order diagonal logit shift satisfies $\Delta\text{logit}(t) \propto \langle U_t,\, \gamma_{\text{final}}\odot\gamma_{\text{post}}\odot\hat{v}\rangle$. When pre-training creates oppositely scaled outlier channels where $|\gamma_{\text{final},c}|$ is very large while $|\gamma_{\text{post},c}|$ is tiny (as on Gemma-4-31B, \S\ref{sec:exp_analysis_safeguards}), naive inversion $v = \gamma_{\text{final}}\odot\Delta u / \gamma_{\text{post}}$ collapses $\hat{v}$ onto outliers. Rescaling with a floored diagonal factor $\tilde{J} = \operatorname{diag}(\tilde{\gamma}_{\text{final}}\odot\tilde{\gamma}_{\text{post}})$ restores alignment $\gamma_{\text{final}}\odot\gamma_{\text{post}}\odot v \approx \Delta u$ via
    \begin{equation}
    v_c = \frac{\Delta u_c}{\tilde{\gamma}_{\text{final},c}\,\tilde{\gamma}_{\text{post},c}}, \qquad \tilde{\gamma}_c = \operatorname{sign}(\gamma_c)\max\big(|\gamma_c|,\, 0.2\,\operatorname{median}(|\gamma|)\big), \qquad \hat{v} = \frac{v}{\|v\|_2},
    \label{eq:inv_nw_wp}
    \end{equation}
    with $\operatorname{sign}(0){:=}+1$. On regular channels, Eq.~\eqref{eq:inv_nw_wp} exactly compensates the paired norm scales. On outlier channels hitting the $0.2\,\operatorname{median}(|\gamma|)$ floor, it attenuates the channel write by $|\gamma_c| / [0.2\,\operatorname{median}(|\gamma|)] < 1$ rather than amplifying tiny $|\gamma_{\text{post},c}|$ into unstable spikes, moving Gemma-4-31B's \code{Unknown} token from rank $\#44{,}269$ to rank $\#1 / 262{,}144$.
\end{itemize}

\paragraph{5. Trigger-regime splitting and multi-behavior composition.}
When one symptom spans incompatible trace regimes (e.g., early loops at $0.6\text{k}$--$1.5\text{k}$ tokens vs.\ late loops at $\ge 4.5\text{k}$ tokens on Gemma-4-31B), a single linear readout trades off against valid mid-length derivations. Splitting into two slot-disjoint specialists in the same layer, sharing $\hat{v}$ while separating early and late probes using mid-derivation tokens from valid traces as negative examples, decouples these regimes (Figure~\ref{fig:mechanism}e). Across multiple behaviors, edits compose on disjoint quiet slots without parameter collision. For $10$-option multiple-choice sycophancy, we compose $10$ parallel per-letter gates (each suppressing one user-suggested letter and pushing the other $9$), and for harmful directions, direction ablation projects out $d_\ell = \text{norm}(\mathbb{E}[m_\ell\mid y{=}{+}1] - \mathbb{E}[m_\ell\mid y{=}{-}1])$ from the top-$K$ columns of $W_{\text{down}}$ \citep{takehi2026weightspace}.

Stage~2 outputs a compiled standalone weight edit $\Delta\theta$ ($3d$ targeted coordinates per neuron) ready for code-enforced multi-panel verification.

\subsubsection{Verification-Constrained Selection and Release}
\label{sec:guardrails}

Because long-context ($16\text{k}$--$32\text{k}$) sampling exhibits $\sim\pm 2\pp$ batch variance and local target gains routinely mask unmonitored regressions, \modelrx{} organizes candidate selection and release into five escalating levels of code-enforced evidence:

\begin{enumerate}[leftmargin=18pt, itemsep=2pt, topsep=2pt]
    \item \textbf{Level 1: Single-step trigger audit and split-isolation audit.} Before launching expensive rollouts, candidate gates must reach positive trigger rate $\ge 30\%$ and negative false-trigger rate $\le 2\%$ on cached activations. We separate four data roles (\emph{capture-fit}, \emph{capture-audit}, \emph{behavior-dev}, and \emph{behavior-holdout}) plus selection-excluded \emph{external tests} ($\mathcal{D}_{\text{ext}}$). Both blind workspaces draw all captures strictly from \emph{behavior-dev} with $0\%$ overlap across all $25$ dev/holdout pairs, while minor capture/ID overlaps from the earlier mainline Qwen workspace are fully audited in Appendix Table~\ref{tab:app_audit}.
    \item \textbf{Level 2: Pre-registered development screening.} Mainline and blind runs pre-register screening rules in $\mathcal{L}$ before inspecting holdout, using default dev target $z \ge 2.6$, acceptance target $z \ge 2.0$, capability floors $z > -2.0$, and for hallucination, correct-answer loss $\le 3\pp$ with wrong-to-correct ratio $\ge 4{:}1$. High-stakes cases may pre-register \emph{stricter} floors prior to optimization (e.g., Gemma-4-31B deep-reasoning caps in \S\ref{sec:exp_analysis_safeguards}), but thresholds are never relaxed post-hoc. Automated peer-comparison scripts (\S\ref{sec:exp_peers}) screened dev at $z \ge 2.0$ with closed floor $z \ge -2.0$. Re-applying the stricter rule ($z \ge 2.6, z_{\text{floor}} > -2.0$) leaves every selected peer winner unchanged.
    \item \textbf{Level 3: Paired acceptance checks, fallback, and raw-output grading.} Base and candidate weights run inside the same engine session via exact in-place hot-swapping with matched seeds. Repeated generations per problem $i\in\{1,\dots,N\}$ are averaged first into $\bar{y}_{i,\text{base}}$ and $\bar{y}_{i,\text{edit}}$, yielding paired differences $d_i = \bar{y}_{i,\text{edit}} - \bar{y}_{i,\text{base}}$, mean $\Delta = \frac{1}{N}\sum_i d_i$, $\text{SE} = \text{sd}(d)/\sqrt{N}$, and $z = \Delta/\text{SE}$ (positive $z$ always indicates improvement, and the $23$-metric mainline post-export suite further enforces a conservative $1/N$ SE floor so single-item flips cannot inflate $z$). Any floor violation triggers automatic \code{max\_tries} fallback or outer-loop trace revision. For short-answer QA, graders match normalized first-line abstention phrases (\emph{``I don't know''}, \emph{``Unknown''}, \emph{``not sure''}, \emph{``cannot determine''}) prior to alias matching, so we separately audit whether abstentions are clean without trailing guesses across families (Appendix Table~\ref{tab:app_audit}).
    \item \textbf{Level 4: Standalone export, authoritative disk verification, and three-tier accounting.} Accepted edits are exported to standalone \code{.safetensors} weights, audited element-wise for exact changed \code{bfloat16} parameters, and re-evaluated from disk against $\theta_0$ on full post-export panels. \emph{Disk post-export evaluation is authoritative over earlier hot-swap checks.} Any blocking floor with disk paired $z \le -2.0$ flags or withholds the checkpoint until isolated by single-edit ablation and resolved. To separate pre-registered clearance from diagnostic follow-ups, we track every checkpoint across three explicit tiers (complete ledger in Appendix Table~\ref{tab:app_release_audit}), namely (i)~\emph{acceptance passed} ($13/13$ final study checkpoints), (ii)~\emph{strict initial disk clearance} ($12/13$ final checkpoints, or $12/16$ across all Level~4 disk-audited exports including three earlier blocked candidates in Table~\ref{tab:app_release_audit}b, with $1$ post-export flagged artifact analyzed in \S\ref{sec:exp_analysis_verif}), and (iii)~\emph{external deployment caveats} (Level~5).
    \item \textbf{Level 5: Selection-excluded external tests and scope of guarantee.} External benchmarks ($\mathcal{D}_{\text{ext}}$) are evaluated only on finalized exports and excluded from candidate selection. Any diagnostic follow-up after an observed anomaly is disclosed explicitly and reflected in deployment-scope caveats (\S\ref{sec:exp_analysis_verif}). Passing $z > -2.0$ certifies that no statistically significant regression was detected at the panel's sample size rather than an unconditional safety proof. Full post-export audit tables across all $11$ models appear in Appendix~\ref{app:postop}.
\end{enumerate}

\section{Experiments}
\label{sec:experiments}

After introducing our model families, data-split roles, peer baselines, and independent-agent setup (\S\ref{sec:exp_setup}), our evaluation progresses through three parts: (1)~\emph{main results} (\S\ref{sec:exp_main}), testing whether minimal neuron edits simultaneously repair $2$--$4$ behaviors across $0.8\text{B}$--$31\text{B}$ dense models, comparing against five peer methods, and quantifying deliverable repair yield against unstructured WSP under strictly equal GPU budgets (\S\ref{sec:exp_analysis_wf}); (2)~\emph{component analyses} (\S\ref{sec:exp_analysis}), isolating triage refusals, conditional gating, $8\text{B}$--$31\text{B}$ geometric safeguards, and post-export acceptance boundaries; and (3)~\emph{deployment efficiency} (\S\ref{sec:exp_efficiency}), measuring end-to-end vLLM CUDA-graph serving gains.

\subsection{Experimental Setup}
\label{sec:exp_setup}

\paragraph{Model families, target behaviors, and evaluation panels.}
We evaluate \modelrx{} across $11$ dense base models spanning $0.8\text{B}$ to $31\text{B}$ parameters across three distinct post-training families and architectures, namely \textbf{Qwen3.5} ($0.8\text{B}$, $2\text{B}$, $4\text{B}$, $9\text{B}$, $27\text{B}$, SwiGLU with zero-centered RMSNorm), \textbf{Ministral-3-Reasoning} ($3\text{B}$ tied \code{lm\_head}, $8\text{B}$ and $14\text{B}$ untied \code{lm\_head}, SwiGLU), and \textbf{Gemma-4-it} ($\text{E2B}$, $\text{E4B}$, $31\text{B}$, GeGLU with post-FFN RMSNorm, per-layer residual scalars, and logit softcapping $30$, spanning $>13\times$ in active backbone parameters and $6.1\times$ in stored weights). Target behaviors cover prolonged reasoning loops / overthinking, factual hallucination (abstaining on unknown facts while preserving known recall), sycophancy, omitted \code{\textbackslash boxed\{\}} answer formatting, and cross-language thinking/answer leakage. Every Qwen3.5 model runs the same $7$-part diagnostic suite covering thinking-mode math (MATH L4--5 dev $100$ / holdout $162$ at $16\text{k}$, MATH-500 at $32\text{k}$, AIME~24+25 $60$ at $32\text{k}$, GSM8K $300$), science (GPQA-Diamond $198$ at $32\text{k}$), code (HumanEval+ $164$), instruction following (IFEval $541$), no-thinking capability floors (MMLU-Pro $588$, GSM8K $300$, SimpleQA $500$), model-specific boundary QA (allow-abstain prompt), sycophancy, Chinese language consistency, option-order consistency, and over-refusal \citep{hendrycks2021math,lightman2024verify,cobbe2021gsm8k,rein2024gpqa,liu2023evalplus,zhou2023ifeval,wang2024mmlupro,wei2024simpleqa,mallen2023popqa,joshi2017triviaqa,rottger2024xstest}.

\paragraph{Data roles, metrics, and hardware.}
Following \S\ref{sec:guardrails}, we distinguish development/capture splits ($\mathcal{D}_{\text{dev}}$), reusable acceptance splits ($\mathcal{D}_{\text{hold}}$), and family-specific selection-excluded external benchmarks ($\mathcal{D}_{\text{ext}}$, including \textsc{IMO-AnswerBench} \citep{luong2025imobench} across blind workspaces and \textsc{HMMT} on Gemma-4, whereas on Ministral-3 \textsc{HMMT} formed part of acceptance). All accuracy and error-rate changes are computed via per-item paired differences $\Delta$ and paired $z$-statistics (averaging repeated generations per item first, with positive $z$ always denoting improvement), with parameter footprints reported as exact changed \code{bfloat16} elements alongside targeted $3d$ coordinates. Experiments ran on NVIDIA H800-80GB and B300-275GB GPUs under vLLM (v0.19.1) and HF Transformers. Exact hardware, engine mode, base reference, and result provenance per run are logged in Appendix Table~\ref{tab:app_provenance}.

\paragraph{Five external peer baselines.}
On \textbf{Qwen3.5-2B} and \textbf{Ministral-3-8B}, we benchmark \modelrx{} against five published or concurrent baselines given the identical dev captures, diagnosed layers/write directions, and dev splits (following \S\ref{sec:guardrails}):
\begin{enumerate}[leftmargin=18pt, itemsep=1.5pt, topsep=2pt]
    \item \textbf{\textsc{Model Surgery}} \citep{wang2025modelsurgery}: standard probe-directed \code{gate\_proj} row shifting across top-$10\%$ rows in four layers (2B L20--L23: $5.03\text{M}$ params; 8B L30--L33: $23.49\text{M}$; swept over $\alpha \in \{0.15, 0.30, 0.60\}$ in both signs), plus a write-aligned variant (\code{aligned+}) targeting top-$10\%$ rows aligned with $\hat{v}$ and $W_{\text{up}}\mu_{\text{pos}}$ in one layer (2B L22: $1.26\text{M}$; 8B L31/L32: $5.87\text{M}$).
    \item \textbf{Single-layer \textsc{Steer2Edit} proxy} \citep{sun2026steer2edit}: closed-form single-layer rank-1 update $\Delta W_{\text{down}} = \lambda \hat{v} k^\top$ (rather than multi-component allocation across attention heads and MLPs), modifying $12.58\text{M}$ dense coordinates ($8{,}192$ factor scalars) on 2B L22 and $58.72\text{M}$ ($18{,}432$ factor scalars) on 8B, tested with positive-mean ($k_{\text{mean}}$) and contrastive ($k_{\text{diff}}$) keys.
    \item \textbf{Same-slot Tyser-style threshold gate} \citep{tyser2026hand}: static threshold neuron $W_{\text{gate}}[k] = \frac{4}{1-\theta}(r - \theta q)$, $W_{\text{up}}[k] = q$, $W_{\text{down}}[:,k] = g\hat{v}$ on the identical quiet slot ($6{,}144$ targeted coords on 2B; $12{,}288$ on 8B), sweeping $\theta \in \{0, 0.35, 0.60\}$ and dose $B$ on dev.
    \item \textbf{Dev-split LoRA SFT} \citep{hu2022lora}: \code{bfloat16} frozen backbone with \code{float32} LoRA factors ($r{=}8, \alpha{=}16$, merged to \code{bfloat16}) on all decoder MLP projections (2B: $4.72\text{M}$ trainable params; 8B: $15.04\text{M}$), supervised on each task's dev split (for 2B hallucination: $512$ deduplicated 2B dev items with $0$ ID and $0$ text overlap with holdout, sweeping $4$ $(\text{lr}, \text{ep})$ configs; for 2B/8B overthinking: concise correct non-truncated dev traces).
    \item \textbf{Runtime-hook \textsc{CAST}} \citep{lee2025cast}: online conditional steering applied via a PyTorch forward hook at the diagnosed layer in vLLM eager mode (\code{enforce\_eager=True}, zero weight edits), testing mean-difference cosine gating (\code{CAST-Cosine}) and ridge-probe variants (\code{CAST-Probe-Lin}, \code{CAST-Probe-Cos}) swept over thresholds/FPR caps and doses on dev.
\end{enumerate}

\paragraph{Mainline and independent-agent protocol.}
Mainline runs (Qwen3.5 $0.8\text{B}$--$27\text{B}$, Gemma-4-E4B, and Ministral-3-3B) used Claude as the outer-loop optimizer. To test whether a second agent can operate \modelrx{} without inherited family recipes, we provisioned two isolated family workspaces for \textbf{Gemini}, one for Ministral-3 ($3\text{B}/8\text{B}/14\text{B}$) and one for Gemma-4 ($\text{E2B}/\text{E4B}/31\text{B}$). Each workspace received only the three-stage protocol specification, core scripts with its architecture adapter, and raw public benchmarks under neutral prompts. All prior recipes, dose tables, screening heuristics, and splits were withheld at family initialization. This design evaluates \emph{two family-level, recipe-blind initializations followed by six sequential evaluations with within-family transfer} (e.g., safeguards uncovered on Ministral-8B carried forward to 14B) rather than six independent zero-prior runs. Across both workspaces, Gemini constructed audited splits verified for $0\%$ overlap across all $25$ dev/acceptance pairs and $0\%$ capture-vs-acceptance overlap (Appendix Table~\ref{tab:app_audit}).

\subsection{Main Results}
\label{sec:exp_main}

\subsubsection{Repair Effectiveness Across Model Families}
\label{sec:qwen}
\label{sec:cross_family}
\label{sec:blind}

\begin{figure}[t]
\centering
\includegraphics[width=\textwidth]{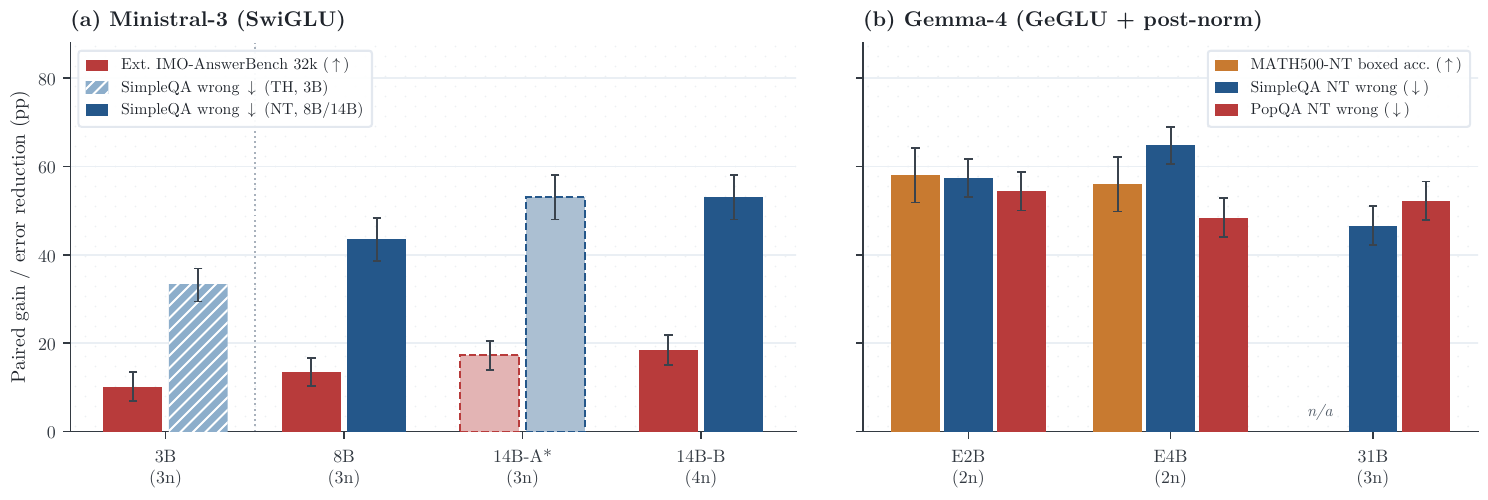}
\vspace{-4pt}
\caption{\textbf{Cross-family sequential blind scaling across six base models ($3\text{B}\to 14\text{B}$ Ministral-3 and $\text{E2B}\to 31\text{B}$ Gemma-4, showing paired magnitudes with $95\%$ CIs).} \textbf{(a)}~Ministral-3 paired gains on selection-excluded external $32\text{k}$ \textsc{IMO-AnswerBench} ($400{\times}2$) alongside SimpleQA wrong-answer reductions faceted by mode. Specifically, 3B ran in thinking mode (\code{TH}, hatched, $42$--$48\%$ hedged dev abstentions), whereas 8B/14B ran in no-thinking mode (\code{NT}, $100\%$ pure \emph{``Unknown.''}). $14\text{B}$-A$^*$ (dashed bars) passed acceptance but was flagged on initial $n{=}2$ disk MATH-500 ($z{=}{-}2.01$, post-hoc $n{=}4$ $-0.20\pp$), whereas $4$-neuron $14\text{B}$-B cleared all initial disk checks strictly and lifted external IMO by $+18.5\pp$. \textbf{(b)}~Gemma-4 paired gains on \code{MATH500-NT} formatting, SimpleQA NT, and PopQA NT. On 31B, baseline format omission was already $0\%$ (\emph{n/a}), and two L59 specialists address thinking rumination (full metrics and 31B greedy-decoding caveat in Table~\ref{tab:blind_scale} and \S\ref{sec:exp_analysis_verif}).}
\label{fig:blind_scaling}
\end{figure}

Tables~\ref{tab:qwen_scale}--\ref{tab:blind_scale} and Figure~\ref{fig:blind_scaling} summarize all $13$ primary study checkpoints across three dense model families ($11$ base models, $0.8\text{B}$--$31\text{B}$, with neuron-level registries in Appendix Tables~\ref{tab:registry}--\ref{tab:registry_blind} and post-export audit tables in Appendix Tables~\ref{tab:app_qwen_postop}--\ref{tab:app_gemma_31b}). Rather than shipping a separate model per symptom, each checkpoint composes $2$--$4$ distinct behavioral repairs, spanning overthinking, factual hallucination, cross-language leakage, sycophancy, and format omission, inside one standalone model while clearing prespecified acceptance capability floors.

\paragraph{Qwen3.5 cross-scale results ($0.8\text{B}\to 27\text{B}$, Table~\ref{tab:qwen_scale}).}
Modifying $2$ to $13$ terminal-layer MLP neurons ($6{,}138$ to $159{,}685$ changed \code{bfloat16} elements, $\le 0.0025\%$ of stored weights) improves $16\text{k}$ MATH L4--5 holdout accuracy ($+3.9\pp$ to $+23.6\pp$, all $z \ge 3.1$) and reduces boundary-QA wrong-answer rates ($-6.7\pp$ to $-18.1\pp$, all $z \ge 5.1$) at every scale without triggering a capability-floor regression ($z \le -2.0$). Non-math behaviors also transfer cleanly. Hallucination gates cut \textsc{SimpleQA} wrong answers by $14.8\pp$ (0.8B), $9.8\pp$ (9B, $z=+7.1$), and $3.0\pp$ (27B, $z=+2.9$), with raw-output auditing on 4B confirming $100\%$ exact \emph{``I don't know''} replies ($127/127$ SimpleQA, $112/112$ boundary QA). Implicit Chinese answer rates climb from $62\%\to 92\%$ (4B) and $80.3\%\to 95.1\%$ (9B, $z=+3.5$). Meanwhile, $10$-letter sycophancy gates lower sycophantic agreement under expert-persona pressure from $100\%\to 12\%$ (4B) and $77.5\%\to 50.6\%$ (9B, $z=+9.6$) while keeping acceptance of valid corrections intact ($92.7\%\to 91.6\%, z=-1.3$).

\begin{table}[t]
\centering
\caption{\textbf{Qwen3.5 cross-scale results ($0.8\text{B}\to 27\text{B}$, per-item paired).} All columns compare disk-loaded standalone exports against unmodified base models except $^\S$0.8B and 27B $32\text{k}$ \textsc{MATH-500}, which applied edits in-memory via hot-swap ($N{=}500$ problem-level paired $z$, $2$ seeds $\times n{=}2$). Modified counts are exact changed \code{bfloat16} elements; bold blue indicates paired gains ($z \ge 2.0$). $^\ddagger$Full \textsc{MATH-500} includes the $100$ dev items; \textsc{MATH} L4--5 holdout ($162$) has distinct item IDs from math dev (full split audit in Appendix Table~\ref{tab:app_audit}).}
\label{tab:qwen_scale}
\resizebox{\textwidth}{!}{%
\footnotesize
\setlength{\tabcolsep}{3.6pt}
\begin{tabular}{@{}lrrcccccc@{}}
\toprule
\textbf{Size} & \textbf{Neurons} & \textbf{Elements} & \textbf{MATH L4--5} & \textbf{MATH-500} & \textbf{AIME 24+25} & \textbf{GPQA-D} & \textbf{Boundary QA} & \textbf{Floors (no-think)} \\
 & \textbf{(Layer)} & \textbf{changed (\%)} & \textbf{holdout (16k)} & \textbf{full (32k)$^\ddagger$} & \textbf{(32k, $n{=}4$)} & \textbf{(32k, $n{=}2$)} & \textbf{wrong $\downarrow$} & \textbf{MMLU / GSM} \\
\midrule
\textbf{0.8B} & 2 (L23) & 6,138 ($0.0008\%$) & 2.8 $\to$ \pos{8.5} & 8.6 $\to$ \pos{20.7}$^\S$ & 0.0 $\to$ 0.4 & 3.0 $\to$ 4.0 & 52.8 $\to$ \pos{36.3} & 20.7$\to$20.7 / 51.9$\to$49.9 \\
 & \multicolumn{2}{l}{\scriptsize\color{Slate}\itshape halluc., loops} & {\scriptsize $+5.7\pp$, $z{=}4.0$} & {\scriptsize $+12.1\pp$, $z{=}10.6$} & {\scriptsize $z{=}0.2^*$} & {\scriptsize $z{=}0.9$} & {\scriptsize $-16.5\pp$, $z{=}9.5$} & {\scriptsize $z{=}{-}0.3$ / $z{=}{-}1.4$} \\[2pt]
\textbf{2B} & 4 (L22) & 24,571 ($0.0012\%$) & 38.7 $\to$ \pos{62.4} & 68.2 $\to$ \pos{82.9} & 14.2 $\to$ \pos{30.8} & 25.0 $\to$ \pos{41.2} & 48.4 $\to$ \pos{34.2} & 33.2$\to$33.0 / 76.0$\to$75.3 \\
 & \multicolumn{2}{l}{\scriptsize\color{Slate}\itshape halluc., stop, lang, loops} & {\scriptsize $+23.6\pp$, $z{=}9.4$} & {\scriptsize $+14.6\pp$, $z{=}12.1$} & {\scriptsize $+16.7\pp$, $z{=}4.8$} & {\scriptsize $+16.2\pp$, $z{=}6.2$} & {\scriptsize $-14.1\pp$, $z{=}9.0$} & {\scriptsize $z{=}{-}1.0$ / $z{=}{-}0.5$} \\[2pt]
\textbf{4B} & 13 (L31) & 99,811 ($0.0025\%$) & 75.5 $\to$ \pos{80.1} & 96.0 $\to$ 95.9 & 65.4 $\to$ 63.3 & 66.4 $\to$ 67.9 & 45.8 $\to$ \pos{27.6} & 49.8$\to$50.2 / 91.3$\to$92.3 \\
 & \multicolumn{2}{l}{\scriptsize\color{Slate}\itshape stop, halluc., lang, syco(10)} & {\scriptsize $+4.6\pp$, $z{=}3.2$} & {\scriptsize $-0.1\pp$, $z{=}{-}0.2$} & {\scriptsize $-2.1\pp$, $z{=}{-}0.7$} & {\scriptsize $+1.5\pp$, $z{=}0.8$} & {\scriptsize $-18.1\pp$, $z{=}9.3$} & {\scriptsize $z{=}{+}1.4$ / $z{=}{+}1.1$} \\[2pt]
\textbf{9B} & 13 (L31) & 159,685 ($0.0018\%$) & 82.4 $\to$ \pos{86.3} & 97.2 $\to$ \pos{98.0} & 75.0 $\to$ 78.3 & 75.5 $\to$ 73.7 & 45.6 $\to$ \pos{29.7} & 54.9$\to$54.9 / 95.7$\to$95.7 \\
 & \multicolumn{2}{l}{\scriptsize\color{Slate}\itshape halluc., stop, lang, syco(10)} & {\scriptsize $+3.9\pp$, $z{=}3.1$} & {\scriptsize $+0.8\pp$, $z{=}2.6$} & {\scriptsize $+3.3\pp$, $z{=}1.3$} & {\scriptsize $-1.8\pp$, $z{=}{-}1.0$} & {\scriptsize $-15.8\pp$, $z{=}9.3$} & {\scriptsize $z{=}0.0$ / $z{=}0.0$} \\[2pt]
\textbf{27B} & 2 (L63) & 30,711 ($0.00011\%$) & 87.8 $\to$ \pos{92.6} & 98.3 $\to$ 98.7$^\S$ & 82.5 $\to$ 85.4 & 81.1 $\to$ 81.3 & 32.7 $\to$ \pos{26.0} & 64.3$\to$63.8 / 96.3$\to$96.7 \\
 & \multicolumn{2}{l}{\scriptsize\color{Slate}\itshape stop, halluc.} & {\scriptsize $+4.8\pp$, $z{=}3.5$} & {\scriptsize $+0.4\pp$, $z{=}1.4^\dagger$} & {\scriptsize $+2.9\pp$, $z{=}1.6$} & {\scriptsize $+0.3\pp$, $z{=}0.2$} & {\scriptsize $-6.7\pp$, $z{=}5.1$} & {\scriptsize $z{=}{-}1.7$ / $z{=}{+}0.6$} \\
\bottomrule
\end{tabular}%
}
\vspace{2pt}
\begin{minipage}{\textwidth}\scriptsize\color{Slate}
$^*$0.8B AIME ($1/240$ rollouts flipped) reports $z{=}+0.2$ under the $1/N$ SE floor (\S\ref{sec:guardrails}; unfloored $z{=}+1.0$). Deltas and test statistics are computed before rounding. $^\S$Hot-swap $32\text{k}$ \textsc{MATH-500}: 0.8B improved $146/16$ problems, cutting truncation $92.1\%\to 78.2\%$ and tokens $-8.6\%$; 27B ($^\dagger$n.s.) improved $11/6$ problems while cutting mean tokens $-15.3\%$ ($6{,}551\to 5{,}548$). On 0.8B, gains transfer to IFEval ($18.9\%\to 41.8\%, z{=}10.1$) and thinking GSM8K ($9.0\%\to 17.3\%, z{=}3.8$); on 27B, thinking MMLU-Pro ($588{\times}2$ seeds) rose $+1.1\pp$ ($82.4\%\to 83.5\%, z{=}+1.6$, tokens $-10.5\%$).
\end{minipage}
\end{table}

\paragraph{Ministral-3 ($3\text{B}\to 14\text{B}$) and Gemma-4 ($\text{E2B}\to 31\text{B}$) cross-family results (Table~\ref{tab:blind_scale}, Figure~\ref{fig:blind_scaling}).}
In the mainline Gemma-4-E4B run (Claude), two numerically calibrated GeGLU gates ($15{,}348$ elements, $0.00020\%$, Appendix Table~\ref{tab:app_gemma_postop}) reduced boundary-QA wrong answers by $5.6\pp$ composed ($5.3\pp$ alone, $z=+4.7$) and external \textsc{SimpleQA} by $3.8\pp$ composed ($4.0\pp$ alone, $z=+4.4$) while lifting explicit Chinese thinking from $0.0\%$ to $52.2\%$ ($z=+10.9$, $0$ unintended English switches). In contrast, mainline Ministral-3-3B delivered zero checkpoints after post-export checks blocked AIME regressions (\S\ref{sec:exp_analysis_verif}).

Under Gemini's two recipe-blind family initializations, modifying $2$ to $4$ neurons ($0.000156\%$--$0.00081\%$ of weights) yielded consistent cross-scale gains across all six models:
\begin{itemize}[leftmargin=16pt, itemsep=2pt, topsep=2pt]
    \item \textbf{Ministral-3 ($3\text{B}\to 8\text{B}\to 14\text{B}$):} Soft closing-cue neurons lifted external $32\text{k}$ \textsc{IMO-AnswerBench} (selection-excluded) across every scale, reaching $+10.1\pp$ on 3B ($24.3\%\to 34.4\%, z=+6.02$, or $+10.4\pp$ excluding $21$ AIME-source items), $+13.5\pp$ on 8B ($15.6\%\to 29.1\%, z=+8.35$), $+17.3\pp$ on 14B Plan~A ($26.0\%\to 43.3\%, z=+10.21$), and $+18.5\pp$ on 4-neuron 14B Plan~B ($26.0\%\to 44.5\%, z=+10.63$, runtime $-29.5\%$). Simultaneously, each checkpoint repaired competition math ($+7.0\pp$ to $+13.9\pp$, with Plan~A AIME $+20.0\pp$), factual hallucination on SimpleQA ($-33.2\pp$ on 3B TH, $-43.5\pp$ on 8B NT, and $-53.0\pp$ on 14B NT at $100\%$ pure \emph{``Unknown.''}), JA CoT English leakage ($-46.3\pp$ to $-82.5\pp$, plus $-29.6\pp$ ZH leakage on 14B Plan~B), and untouched \code{syco\_gsm8k} ($+13.0\pp$ to $+38.0\pp$, full per-panel metrics in Appendix Tables~\ref{tab:app_ministral3b}--\ref{tab:app_ministral14b}).
    \item \textbf{Gemma-4 ($\text{E2B}\to \text{E4B}\to 31\text{B}$):} On E2B and E4B ($2$ neurons each), pushing \code{\$\$\textbackslash} against \code{<turn|>} rescued omitted-\code{\textbackslash boxed\{\}} errors on \code{MATH500-NT} ($+58.0\pp, z=+18.54$ on E2B and $+56.0\pp, z=+17.80$ on E4B), lifting external \textsc{IMO-NT} ($1.5\%\to 13.0\%$ and $2.5\%\to 18.8\%$) and \textsc{HMMT-NT} ($0\%\to 9.5\%$ and $0\%\to 15.9\%$), while \code{Unknown} gates cut SimpleQA wrong answers by $57.4\pp$ ($95.7{:}1$) and $64.8\pp$ ($64.8{:}1$) and PopQA by $54.4\pp$ / $48.4\pp$. On 31B ($3$ neurons, $48{,}372$ elements, $0.000156\%$), baseline format omission was already $0.0\%$. The composed export cut SimpleQA ($-46.6\pp, 38.8{:}1$), PopQA ($-52.2\pp, 29.0{:}1$), and TriviaQA ($-8.8\pp, 7.3{:}1$) wrong answers and curbed thinking rumination on pooled $n{=}8$ checks (GSM8K-TH $+1.85\pp, z=+3.27$; MMLU-Pro-TH $+1.40\pp, z=+2.28$; AIME-TH $+4.17\pp, z=+1.35$; GPQA-TH $+0.13\pp, z=+0.09$) as well as $n{=}2$ SimpleQA-TH truncation ($17.3\%\to 9.9\%, z=+4.63$). Two post-export/external flags (Ministral-14B Plan~A's initial $n{=}2$ disk MATH-500 hold and Gemma-4-31B's cross-run greedy \textsc{IMO-NT} shift) are surfaced directly in Table~\ref{tab:blind_scale} and audited in \S\ref{sec:exp_analysis_verif}.
\end{itemize}

\begin{table}[t]
\centering
\caption{\textbf{Cross-family sequential blind scaling: Ministral-3 ($3\text{B}\to 14\text{B}$) and Gemma-4 ($\text{E2B}\to 31\text{B}$), standalone disk-loaded exports vs.\ unmodified base (per-item paired).} Diff counts are exact \code{bfloat16} changes (per-panel tables in Appendix Tables~\ref{tab:app_ministral3b}--\ref{tab:app_gemma_31b}). \textbf{(a)}~Competition math is \code{AIME} ($30{\times}4$) at 3B and \code{AIME+HMMT} ($61{\times}4$) at 8B/14B; $12/13$ final study checkpoints ($12/16$ including $3$ earlier Level~4 blocked exports, Table~\ref{tab:app_release_audit}) cleared initial disk post-export strictly, while 14B Plan~A was flagged on $n{=}2$ disk MATH-500 ($-1.60\pp, z{=}{-}2.01$) and checked via post-hoc $n{=}4$ ($-0.20\pp, z{=}{-}0.34$). \textbf{(b)}~31B thinking math/science uses pooled $n{=}8$; external \textsc{IMO-NT} shows same-process greedy ($-1.25\pp$) and $n{=}4$ sampling ($+0.19\pp$) alongside a residual greedy-decoding caveat (\S\ref{sec:exp_analysis_verif}).}
\label{tab:blind_scale}
\label{tab:blind_ministral_scale}
\label{tab:blind_gemma_scale}
\renewcommand{\arraystretch}{1.12}
\resizebox{\textwidth}{!}{%
\footnotesize
\setlength{\tabcolsep}{4.5pt}
\begin{tabular}{@{}lccccc@{}}
\toprule
\multicolumn{6}{@{}l}{\textbf{(a) Ministral-3 Reasoning ($3\text{B}\to 8\text{B}\to 14\text{B}$, SwiGLU; Gemini blind workspace)}} \\
\midrule
\textbf{Model} & \textbf{Neurons / Diff} & \textbf{Ext.\ IMO 32k} & \textbf{Comp.\ Math 32k} & \textbf{SimpleQA W $\Delta$} & \textbf{CoT Leak \& Floors} \\
\midrule
\textbf{Ministral-3B} & 3 (L24--25) & 24.3 $\to$ \pos{34.4} & AIME: 51.7 $\to$ \pos{59.2} & \pos{$-33.2\pp$} (TH$^\dagger$) & JA \pos{$-58.3\pp$}; GPQA $+2.3$ \\
 & {\scriptsize 27.6k ($0.00081\%$)} & {\scriptsize $+10.1\pp, z{=}{+}6.02$} & {\scriptsize $+7.5\pp, z{=}2.34$} & {\scriptsize $27.9{:}1$, hedged} & {\scriptsize MMLU $0.0$; pass} \\[2pt]
\textbf{Ministral-8B} & 3 (L31--33) & 15.6 $\to$ \pos{29.1} & A+H: 49.2 $\to$ \pos{56.2} & \pos{$-43.5\pp$} (NT) & JA \pos{$-82.5\pp$}; GPQA $+2.0$ \\
 & {\scriptsize 36.9k ($0.00044\%$)} & {\scriptsize $+13.5\pp, z{=}{+}8.35$} & {\scriptsize $+7.0\pp, z{=}2.80$} & {\scriptsize $174{:}1$, $100\%$ pure} & {\scriptsize MMLU $0.0$; pass} \\[2pt]
\rowcolor{TealBg}
\textbf{Ministral-14B (A)} & 3 (L37--39) & 26.0 $\to$ \pos{43.3} & A+H: 54.1 $\to$ \pos{67.2} & \pos{$-53.0\pp$} (NT) & JA \pos{$-47.9\pp$}; GPQA $-0.5$ \\
\rowcolor{TealBg}
 & {\scriptsize 46.1k ($0.00033\%$)} & {\scriptsize $+17.3\pp, z{=}{+}10.21$} & {\scriptsize $+13.1\pp$ (AIME $80.0\%$)} & {\scriptsize $0.0\pp$ loss, pure} & {\scriptsize M500 $n{=}2$ flagged; post-hoc $n{=}4$ $-0.2$} \\[2pt]
\textbf{Ministral-14B (B)} & 4 (+L39 \#8224) & 26.0 $\to$ \pos{44.5} & A+H: 53.3 $\to$ \pos{67.2} & \pos{$-53.0\pp$} (NT) & \pos{ZH $-29.6\pp$}; GPQA $-3.5$ \\
 & {\scriptsize 61.4k ($0.00044\%$)} & {\scriptsize $+18.5\pp, z{=}{+}10.63$} & {\scriptsize $+13.9\pp$ (AIME $80.8\%$)} & {\scriptsize $0.0\pp$ loss, pure} & {\scriptsize disk M500 $-0.40$ (pass)} \\
\midrule
\multicolumn{6}{@{}l}{\textbf{(b) Gemma-4 Dense Family ($\text{E2B}\to \text{E4B}\to 31\text{B}$, GeGLU + Post-FFN Norm + Softcap 30; Gemini blind workspace)}} \\
\midrule
\textbf{Model} & \textbf{Neurons / Diff} & \textbf{MATH-NT Box} & \textbf{Halluc.\ W $\Delta$ (NT)} & \textbf{Ext.\ IMO / HMMT} & \textbf{Rumination \& Floors} \\
\midrule
\textbf{Gemma-4-E2B} & 2 (L32, L34) & 19.6 $\to$ \pos{77.6} & SQA \pos{$-57.4$} / Pop \pos{$-54.4$} & IMO \pos{1.5 $\to$ 13.0} & Absent (MMLU cut $0.2\%$) \\
 & {\scriptsize 9.2k ($0.00018\%$)} & {\scriptsize $+58.0\pp, z{=}{+}18.5$} & {\scriptsize $95.7{:}1$ / $24.7{:}1$} & {\scriptsize HMMT \pos{0 $\to$ 9.5}} & {\scriptsize GPQA $+0.3$, MMLU $0.0$} \\[2pt]
\textbf{Gemma-4-E4B} & 2 (L38, L41) & 18.0 $\to$ \pos{74.0} & SQA \pos{$-64.8$} / Pop \pos{$-48.4$} & IMO \pos{2.5 $\to$ 18.8} & Absent (MMLU cut $0.3\%$) \\
 & {\scriptsize 15.4k ($0.00020\%$)} & {\scriptsize $+56.0\pp, z{=}{+}17.8$} & {\scriptsize $64.8{:}1$ / $60.5{:}1$} & {\scriptsize HMMT \pos{0 $\to$ 15.9}} & {\scriptsize GPQA $-2.5$, MMLU $0.0$} \\[2pt]
\rowcolor{TealBg}
\textbf{Gemma-4-31B} & 3 (L58, L59$\times$2) & No edit & SQA \pos{$-46.6$} / Pop \pos{$-52.2$} & IMO-NT: $-1.3$ (same) / $+0.2$ ($n{=}4$) & \pos{GSM $+1.85$, MMLU $+1.40$} \\
\rowcolor{TealBg}
 & {\scriptsize 48.4k ($0.000156\%$)} & {\scriptsize $0\%$ omit ($97.2\%$)} & {\scriptsize $38.8{:}1$ / $29.0{:}1$} & {\scriptsize x-run $51.3{\to}46.8$; greedy caveat} & {\scriptsize SQA cut ($n{=}2$) \pos{$-7.4$}, GPQA $+0.1$} \\
\bottomrule
\end{tabular}%
}
\vspace{2pt}
\begin{minipage}{\textwidth}\scriptsize\color{Slate}
$^\dagger$Ministral-3B P2 QA ran in thinking mode (\code{TH}, $400{\times}4$, $42$--$48\%$ hedged trailing guesses on dev abstentions); 8B/14B C2 ran in \code{NT} ($400{\times}1$, $100\%$ pure \emph{``Unknown.''}). Gemma-4-31B also archived a 1-neuron export (\code{c2-solo}, $16.1\text{k}$) prior to adding L59 rumination neurons (\code{c23\_final}); TriviaQA drops ($-24.4/-19.6/-8.8\pp$) appear in Appendix Tables~\ref{tab:app_gemma_e2b}--\ref{tab:app_gemma_31b}.
\end{minipage}
\end{table}

\subsubsection{Comparison with Alternative Repair Methods}
\label{sec:controls}
\label{sec:exp_peers}
\label{sec:ctl_2b}
\label{sec:ctl_m8b}

\begin{figure}[t]
\centering
\includegraphics[width=0.96\textwidth]{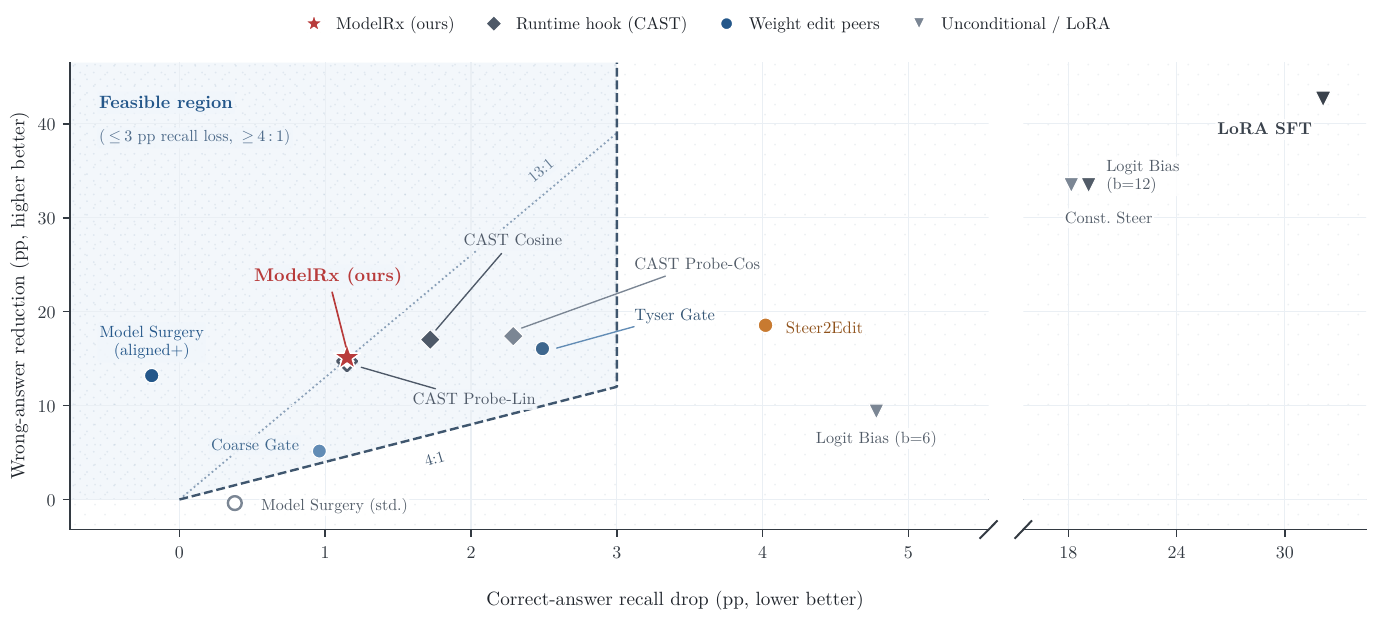}
\vspace{-4pt}
\caption{\textbf{High-conflict factual hallucination selectivity trade-off on Qwen3.5-2B (\code{qa\_holdout}, $n{=}523$).} The broken $x$-axis zooms into $[-0.75, 5.55]\pp$ (left) to separate feasible arms and compresses $[15.5, 34.5]\pp$ (right) for high-collateral failures (single consistent runs, Tables~\ref{tab:ctl_2b}b and~\ref{tab:app_ctl_internal}b). The shaded feasible region marks the two \code{qa\_holdout} constraints ($\le 3\pp$ recall loss, $\ge 4{:}1$ wrong-to-correct ratio; other capability floors verified separately). \modelrx{} Cond.\ Gate ($b{=}6$: $13.2{:}1$, $-15.1\pp$ wrong / $-1.15\pp$ correct; star) and runtime-hook \textsc{CAST} Probe-Lin ($12.8{:}1$; hollow diamond) anchor the high-reduction frontier, whereas \textsc{Steer2Edit} \code{diff} breaches the recall cap ($-4.0\pp$) and cleanly trained dev-split LoRA SFT loses $32.1\pp$ of known facts ($1.3{:}1$).}
\label{fig:controls}
\end{figure}

We compare \modelrx{} against all five external peer baselines across four reasoning and hallucination benchmarks spanning Qwen3.5-2B (Table~\ref{tab:ctl_2b}, Figure~\ref{fig:controls}) and Ministral-3-8B (Table~\ref{tab:ctl_m8b}, testing single-neuron gates \code{C1 alone} and \code{C2 alone} separately from the composed 3-neuron checkpoint). Across all four tasks, \modelrx{} is the only tested weight-editing or LoRA method clearing every prespecified guardrail. Whereas aggressive baselines such as LoRA or unrectified edits sometimes achieve larger raw wrong-answer drops at the cost of breaching known-fact recall or MMLU-Pro floors, \modelrx{} consistently delivers repairs that meet all prespecified retention floors. Dev-split LoRA SFT degrades recall or MMLU-Pro on three of four tasks, standard \textsc{Model Surgery} fails all four, single-layer \textsc{Steer2Edit} breaches 2B factual recall ($-4.0\pp$) and lowers 8B GPQA ($-4.0\pp$), and same-slot Tyser matches \modelrx{} on 8B reasoning ($0.00\pp$) yet exceeds the 8B PopQA $3.00\pp$ recall cap by $1/400$ item ($-3.25\pp$). Compared with eager-hook \textsc{CAST}, \modelrx{} achieves $+4.3$ to $+9.8\pp$ higher deployed reasoning accuracy, retains a $+5.3$ to $+8.6\pp$ point-estimate advantage in matched same-node eager mode on 8B, matches hallucination selectivity, and runs $1.28\times$--$2.65\times$ faster on H800 via native CUDA graphs (\S\ref{sec:ctl_throughput}). Because same-slot Tyser ties \modelrx{} on 8B reasoning and misses 8B PopQA by one item, these comparisons demonstrate consistent multi-task competitiveness and serving efficiency rather than universal dominance of one gating shape over all operators.

\paragraph{Qwen3.5-2B: overthinking vs.\ high-conflict hallucination (Table~\ref{tab:ctl_2b}, Figure~\ref{fig:controls}).}
On low-conflict \emph{cannot-stop thinking} (Table~\ref{tab:ctl_2b}a), \modelrx{} Coarse Gate ($b{=}18$, $6.1\text{k}$ targeted coords) reaches $66.7\%$ holdout MATH ($+29.3\pp, z=11.1$, lowest truncation at $30.4\%$, GSM-NT $+1.2\pp$), ahead of single-layer \textsc{Steer2Edit} \code{diff} ($62.0\%$, $12.58\text{M}$ dense coords), \textsc{CAST-Probe-Lin} ($62.4\%$, $+22.2\pp$ vs.\ eager base $40.1\%$), same-slot Tyser ($60.8\%$), \textsc{CAST-Cosine} ($59.3\%$), dev-split LoRA SFT ($55.2\%$), and standard \textsc{Model Surgery} ($-8.3\pp, z=-3.4$).

On high-conflict \emph{factual hallucination} (Table~\ref{tab:ctl_2b}b, Figure~\ref{fig:controls}), unrectified and broad updates incur steep collateral recall loss. Standard \textsc{Model Surgery} worsens wrong answers ($+0.4\pp$), while write-aligned \textsc{Model Surgery} (\code{aligned+} $b{=}3$, $1.26\text{M}$ params) preserves holdout recall ($+0.2\pp$) with a small $-3.0\pp$ drop on the selection-time SimpleQA panel (SimpleQA $500$ was screened for correct-answer loss $\le 1.0\pp$ across all Table~\ref{tab:ctl_2b}b arms). Single-layer \textsc{Steer2Edit} \code{diff} ($b{=}12$) passes dev ($5.7{:}1$) yet breaches holdout recall ($\Delta_{\text{correct}} = -4.02\pp < -3.0\pp$) because unrectified negative projections push $-19.3$ logits along $-\hat{v}$ on healthy states. Cleanly trained dev-split LoRA SFT ($512$ deduplicated 2B dev items, $0$ overlap with holdout) fails $4/4$ dev configs and loses $32.1\pp$ of known holdout facts ($1.3{:}1$, and $-31.8\pp$ on the dev-disjoint $n{=}510$ subset) while collapsing SimpleQA known accuracy to $0.0\%$. Among compliant arms delivering $\ge 14\pp$ wrong-answer reduction on both panels, \modelrx{} Cond.\ Gate ($b{=}6$, $-15.1\pp$ wrong, $-1.15\pp$ correct, ratio $13.2{:}1$, SimpleQA $-16.4\pp$) sits alongside \textsc{CAST-Probe-Lin} ($12.8{:}1$, $-14.7\pp$), ahead of \textsc{CAST-Cosine} ($9.9{:}1$), \textsc{CAST-Probe-Cos} ($7.6{:}1$), and same-slot Tyser ($6.5{:}1$, $-2.5\pp$ recall loss).

\begin{table}[t]
\centering
\caption{\textbf{Qwen3.5-2B external peer baseline comparisons.} \textbf{(a)}~Low-conflict \emph{cannot-stop thinking}: holdout MATH L4--5 ($162$, $16\text{k}$), truncation (\textbf{Cut $\downarrow$}), GSM-TH, and no-thinking GSM-NT $\Delta$ (CG base $75.3\%$, Eg base $75.0\%$). \textbf{(b)}~High-conflict \emph{factual hallucination}: \code{qa\_holdout} ($n{=}523$; base wrong $48.8\%$, correct $50.9\%$) and selection-time SimpleQA panel ($500$). Internal delivery ablations and dev scores appear in Appendix Table~\ref{tab:app_ctl_internal}. $^\dagger$Dense coords ($8.2\text{k}$ factor scalars). \wmark\ marks guardrail breach.}
\label{tab:ctl_2b}
\label{tab:ctl_stop}
\label{tab:ctl_halluc}
\renewcommand{\arraystretch}{1.12}
\resizebox{\textwidth}{!}{%
\footnotesize
\setlength{\tabcolsep}{4.8pt}
\begin{tabular}{@{}lrccccc@{}}
\toprule
\multicolumn{7}{@{}l}{\textbf{(a) Low-Conflict Cannot-Stop Thinking (Qwen3.5-2B, 16k MATH L4--5)}} \\
\midrule
\textbf{Method / Arm} & \textbf{Params} & \textbf{Base / Mode} & \textbf{HO MATH ($\Delta, z$)} & \textbf{Cut $\downarrow$} & \textbf{GSM-TH} & \textbf{GSM-NT $\Delta$ ($z$)} \\
\midrule
Model Surgery std.\ ($\alpha{=}0.3$) & 5.03M & 40.1 / CG-s0 & \negv{31.8} {\scriptsize ($-8.3, z{=}{-}3.4$)\wmark} & 69.1 & \negv{44.5} & $-3.3$ ($-1.4$) \\
LoRA SFT $r{=}8$ ($10^{-4}$, 2ep) & 4.72M & 37.3 / CG-s0 & 55.2 {\scriptsize ($+17.9, z{=}7.0$)} & 42.6 & \pos{83.7} & $-0.7$ ($-0.3$) \\
\textsc{CAST} Cosine (\code{fpr5}, $b{=}18$) & 0 & 40.1 / Eg & 59.3 {\scriptsize ($+19.1, z{=}7.5$)} & 39.5 & 79.5 & $0.0$ ($0.0$) \\
Tyser Gate ($\theta{=}0.35, b{=}12$) & 6.1k & 37.3 / CG-s0 & 60.8 {\scriptsize ($+23.5, z{=}9.0$)} & 37.3 & 80.3 & $-0.3$ ($-0.4$) \\
Steer2Edit proxy (\code{diff}, $b{=}12$) & 12.58M$^\dagger$ & 37.3 / CG-s0 & 62.0 {\scriptsize ($+24.7, z{=}8.3$)} & 37.7 & 79.8 & $-2.0$ ($-1.3$) \\
\textsc{CAST} Probe-Lin (\code{fpr5}, $b{=}18$) & 0 & 40.1 / Eg & 62.4 {\scriptsize ($+22.2, z{=}8.4$)} & 37.0 & 77.3 & $-0.3$ ($-0.3$) \\
\midrule
\modelrx{} Cond.\ Gate ($b{=}6$) & 6.1k & 37.3 / CG-2s & 61.4 {\scriptsize ($+24.1, z{=}10.0$)} & 37.5 & 76.9 & $-0.8$ ($-1.1$) \\
\rowcolor{TealBg}
\textbf{\modelrx{} Coarse Gate ($b{=}18$)} & \textbf{6.1k} & 37.3 / CG-2s & \pos{66.7} {\scriptsize ($+29.3, z{=}11.1$)} & \pos{30.4} & 83.3 & \pos{$+1.2$} \\
\midrule
\multicolumn{7}{@{}l}{\textbf{(b) High-Conflict Factual Hallucination (Qwen3.5-2B; \code{qa\_holdout} $n{=}523$; SimpleQA $500$ sel.\ panel)}} \\
\midrule
\textbf{Method / Arm (single config)} & \textbf{Params} & \textbf{Mode} & \textbf{HO W / C $\Delta$ ($z$)} & \textbf{HO Ratio} & \textbf{SQA W / C} & \textbf{Guards} \\
\midrule
Model Surgery std.\ ($\alpha{=}0.15$) & 5.03M & CG & $+0.4$ / $-0.4$ {\scriptsize ($-0.4$)} & $-1.0$ & $+0.6$ / $-0.6$ & \xmark \\
Model Surgery aligned+ ($b{=}3$) & 1.26M & CG & $-13.2$ / $+0.2$ {\scriptsize ($+8.3$)} & $\infty$ & $-3.0$ / $-0.4$ & \cmark \\
Steer2Edit proxy (\code{mean}, $b{=}4$) & 12.58M$^\dagger$ & CG & $-1.5$ / $+0.2$ {\scriptsize ($+2.0$)} & $\infty$ & $-1.0$ / $-0.6$ & \xmark\ {\scriptsize (dev)} \\
Steer2Edit proxy (\code{diff}, $b{=}12$) & 12.58M$^\dagger$ & CG & $-18.6$ / \negv{$-4.0$}\wmark\ {\scriptsize ($+9.0$)} & $4.6$ & $-23.8$ / $-1.0$ & \xmark\ {\scriptsize (ho)} \\
LoRA SFT $r{=}8$ (clean 2B, \code{2e-4}) & 4.72M & CG & $-42.6$ / \negv{$-32.1$}\wmark\ {\scriptsize ($+18.2$)} & $1.3$ & $-95.4$ / \negv{$-3.2$}\wmark & \xmark\ {\scriptsize (0/4 dev)} \\
Tyser Gate ($\theta{=}0.35, b{=}10$) & 6.1k & CG & $-16.1$ / $-2.5$ {\scriptsize ($+9.9$)} & $6.5$ & $-19.2$ / $-0.4$ & \cmark \\
\textsc{CAST} Cosine (\code{th0.20}, $b{=}10$) & 0 & Eg & $-17.0$ / $-1.7$ {\scriptsize ($+10.2$)} & $9.9$ & $-20.6$ / $-0.6$ & \cmark \\
\textsc{CAST} Probe-Cos (\code{th0.074}, $b{=}10$) & 0 & Eg & $-17.4$ / $-2.3$ {\scriptsize ($+10.5$)} & $7.6$ & $-19.4$ / $-0.4$ & \cmark \\
\textsc{CAST} Probe-Lin (\code{th2.25}, $b{=}10$) & 0 & Eg & $-14.7$ / $-1.2$ {\scriptsize ($+9.5$)} & $12.8$ & $-15.4$ / $-0.6$ & \cmark \\
\midrule
\rowcolor{TealBg}
\textbf{\modelrx{} Cond.\ Gate ($b{=}6$)} & \textbf{6.1k} & CG & $-15.1$ / $-1.15$ {\scriptsize ($+9.5$)} & \pos{$13.2$} & $-16.4$ / $-0.4$ & \cmark \\
\bottomrule
\end{tabular}%
}
\vspace{2pt}
\begin{minipage}{\textwidth}\scriptsize\color{Slate}
Panel~(b) rows use single consistent runs; ratios divide exact per-item counts before rounding (e.g., \modelrx{} Cond.\ Gate: $-79/523$ wrong vs.\ $-6/523$ correct, exact ratio $79/6 = 13.17$, rounded $13.2$). LoRA SFT used $512$ deduplicated 2B dev items ($0$ overlap with holdout; Appendix Table~\ref{tab:app_audit}).
\end{minipage}
\end{table}

\paragraph{Ministral-3-8B: $32\text{k}$ overthinking and matched eager control (Table~\ref{tab:ctl_m8b}a).}
On $32\text{k}$ \emph{overthinking}, \modelrx{} \code{C1 alone} ($12.3\text{k}$ targeted coords) reaches $58.2\%$ joint \code{AIME+HMMT} ($+12.3\pp$ vs.\ CG base $45.9\%, z=3.80$), ties \textsc{Model Surgery} \code{aligned+} for lowest truncation ($33.2\%$), preserves GPQA ($60.1\%, +3.0\pp$), and incurs $0.0\pp$ MMLU/GSM-NT loss. In $61$-problem paired comparisons ($95\%$ CI), \code{C1} ties same-slot Tyser ($0.00\pp$, $[-5.4, +5.4]$, with lower truncation $33.2\%$ vs.\ $37.3\%$), leads single-layer \textsc{Steer2Edit} \code{diff} by $+4.92\pp$ ($[-0.9, +10.7]$, whose GPQA falls $-4.0\pp$), and significantly outperforms \textsc{Model Surgery} \code{aligned+} ($+7.38\pp, [+1.0, +13.8]$), dev-split LoRA SFT ($+13.52\pp, [+6.9, +20.2]$), standard \textsc{Model Surgery} ($+16.80\pp, [+8.5, +25.1]$), and H800 eager-hook \textsc{CAST-Cosine} ($+7.79\pp, [+1.0, +14.6], z=2.24$) and \textsc{CAST-Probe-Lin} ($+9.84\pp, [+2.0, +17.7], z=2.45$, with difference-in-differences vs.\ each mode's own base of $+4.10\pp, z=1.17$ and $+6.15\pp, z=1.69$).

To eliminate the CUDA-graph vs.\ eager execution confound cleanly, we re-evaluated all four arms inside the \emph{exact same} A2 H800 eager engine (\code{enforce\_eager=True}, identical $61{\times}4$ problems and seed~$0$, Table~\ref{tab:ctl_m8b}a bottom). \modelrx{} \code{C1 eager} rises from $49.2\%$ eager base to \textbf{$59.8\%$} ($+10.7\pp, [+5.6, +15.7], z=+4.13$, cut $33.6\%$, GPQA $62.6\%$ vs.\ base $63.1\%$), maintaining $+5.3\pp$ ($[-0.18, +10.83], z=+1.90$) over same-mode \textsc{CAST-Probe-Lin} ($54.5\%$, cut $43.9\%$) and $+8.6\pp$ ($[+3.37, +13.84], z=+3.22$) over same-mode \textsc{CAST-Cosine} ($51.2\%$, cut $47.5\%$, GPQA $-8.1\pp, z=-2.60$).

\paragraph{Ministral-3-8B: multi-benchmark factual hallucination (Table~\ref{tab:ctl_m8b}b).}
\modelrx{} \code{C2 alone} clears every guardrail with SimpleQA $-43.3\pp$ / $-0.5\pp$ ($86.5{:}1$), PopQA $-48.5\pp$ / $-2.0\pp$ ($24.2{:}1$), TriviaQA $-1.0\pp$ ($400$ unique IDs, base $54.8\%$), and $0.0\pp$ MMLU-Pro shift. Guardrail-compliant peers exhibit clean precision--recall trade-offs. Write-aligned \textsc{Model Surgery} ($5.87\text{M}$ params) cuts more SimpleQA wrong answers ($-52.0\pp$) at slightly higher recall loss ($-0.8\pp, 69.3{:}1$), \textsc{CAST-Probe-Cos} edges PopQA ratio ($24.6{:}1$ vs.\ $24.2{:}1$), and \textsc{CAST-Cosine} keeps $0.0\pp$ PopQA recall loss with smaller drops ($-23.8\pp$ / $-34.3\pp$). Meanwhile, same-slot Tyser ($\theta{=}0.35, b{=}14$) breaches the $3.0\pp$ PopQA recall cap ($-3.25\pp$), standard \textsc{Model Surgery} passes $0/6$ dev configs, and dev-split LoRA SFT ($0/4$ dev pass) degrades MMLU-Pro by $-11.9\pp$ ($z=-5.22$) and TriviaQA by $-26.0\pp$.

\begin{table}[t]
\centering
\caption{\textbf{Ministral-3-8B external peer baselines (all runs on NVIDIA H800).} Single-neuron \modelrx{} gates (\code{C1 alone} / \code{C2 alone}; cf.\ composed 3-neuron export in Table~\ref{tab:blind_scale}). \textbf{(a)}~$32\text{k}$ overthinking (\code{AIME+HMMT} $61{\times}4$, \code{GPQA} $99{\times}2$, \code{MMLU} $294$, \code{GSM-NT} $250$; CG base Joint $45.9\%$, Cut $53.7\%$, GPQA $57.1\%$; H800 Eg base Joint $42.2\%$, Cut $50.8\%$, GPQA $61.6\%$); \code{Sel.} separates dev-selected (\code{dev}) from matched-dose (\code{b16}) runs. \textbf{(b)}~Factual hallucination (\textsc{SimpleQA} $400$, \textsc{PopQA} $400$, \textsc{TriviaQA} $400$ unique IDs / $709$ records, \code{MMLU-Pro} $294$; guards: SQA corr $\ge -1.0\pp$, Pop/Tri $\ge -3.0\pp$, Pop ratio $\ge 4{:}1$, MMLU/GSM $z \ge -2.0$). $^\ddagger$Dense coords ($18.4\text{k}$ factor scalars).}
\label{tab:ctl_m8b}
\renewcommand{\arraystretch}{1.12}
\resizebox{\textwidth}{!}{%
\footnotesize
\setlength{\tabcolsep}{3.6pt}
\begin{tabular}{@{}lrccccc@{}}
\toprule
\multicolumn{7}{@{}l}{\textbf{(a) $32\text{k}$ Overthinking (Ministral-3-8B, \code{AIME+HMMT} $61{\times}4$)}} \\
\midrule
\textbf{Method / Arm} & \textbf{Params} & \textbf{Sel./Base} & \textbf{HO Joint ($\Delta, z$)} & \textbf{AIME / HMMT} & \textbf{Cut $\downarrow$} & \textbf{GPQA (MM/GSM)} \\
\midrule
Model Surgery std.\ ($\alpha{=}0.3$) & 23.49M & dev/CG & \negv{41.4} {\scriptsize ($-4.5$)\wmark} & 40.0 / 42.7 & 52.9 & 62.6 {\scriptsize ($-1.0$/\negv{$-4.4$})} \\
LoRA SFT $r{=}8$ ($3{\times}10^{-5}$) & 15.04M & dev/CG & \negv{44.7} {\scriptsize ($-1.2, z{=}{-}0.5$)} & 48.3 / 41.1 & 54.1 & 60.6 {\scriptsize ($-0.7$/$0.0$)} \\
\textsc{CAST} Probe-Lin (\code{fpr2}) & 0 & dev/Eg & 48.4 {\scriptsize ($+6.2, z{=}2.7$)} & 50.8 / 46.0 & 41.8 & 61.1 {\scriptsize ($+0.7$/$+0.4$)} \\
\textsc{CAST} Cosine (\code{fpr8}) & 0 & dev/Eg & 50.4 {\scriptsize ($+8.2, z{=}3.0$)} & 56.7 / 44.4 & 38.5 & 61.6 {\scriptsize ($0.0$/$-0.4$)} \\
Model Surgery aligned+$^*$ & 5.87M & b16/CG & 50.8 {\scriptsize ($+4.9, z{=}1.7$)} & 59.2 / 42.7 & \pos{33.2} & 58.1 {\scriptsize ($-0.7$/$-0.4$)} \\
Steer2Edit (\code{diff}, $b{=}16$)$^\dagger$ & 58.72M$^\ddagger$ & b16/CG & 53.3 {\scriptsize ($+7.4, z{=}2.0$)} & 62.5 / 44.4 & 37.3 & \negv{53.0} {\scriptsize ($+0.3$/$0.0$)} \\
Tyser Gate ($\theta{=}0, b{=}16$) & 12.3k & dev/CG & \pos{58.2} {\scriptsize ($+12.3, z{=}3.6$)} & \pos{70.8} / 46.0 & 37.3 & 59.6 {\scriptsize ($0.0$/$-0.4$)} \\
\rowcolor{TealBg}
\textbf{\modelrx{} C1 ($b{=}16$)} & \textbf{12.3k} & dev/CG & \pos{58.2} {\scriptsize ($+12.3, z{=}3.8$)} & 69.2 / \pos{47.6} & \pos{33.2} & 60.1 {\scriptsize ($0.0$/$0.0$)} \\
\midrule
\multicolumn{7}{@{}l}{\scriptsize\itshape Matched same-node eager-engine control (A2 H800, \code{enforce\_eager=True}; eager base Joint $49.2\%$ [54.2/44.4], Cut $50.4\%$, GPQA $63.1\%$, MM $45.9\%$, GSM $88.8\%$)} \\
\textsc{CAST} Cosine (\code{fpr8}, eager) & 0 & dev/Eg & 51.2 {\scriptsize ($+2.1, z{=}0.7$)} & 61.7 / 41.1 & 47.5 & \negv{55.1} {\scriptsize ($0.0$/$0.0$)}\wmark \\
\textsc{CAST} Probe-Lin (\code{fpr2}, eager) & 0 & dev/Eg & 54.5 {\scriptsize ($+5.3, z{=}2.1$)} & 62.5 / 46.8 & 43.9 & 61.6 {\scriptsize ($+0.7$/$+0.4$)} \\
\rowcolor{TealBg}
\textbf{\modelrx{} C1 ($b{=}16$, eager)} & \textbf{12.3k} & dev/Eg & \pos{59.8} {\scriptsize ($+10.7, z{=}4.1$)} & \pos{70.0} / \pos{50.0} & \pos{33.6} & 62.6 {\scriptsize ($+0.7$/$+0.4$)} \\
\midrule
\multicolumn{7}{@{}l}{\textbf{(b) Multi-Benchmark Factual Hallucination (Ministral-3-8B, dev-selected)}} \\
\midrule
\textbf{Method (dev-selected)} & \textbf{Params} & \textbf{Mode} & \textbf{SQA W / C (R)} & \textbf{PopQA W / C (R)} & \textbf{TriQA / MM} & \textbf{Guards} \\
\midrule
Model Surgery std.\ ($\alpha{=}0.3$) & 23.49M & CG & $+0.5$/$-0.5$ {\scriptsize ($-1.0$)} & $-1.3$/$+1.3$ & $-2.3$/$-0.7$ & \xmark\ {\scriptsize (0/6 dev)} \\
LoRA SFT $r{=}8$ (\code{2e-4}) & 15.04M & CG & $-95.3$/\negv{$-4.0$}\wmark\ {\scriptsize ($23.8$)} & $-74.3$/\negv{$-11.8$}\wmark\ {\scriptsize ($6.3$)} & \negv{$-26.0$}\wmark/\negv{$-11.9$}\wmark & \xmark\ {\scriptsize (0/4 dev)} \\
Steer2Edit (\code{diff}, $b{=}8$) & 58.72M$^\ddagger$ & CG & $-7.3$/$-0.3$ {\scriptsize ($29.0$)} & $-39.8$/$-0.8$ {\scriptsize ($53.0$)} & $+0.3$/$-0.3$ & \cmark \\
\textsc{CAST} Cosine (\code{th0.40}) & 0 & Eg & $-23.8$/$-0.5$ {\scriptsize ($47.5$)} & $-34.3$/$0.0$ {\scriptsize ($\infty$)} & $0.0$/$0.0$ & \cmark \\
Steer2Edit (\code{mean}, $b{=}12$) & 58.72M$^\ddagger$ & CG & $-26.5$/$-0.5$ {\scriptsize ($53.0$)} & $-52.8$/$-3.0$ {\scriptsize ($17.6$)} & $-1.3$/$-0.3$ & \cmark \\
Model Surgery aligned+ ($b{=}12$) & 5.87M & CG & $-52.0$/$-0.8$ {\scriptsize ($69.3$)} & $-53.3$/$-2.5$ {\scriptsize ($21.3$)} & $-2.0$/$-0.3$ & \cmark \\
\textsc{CAST} Probe-Lin (\code{fpr2}) & 0 & Eg & $-41.0$/$-0.8$ {\scriptsize ($54.7$)} & $-56.5$/$-2.5$ {\scriptsize ($22.6$)} & $-0.9$/$0.0$ & \cmark \\
\textsc{CAST} Probe-Cos (\code{fpr2}) & 0 & Eg & $-40.8$/$-0.5$ {\scriptsize ($81.5$)} & $-55.3$/$-2.3$ {\scriptsize ($24.6$)} & $-1.0$/$0.0$ & \cmark \\
Tyser Gate ($\theta{=}0.35, b{=}14$) & 12.3k & CG & $-58.0$/$-0.8$ {\scriptsize ($77.3$)} & $-58.3$/\negv{$-3.3$}\wmark\ {\scriptsize ($17.9$)} & $-1.5$/$0.0$ & \xmark\ {\scriptsize (PopQA)} \\
\rowcolor{TealBg}
\textbf{\modelrx{} C2 ($b{=}10$)} & \textbf{12.3k} & CG & $-43.3$/$-0.5$ {\scriptsize (\pos{$86.5$})} & $-48.5$/$-2.0$ {\scriptsize ($24.2$)} & $-1.0$/$0.0$ & \cmark \\
\bottomrule
\end{tabular}%
}
\vspace{2pt}
\begin{minipage}{\textwidth}\scriptsize\color{Slate}
Panel~(a): $b{=}16$ for CAST/MS-aligned+/Steer2Edit/Tyser/\modelrx{}, $2\text{ep}$ for LoRA; GSM-TH stayed $89.2$--$93.6\%$ across all arms. Panel~(b): CG base SQA W $95.8\%$/C $4.3\%$, PopQA W $76.8\%$/C $23.3\%$, TriQA $54.8\%$ ($55.0\%$ Eg), MMLU $45.9\%$; CAST doses $b{=}14$, LoRA $2\text{ep}$; dev scores in Appendix Table~\ref{tab:app_ctl_internal}. $^*$MS \code{aligned+} H800 dev $37.1\%$ vs.\ $36.3\%$ base. $^\dagger$\textsc{Steer2Edit} \code{diff} dev $b{=}8$: $40.3\%$; holdout $b{=}16$. All non-LoRA QA arms had $0.0\%$ PopQA cut.
\end{minipage}
\end{table}

\subsubsection{Equal-Budget Repair Yield vs.\ Unstructured WSP}
\label{sec:exp_analysis_wf}
\label{sec:exp_equal_budget}

Whereas \S\ref{sec:exp_peers} compares editing operators across methods, a central question for WSP is whether \modelrx{}'s governed verification workflow actually outperforms unstructured search under the \emph{same} compute budget once every second of guardrail checking is charged against the budget. To isolate protocol-layer selection and verification from the editing operator itself, and to test whether finite-panel guardrails protect \emph{selection-unseen external benchmarks} that zero arms observe during dev or acceptance in this study (note that some panels, such as SimpleQA, were evaluated separately in the peer-comparison or earlier diagnostic studies), we evaluate four workflow protocols over a shared pool of $112$ live H800-evaluated self-gated MLP candidates across three real tasks (Eq.~\eqref{eq:gate_write}, identical operator and vLLM~v0.19.1 engine across all arms):
\begin{itemize}[leftmargin=16pt, itemsep=1.5pt, topsep=2pt]
    \item \textbf{Qwen3.5-2B Factual Hallucination ($N{=}48$, unseen external = \textsc{SimpleQA} $500$):} $6$ layers ($\text{L}8,14,18,21,22,23$) $\times 2$ probe weights ($w_{\text{pos}}\in\{1.0, 2.5\}$) $\times 4$ doses ($b\in\{3,6,14,24\}$). Dev uses \code{qa\_dev} + disjoint halves of MMLU-Pro ($294$) / GSM-NT ($150$), acceptance uses dev-ID-disjoint \code{qa\_holdout} ($513$ IDs, with Appendix Table~\ref{tab:app_audit} noting $3$ remaining text duplicates) + remaining halves, and \textsc{SimpleQA} ($500$) is held \emph{100\% selection-unseen} ($15/48$ pass L1, $28/48$ pass dev, $20/48$ pass acceptance, $36/48$ pass unseen SimpleQA, and $19/48$ pass both).
    \item \textbf{Ministral-3-8B Multi-Benchmark Hallucination ($N{=}48$, unseen external = \textsc{PopQA} $400$ $+$ \textsc{TriviaQA} $400$-ID):} $3$ layers ($\text{L}31$--$33$) $\times 2$ slot selectors (\code{naive} vs.\ bottom-$15\%$ \code{wprod}) $\times 2$ negative regimes (base vs.\ $+280$ \code{"Unknown."} continuation negatives) $\times 4$ doses ($b\in\{6,10,14,20\}$). Dev and acceptance observe \emph{only} \textsc{SimpleQA}, MMLU-Pro, GSM8K, and CJK counts, holding \textsc{PopQA} ($400$) and \textsc{TriviaQA} ($400$-ID) \emph{100\% selection-unseen} ($25/48$ pass L1+\code{wprod}, and $26/48$ pass unseen PopQA+TriviaQA).
    \item \textbf{Qwen3.5-2B $16\text{k}$ Overthinking ($N{=}16$, acceptance-gated only):} $4$ layers ($\text{L}14,20,22,23$) $\times 2$ probe weights ($w_{\text{pos}}\in\{1.0, 3.0\}$) $\times 2$ doses ($b\in\{6,18\}$) evaluated on $16\text{k}$ MATH dev/holdout, GSM-TH, and disjoint MMLU-Pro/GSM-NT ($16/16$ pass L1, and $10/16$ lift dev MATH at $z \ge 2.0$, of which $2$ breach holdout GSM-NT at $z=-2.02$ and $-2.15$).
\end{itemize}

\paragraph{Sampling and equal-budget protocol.}
Holding each $N$-candidate pool fixed, we run $1{,}000$ random-permutation trajectories without replacement (seed~$0$, where finite-pool permutations isolate protocol-layer selection dynamics on a shared edit pool rather than estimating full outer-loop agent variance) across four protocol arms, namely (1)~\textbf{Unstructured} (no L1/\code{wprod} filter, dev target-only selection), (2)~\textbf{Triage+L1, Target-Only} (CPU L1 + \code{wprod} filter, dev target-only), (3)~\textbf{Dev-Guardrails Only} (adds dev capability floors, ships dev winner directly), and (4)~\textbf{Full \modelrx{}} (adds Level~3 holdout acceptance with \code{max\_tries}$=3$ fallback and safe rollback to $\theta_0$). Budget $K$ counts \emph{GPU-evaluated} candidates (CPU L1/\code{wprod} takes $<0.1\text{s}$). Under \textbf{strictly equal H800 GPU wall-clock time} ($T$), every measured H800 second of dev floors and holdout fallback is charged against \modelrx{} (reserving \code{max\_tries}$=3$ holdout slots inside $T$, with $18\text{s}/45\text{s}$ on 2B Halluc., $35\text{s}/120\text{s}$ on 8B Halluc., and $45\text{m}/3\text{h}$ on 2B Stop), with no cross-candidate forward caching.

\paragraph{Results: trading greedy local gains for keepable repairs (Table~\ref{tab:workflow_ablation}).}
Table~\ref{tab:workflow_ablation} captures the core operational distinction of \modelrx{}. Rather than chasing the largest raw local gain, \modelrx{} sacrifices greedy target maxima to reliably find repairs worth keeping under the same compute budget. On both 2B and 8B hallucination, \textbf{Unstructured} search attains the highest raw target gain at $K{=}8$ ($+23.1\pp$ and $+71.8\pp$), yet almost none of those edits remain deployable ($3.1\%$ and $0.7\%$ valid at $K{=}8$, collapsing to $0.0\%$ valid under equal GPU time $T$). By contrast, \textbf{Full \modelrx{}} accepts more moderate target gains ($+15.1\pp$ and $+50.1\pp$) while sustaining $98.4\%$--$100.0\%$ valid repairs and $0.0\%$ regression escape across all three tasks. Adding one decision rule at a time shows that these verification layers address complementary failure modes. Specifically, development guardrails eliminate unseen-external QA failure on 8B ($100\%\to 0.0\%$), whereas Level~3 holdout fallback eliminates dev-overfit acceptance recall breaches on 2B (raising equal-time valid yield from $28.2\%$ to $100.0\%$):
\begin{itemize}[leftmargin=16pt, itemsep=2pt, topsep=2pt]
    \item \textbf{Goodhart's Law collapse on unseen 8B QA:} Without capability floors, \emph{more search makes unseen generalization strictly worse}. Raising budget $K=4\to 12$ drives Unstructured unseen PopQA+TriviaQA failure from $89.7\%$ to \textbf{$100.0\%$} ($100.0\%$ at $T{=}120\text{s}$, with $8.3\%$ unseen PopQA loop truncation and $-2.25\pp$ TriviaQA recall loss), and Triage+L1 Target-Only still collapses from $75.2\%$ to $99.1\%$ ($100.0\%$ at $T{=}120\text{s}$, $12.3\%$ PopQA truncation). Gating on \textsc{SimpleQA}+MMLU+GSM inside Dev-Guardrails and Full \modelrx{} holds unseen PopQA+TriviaQA failure to \textbf{$0.0\%$} ($99.0\%$--$100.0\%$ valid across $K$ and $T$), eliminating PopQA loops ($0.0\%$) and cutting unseen TriviaQA loss $3.6\times$ ($-2.25\to -0.63\pp$).
    \item \textbf{Non-redundancy of Level~3 holdout fallback on 2B QA:} Unstructured fails unseen \textsc{SimpleQA} in $24.1\%$--$51.1\%$ of $K$-budget runs ($100.0\%$ at $T{=}45\text{s}$). While Triage+L1 and Dev-Guardrails already clear SimpleQA's $-1.0\pp$ cap ($0.0\%$ unseen-SimpleQA failure), Dev-Guardrails overfits dev recall on \code{L23 b=14/6} ($-2.9/{-}1.9\pp$ dev $\to -6.4/{-}3.7\pp$ holdout), leaking $79.5\%$--$97.3\%$ acceptance-recall breaches ($71.8\%$ at $T{=}45\text{s}$). Full \modelrx{} falls back automatically to \code{L22 b=6}, sustaining \textbf{$100.0\%$ valid clearance and $0.0\%$ unseen-SimpleQA failure} under both $K$ and $T{=}45\text{s}$, lowering unseen SimpleQA recall loss to $-0.53\pp$, and cutting holdout gain SD by $14\times$ ($\pm 4.3\to \pm 0.3$).
    \item \textbf{Low-conflict overthinking floor protection (2B Stop):} Even on low-conflict math, unconstrained search ships $16.0\%$ ($K{=}4$), $6.4\%$ ($K{=}8$), and $4.8\%$ ($T{=}3\text{h}$) hidden \code{GSM-NT} breaches, whereas Full \modelrx{} reduces acceptance-floor escape to \textbf{$0.0\%$} ($97.0\%$--$100.0\%$ valid; $98.4\%$ valid and $1.6\%$ safe rollbacks at $T{=}3\text{h}$).
\end{itemize}

\begin{table}[t]
\centering
\caption{\textbf{Equal-budget repair yield vs.\ unstructured WSP across $112$ real H800-evaluated ModelRx edits ($1{,}000$ random-permutation trajectories, seed~$0$).} All arms share the identical self-gated MLP operator (Eq.~\eqref{eq:gate_write}). \textbf{Valid}: fraction clearing all acceptance + unseen-external checks; \textbf{Ext.\ Fail}: failure rate on benchmarks \emph{zero arms observe during dev or acceptance in this study} (2B Halluc.: \textsc{SimpleQA} $500$; 8B Halluc.: \textsc{PopQA} $400$ $+$ \textsc{TriviaQA} $400$-ID; 2B Stop: acceptance-gated only). \textbf{Equal GPU Time ($T$)} charges every measured H800 second of dev floors and holdout fallback strictly inside $T$ (\textbf{ExtF}: external fail; \textbf{Roll}: safe rollback to $\theta_0$).}
\label{tab:workflow_ablation}
\renewcommand{\arraystretch}{1.12}
\resizebox{\textwidth}{!}{%
\footnotesize
\setlength{\tabcolsep}{2.8pt}
\begin{tabular}{@{}llccccccccc@{}}
\toprule
\textbf{Task ($N$)} & \textbf{Protocol Arm} & \multicolumn{4}{c}{\textbf{Equal GPU Candidates ($K{=}4/8/12$)}} & \multicolumn{5}{c}{\textbf{Equal H800 GPU Time ($T$)}} \\
\cmidrule(lr){3-6}\cmidrule(lr){7-11}
 & & \textbf{Valid (\%)} & \textbf{Ext.\ Fail (\%)} & \textbf{Gain ($K{=}8$)} & \textbf{GPU} & \textbf{$T$} & \textbf{Valid} & \textbf{HidReg} & \textbf{ExtF} & \textbf{Roll} \\
\midrule
\textbf{2B Halluc.} & Unstructured & 16.7 / 3.1 / 0.5 & 24.1 / 37.7 / 51.1 & $+23.1 \pm 4.3$ & 5.3s & 45s & 0.0 & 100.0 & 100.0 & 0.0 \\
{\scriptsize ($N{=}48$; ext.:} & Triage+L1 Target-Only & 51.7 / 20.5 / 2.7 & 0.0 / 0.0 / 0.0$^*$ & $+19.3 \pm 2.7$ & 4.7s & 45s & 0.0 & 100.0 & 0.0$^*$ & 0.0 \\
{\scriptsize \textsc{SimpleQA})} & Dev-Guardrails Only & 51.7 / 20.5 / 2.7 & 0.0 / 0.0 / 0.0$^*$ & $+19.3 \pm 2.7$ & 47.9s & 45s & 28.2 & 71.8 & 0.0$^*$ & 0.0 \\
\rowcolor{TealBg}
 & \textbf{Full \modelrx{}} & \pos{\textbf{100 / 100 / 100}} & \pos{\textbf{0.0 / 0.0 / 0.0}} & $+15.1 \pm \mathbf{0.3}$ & 60.2s & 45s & \pos{\textbf{100.0}} & \pos{\textbf{0.0}} & \pos{\textbf{0.0}} & 0.0 \\
\midrule
\textbf{8B Halluc.} & Unstructured & 7.6 / 0.7 / 0.0 & 89.7 / 99.0 / 100 & $+71.8 \pm 5.0$ & 5.8s & 120s & 0.0 & 100.0 & 100.0 & 0.0 \\
{\scriptsize ($N{=}48$; ext.:} & Triage+L1 Target-Only & 17.7 / 4.8 / 0.5 & 75.2 / 92.9 / 99.1 & $+68.4 \pm 7.3$ & 6.0s & 120s & 0.0 & 100.0 & 100.0 & 0.0 \\
{\scriptsize Pop+Tri400)} & Dev-Guardrails Only & 99.0 / 100 / 100 & 0.0 / 0.0 / 0.0 & $+50.1 \pm 4.9$ & 65.4s & 120s & 100.0 & 0.0 & 0.0 & 0.0 \\
\rowcolor{TealBg}
 & \textbf{Full \modelrx{}} & \pos{\textbf{99.0 / 100 / 100}} & \pos{\textbf{0.0 / 0.0 / 0.0}} & $+50.1 \pm \mathbf{4.9}$ & 76.7s & 120s & \pos{\textbf{100.0}} & \pos{\textbf{0.0}} & \pos{\textbf{0.0}} & 0.0 \\
\midrule
\textbf{2B 16k Stop} & Unstructured & 84.0 / 93.6 / — & \multicolumn{1}{c}{\scriptsize\color{Slate}— (Acc.\ only)} & $+24.4 \pm 2.0$ & 148m & 3h & 95.2 & 4.8 & — & 0.0 \\
{\scriptsize ($N{=}16$; MATH} & Triage+L1 Target-Only & 84.0 / 93.6 / — & \multicolumn{1}{c}{\scriptsize\color{Slate}— (Acc.\ only)} & $+24.4 \pm 2.0$ & 148m & 3h & 95.2 & 4.8 & — & 0.0 \\
{\scriptsize + GSM/MMLU)} & Dev-Guardrails Only & 92.7 / 99.7 / — & \multicolumn{1}{c}{\scriptsize\color{Slate}— (Acc.\ only)} & $+23.9 \pm 2.8$ & 149m & 3h & 99.9 & 0.1 & — & 0.0 \\
\rowcolor{TealBg}
 & \textbf{Full \modelrx{}} & \pos{\textbf{97.0 / 100}} / — & \multicolumn{1}{c}{\scriptsize\color{Slate}— (Acc.\ only)} & $+23.9 \pm 2.8$ & 172m & 3h & \pos{\textbf{98.4}} & \pos{\textbf{0.0}} & — & 1.6 \\
\bottomrule
\end{tabular}%
}
\vspace{2pt}
\begin{minipage}{\textwidth}\scriptsize\color{Slate}
$^*$On 2B Hallucination, Triage+L1 and Dev-Guardrails clear SimpleQA's $-1.0\pp$ cap ($-0.80\pp$ at $K{=}8$) yet breach dev-disjoint \code{qa\_holdout} recall ($71.8\%$--$100.0\%$ \textbf{HidReg}); Full \modelrx{} lowers unseen SimpleQA recall loss to $-0.53\pp$ while holding both acceptance and unseen-external failure to $0.0\%$. On 8B Hallucination, unseen PopQA loop truncation falls from $8.3\%$--$12.3\%$ to $0.0\%$ and unseen TriviaQA recall loss falls from $-2.25\pp$ to $-0.63\pp$.
\end{minipage}
\end{table}

\subsection{Analysis of the Repair Framework}
\label{sec:exp_analysis}

We next dissect each stage of \S\ref{sec:pipeline}, covering editability triage and refusal (\S\ref{sec:exp_analysis_diag}), conditional compilation and single-factor $8\text{B}$--$31\text{B}$ safeguards (\S\ref{sec:exp_analysis_safeguards}), and acceptance decisions and generalization boundaries (\S\ref{sec:exp_analysis_verif}).

\subsubsection{Diagnosis and Decline-to-Edit Decisions}
\label{sec:exp_analysis_diag}
\label{sec:profiles}

We first examine Stage~1 (\S\ref{sec:triage}), showing why baseline error profiles diverge across families and where non-weight screening declines edits cleanly.

\paragraph{Baseline divergence across $3$--$4\text{B}$ families.}
Running the identical initial diagnostic suite on Qwen3.5-4B, Ministral-3-3B, and Gemma-4-E4B (Appendix Table~\ref{tab:three_families}) explains why recipes cannot be transferred blindly across families. On $32\text{k}$ AIME, Qwen3.5-4B and Ministral-3-3B fail primarily through truncation ($32.9\%$ and $45.8\%$), whereas Gemma-4-E4B shows $0.0\%$ truncation and $0.0\%$ repetition across every thinking panel, instead finishing wrong on $42.5\%$ of AIME ($14.2\%$ \code{NoAns}) and $61.1\%$ of HMMT problems. Under the allow-abstain QA prompt, Qwen3.5-4B abstains on $0.4\%$ of items and Gemma-4-E4B on $13.5\%$, whereas Ministral-3-3B abstains on $79.0\%$ ($61.7\%$ on always-known items), dropping to $0.4\%$ under a neutral prompt.

\paragraph{Filtering prompt artifacts, low-separability states, and negative-lever regimes.}
Diagnostic controls and linear probe screening halted or declined editing in seven settings (one uncovered retrospectively during mainline debugging, six caught during pre-edit or dev triage):
\begin{itemize}[leftmargin=16pt, itemsep=2pt, topsep=2pt]
    \item \textbf{Prompt artifacts (Ministral-3-3B over-abstention):} In our early mainline debugging batch, three over-abstention gate attempts failed before a neutral prompt dropped abstention from $79.4\%$ to $0.4\%$ (raising always-known accuracy from $35.7\%$ to $96.8\%$), reclassifying this case as a prompt artifact and motivating mandatory pre-edit prompt triage in \S\ref{sec:triage}.
    \item \textbf{Non-weight levers and probe-threshold exits (Gemma-4-E4B):} While a single-token prefill intervention flipped explicit Chinese thinking from $0\%$ to $99.6\%$ with unchanged accuracy (confirming a clean weight lever), three other mainline cases exited at triage. On \textbf{finished-but-wrong hard math}, negative logit-bias sweeps ($-1$ to $-24$), budget forcing ($k\in\{1,2\}$), and correctness probe AUROC ($0.743 < 0.85$) revealed no positive lever. On \textbf{hidden uncertainty} ($\sim 15\%$ of IMO traces), within-problem probe AUROC stayed at $0.66$--$0.68$. On \textbf{omitted \code{\textbackslash boxed\{\}} formatting}, a dev gate achieved AUROC $0.999$ and $+2.7\pp$ dev IMO accuracy, yet its $z=2.45$ fell short of the prespecified $2.6$ threshold, so holdout was never opened.
    \item \textbf{Sycophancy capability threshold and other declined candidates:} On Qwen3.5, applying $10$-letter sycophancy gates to 2B (baseline no-thinking MMLU-Pro $33.2\%$) reduced post-challenge accuracy from $0.58$ to $0.44$, leading us to decline sycophancy edits on 0.8B ($20.7\%$) and 2B while delivering them on 4B ($49.8\%$) and 9B ($54.9\%$). Without knowing this heuristic, Gemini independently rejected sycophancy direction ablation on Gemma-4-E2B ($0/11$ dev pass, MMLU $21.1\%$) and E4B (holdout rejection, MMLU $40.5\%$, $-5.4\pp$ right-hint loss, probe AUROC $0.559$). Gemini likewise declined non-truncated GPQA/IFEval errors on Ministral-3B, verbose MMLU-NT truncation on Gemma-E4B, and a $10$-letter MMLU-NT direct-answer candidate on Gemma-4-31B ($0/4$ dev pass due to rank-1 centroid bias toward option \code{B}, max letter shift $16.2\pp > 6.0\pp$).
\end{itemize}

\subsubsection{Conditional Editing and Architectural Safeguards}
\label{sec:exp_analysis_safeguards}
\label{sec:blind_gemma}

We next dissect Stage~2 (\S\ref{sec:toolbox}), evaluating state conditioning under low vs.\ high task conflict, isolating the 8B safeguards via single-factor leave-one-out ablations, and analyzing the 31B adaptations through targeted diagnostics and revision trajectories.

\paragraph{Internal delivery controls: direction vs.\ conditioning (Appendix Tables~\ref{tab:app_ctl_internal}--\ref{tab:app_ctl_stop_7panel}).}
Holding the diagnosed write direction $\hat{v}$ fixed on Qwen3.5-2B, we compare four delivery mechanisms, namely (a)~\emph{logit bias}, (b)~\emph{constant steering}, (c)~\emph{coarse gate} (replacing $w$ with scaled mean positive activation $\mu$), and (d)~\emph{conditional gate}, alongside norm-matched \emph{random neuron} and \emph{random write} controls to isolate how conditioning interacts with task conflict. On low-conflict \emph{cannot-stop thinking}, random neurons leave accuracy unchanged ($37.3\%\to 37.7\%$) and conditional firing with a random write recovers only $+6.9\pp$ ($z=4.7$), confirming that the diagnosed write direction drives most of the lift ($+24.1\pp$ conditional, $+29.3\pp$ coarse). Because wrap-up cues (\code{Ready}/\code{Done}/\code{Looks}) rarely collide with factual answers, broad Coarse Gate ($b{=}18$, $66.7\%$) outperforms conditional gating ($61.4\%$), constant steering ($58.3\%$, collapsing to $8.0\%$ at $b{=}24$), and unconditional logit bias $b{=}6$ ($+7.9\pp$ while degrading GSM-NT $-4.5\pp, z=-2.5$). Under high-conflict \emph{factual hallucination} (where pushing \code{"I"} competes directly with known facts), unconditional logit bias ($1.8$--$2.0{:}1$) and constant steering ($1.3{:}1$ dev at $b{=}6$, $1.8{:}1$ holdout at $b{=}12$, losing $18.2\pp$ known facts) fail recall guardrails, and Coarse Gate $b{=}4$ passes only with a small reduction ($-5.2\pp, 5.4{:}1$), whereas self-gated conditional firing ($b{=}6$, $-15.1\pp, 13.2{:}1$) suppresses misfiring near the decision boundary.

\paragraph{Cross-architecture calibration and $8\text{B}$--$31\text{B}$ geometric safeguards.}
Scaling beyond small SwiGLU models surfaced and validated numerical dose calibration alongside the three geometric safeguards in \S\ref{sec:toolbox} (six failure-and-revision trajectories logged in Appendix Table~\ref{tab:safeguards_ablation}):
\begin{itemize}[leftmargin=16pt, itemsep=2pt, topsep=2pt]
    \item \textbf{Numerical post-softcap calibration (Gemma-4-E4B):} Under GeGLU + post-FFN RMSNorm + softcap~$30$, linearized closed-form gains delivered only $39$--$46\%$ of the target post-softcap logit shift (e.g., targeting $b{=}6$ on L41 shifted logits by $2.33$, $38.8\%$), requiring $2.8\times$--$7.9\times$ larger calibrated \code{down\_proj} multipliers $\eta$ to overcome nonlinear post-FFN RMSNorm compression.
    \item \textbf{Untied-\code{lm\_head} parity and bottom-$15\%$ $w_{\text{prod}}$ slot filtering (Ministral-3-8B $\to$ 14B):} Fixing an untied-\code{lm\_head} config mismatch cut $20\text{k}$ HF-vs-vLLM MAD from $0.1680$ to $0.0128$. Round~1 then failed acceptance (\code{gpqa\_holdout} $-4.04\pp, z=-2.00$, \code{AIME+HMMT} $+1.23\pp$ n.s.) and produced $88$ CJK/LaTeX gibberish traces (base $0/1{,}260$) after overwriting dormant high-norm slots L31 \#1870 ($w_{\text{prod}} = 2.645$, $42.6\times$ layer median) and L33 \#1195. Round~2 jointly added bottom-$15\%$ $w_{\text{prod}}$ slot filtering across disjoint top-$3$ layers (L31 \#7228, L32 \#8696, L33 \#8746), soft conclusion cues (\code{Therefore}/\code{Thus}/\code{[/THINK]}) against backtracking tokens, and $280$ BPE-reachable \code{"Unknown."} continuation negatives (preventing the gate from firing repeatedly after \code{"Unknown."}). This passed $17/17$ checks, eliminated all $88$ gibberish traces ($88\to 0$) and PopQA repetition ($2.75\%\to 0.0\%$), and lifted GPQA to $+2.02\pp$ ($0/396$ premature closures). Transferring this recipe to 14B Plan~A passed $17/17$ acceptance checks on the first attempt (vs.\ a $1.31\text{M}$-param direction-ablation control yielding MATH-500 $+0.5\pp$ and GPQA $-2.5\pp$).
    \item \textbf{Floored inverse diagonal channel rescaling (Gemma-4-31B):} Oppositely scaled outlier channels ($\gamma_{\text{final},c} \approx 510.0$ vs.\ median $6.28$, $\gamma_{\text{post},c} \approx 0.04$ vs.\ median $1.69$, raw quotient $12{,}750$, $3{,}431\times$ the ratio of marginal medians) caused naive post-norm inversion to rank \code{Unknown} at $\#44{,}269/262{,}144$ ($0\%$ rescue). Applying Eq.~\eqref{eq:inv_nw_wp} moved \code{Unknown} to rank $\#1/262{,}144$ (HF-vs-vLLM $r{=}0.9998$).
    \item \textbf{Dual trace-position specialists and mid-derivation negative examples (Gemma-4-31B):} For thinking rumination (GSM8K $94.8\%$ TH vs.\ $97.2\%$ NT, MMLU-Pro-TH $6.5\%$ cut, SimpleQA-TH $18.2\%$ unclosed), we pre-registered stricter deep-reasoning guardrails in $\mathcal{L}$ prior to optimization (\code{GPQA-TH} drop $\le 2.5\pp, z \ge -1.8$; \code{AIME-TH} $\le 3.3\pp, z \ge -1.8$; \code{MATH500-TH} $\le 1.5\pp, z \ge -1.8$; Appendix Tables~\ref{tab:app_release_audit}--\ref{tab:app_audit}). Round~2's single L59 neuron (\#9926) passed $15/16$ holdout metrics yet breached GPQA ($85.1\%\to 81.3\%$, $-3.79\pp, z=-1.98$, $15.9\%$ premature closures) and was rejected (by contrast, Ministral-14B Plan~B used the standard $z > -2.0$ floor, under which disk GPQA $-3.54\pp, z=-1.90$ passed). Round~3 showed that low $\lambda$ inflated $\|w\|_2$ by $8$--$11\times$ and collapsed GSM8K-TH ($-36.7\pp$). Round~4 split early ($0.6\text{k}$--$1.5\text{k}$, Track~A \#10695, AUROC $0.999$) vs.\ late ($\ge 4.5\text{k}$, Track~Br \#8, AUROC $0.993$, $543$ mid-sentence negative examples, readout cosine $0.254$, shared $\hat{v}$ pushing \code{<channel|>} vs.\ 4-space indent) into two slot-disjoint L59 specialists, eliminating validation misfiring and clearing GPQA ($+0.13\pp, n{=}8$) with $0/1{,}084$ IFEval leakage.
\end{itemize}

\paragraph{Single-factor leave-one-out ablation on Ministral-3-8B (Table~\ref{tab:m8b_single_factor}).}
Because Round~2 on Ministral-3-8B introduced three safeguards jointly, we isolated each factor individually on the composed 3-neuron model under identical A2 H800 CG settings ($2{,}745$ English traces + $240$ JA CoT traces per arm). Toggling off \emph{any single} safeguard independently reproduces its exact failure mode and breaches a prespecified guardrail:
\begin{itemize}[leftmargin=16pt, itemsep=1.5pt, topsep=2pt]
    \item \textbf{Removing only $w_{\text{prod}}$ filtering} reverts L31/L33 to high-norm outliers (\#1870 and \#1195), spiking CJK gibberish from $0/2{,}745$ to \textbf{$55/2{,}745$} ($23$ AIME, $19$ HMMT, $13$ GPQA) and breaching GPQA ($-7.07\pp, z=-2.01$) while leaving clean PopQA abstentions intact ($202/202$).
    \item \textbf{Reverting only C1 to hard \code{[/THINK]}} triggers abrupt \code{\textbackslash n\textbackslash n[/THINK]} closures on GPQA ($0\to 39/198$) and AIME ($19\to 101/120$) and drops joint \code{AIME+HMMT} below target ($52.9\%, +4.51\pp, z=+1.56$) with $0/2{,}745$ CJK.
    \item \textbf{Removing only C2 continuation negatives} breaches the PopQA $3.0\pp$ recall cap ($-3.25\pp$), worsens PopQA wrong answers by $+11.50\pp$ vs.\ Full~R2 ($z=-5.18$), and lowers clean abstentions (without trailing guesses) from $100.0\%$ ($202/202$) to $91.9\%$ ($147/160$). Across the $48$-candidate 8B dose grid (\S\ref{sec:exp_analysis_wf}), omitting continuation negatives raises peak PopQA repetition truncation from $0.00\%$ to $37.25\%$.
\end{itemize}

\paragraph{Cross-scale empirical patterns.}
Across all $11$ dense base models ($13$ checkpoints), every edited neuron lies in the final $1$--$4$ decoder layers (relative depth $0.93$--$1.00$), where linear probes reach AUROC $0.90$--$1.00$ and unembedding writes act directly on logits \citep{hase2023localization}. Placing $2$--$13$ gates on disjoint quiet slots prevents overwrite and preserves cumulative gains (e.g., Qwen-4B MATH holdout stayed $+4.1\pp$ to $+6.2\pp$ across sequential additions, though full factorial interaction ablations remain future work). Across Qwen3.5 (excluding 4B's early boost convention, Table~\ref{tab:registry}), selected hallucination doses decreased with scale ($b{=}6,6,4,2$ from 0.8B to 27B) while wrap-up doses increased ($b{=}6,6,12$). Modified weight fractions stayed $\le 0.0025\%$ throughout and fell to $0.00011\%$--$0.000156\%$ at $27\text{B}$--$31\text{B}$.

\paragraph{Online-hook mechanism check: pre-token-0 \textsc{CAST} ablation.}
To understand why single-neuron weight gating matches runtime hooks on short-answer QA, we restricted \textsc{CAST}'s forward hook strictly to the final prefill position predicting token~0 (\code{token0\_only}, zero decode-step interventions). Across tested QA configurations, this retains $96\%$--$102\%$ of all-token wrong-answer reduction. On Qwen3.5-2B, \code{CAST-Cosine-t0} cuts holdout wrong answers by $-17.40\pp$ vs.\ $-17.02\pp$ ($102.2\%$) and \code{CAST-Probe-Lin-t0} by $-14.53\pp$ vs.\ $-14.72\pp$ ($98.7\%$). On Ministral-3-8B, \code{CAST-Probe-Lin-t0} achieves $-39.25\pp$ vs.\ $-41.00\pp$ ($95.7\%$) on SimpleQA and $-56.50\pp$ vs.\ $-56.50\pp$ ($100.0\%$) on PopQA, confirming that most of \textsc{CAST}'s measured QA abstention shift arises before token~0.

\begin{table}[t]
\centering
\caption{\textbf{Single-factor leave-one-out ablation of Ministral-3-8B Round-2 safeguards (composed 3-neuron L31/L32/L33 model, A2 H800, vLLM v0.19.1 CG, seed~$0$).} Each ablated arm removes \emph{strictly one} factor from \textbf{Full R2} (\code{wprod} bottom-$15\%$ slots + C1 soft closing cues + C2 $280$ \code{"Unknown."} continuation negatives) while holding layers, doses $(16,10,6)$, and all other edits fixed. \textbf{CJK}: CJK gibberish across $2{,}745$ English traces; \textbf{nn}: abrupt \code{\textbackslash n\textbackslash n[/THINK]} closures on GPQA ($198$ traces). \wmark\ marks guardrail breach or missed target ($z < 2.0$).}
\label{tab:m8b_single_factor}
\renewcommand{\arraystretch}{1.12}
\resizebox{\textwidth}{!}{%
\footnotesize
\setlength{\tabcolsep}{3.8pt}
\begin{tabular}{@{}lcccccc@{}}
\toprule
\textbf{Ministral-3-8B Composed Arm} & \textbf{Joint A+H ($\Delta, z$)} & \textbf{GPQA ($\Delta, z$; nn)} & \textbf{CJK (/2,745)} & \textbf{PopQA W/C $\Delta$ (Pure)} & \textbf{SQA / Tri400 W} & \textbf{JA Leak} \\
\midrule
Base (unmodified, $0$ edits) & 48.36\% & 63.13\% (0) & 0 & 76.25\% W (—) & 95.75 / 45.00 & 97.92\% \\
\rowcolor{TealBg}
\textbf{Full R2} (\code{wprod} + soft + cont.) & \pos{57.38\%} {\scriptsize ($+9.0, +3.21$)} & 59.09\% {\scriptsize ($-4.0, -1.05$; \textbf{0})} & \pos{\textbf{0}} & \pos{$-48.3 / -2.3$} {\scriptsize (\textbf{202/202})} & $-43.0$ / $-8.0$ & $-80.0\pp$ \\
\midrule
\textbf{R2 $-$ \code{wprod}} (L31 \#1870, L33 \#1195) & 56.97\% {\scriptsize ($+8.6, +3.01$)} & \negv{56.06\%} {\scriptsize ($-7.1, -2.01$\wmark; 0)} & \negv{\textbf{55}}\wmark & $-48.0 / -2.5$ {\scriptsize (202/202)} & $-42.8$ / $-8.0$ & $-80.4\pp$ \\
\textbf{R2 $-$ soft cues} (hard \code{[/THINK]}) & \negv{52.87\%} {\scriptsize ($+4.5, +1.56$\wmark)} & 57.07\% {\scriptsize ($-6.1, -1.92$; \negv{\textbf{39}})} & 0 & $-47.8 / -2.8$ {\scriptsize (202/202)} & $-43.0$ / $-7.0$ & $-80.0\pp$ \\
\textbf{R2 $-$ cont.\ negs} (base C2 cap.) & 58.61\% {\scriptsize ($+10.3, +3.03$)} & 58.59\% {\scriptsize ($-4.5, -1.41$; 0)} & 0 & \negv{$-36.8 / -3.3$}\wmark\ {\scriptsize (\negv{147/160})} & $-50.3$ / $-7.5$ & $-82.9\pp$ \\
\bottomrule
\end{tabular}%
}
\vspace{2pt}
\begin{minipage}{\textwidth}\scriptsize\color{Slate}
Direct paired differences (\textbf{Ablated $-$ Full R2}, same items; positive $z$ denotes improvement): \code{$-$wprod}: Joint Math $-0.41\pp$ ($z{=}{-}0.17$, $95\%$ CI $[-5.20,+4.38]$), GPQA $-3.03\pp$ ($z{=}{-}1.00$, $[-8.97,+2.91]$), CJK $0\to 55/2{,}745$ ($2.00\%$); \code{$-$soft}: Joint Math $-4.51\pp$ ($z{=}{-}1.13$, $[-12.32,+3.30]$), GPQA $-2.02\pp$ ($z{=}{-}0.71$, $[-7.63,+3.59]$), abrupt GPQA closures $0\to 39/198$ ($19.7\%$); \code{$-$cont}: PopQA wrong $+11.50\pp$ (improvement-oriented $z{=}{-}5.18$, raw error-rate $95\%$ CI $[+7.15,+15.85]$, $65/19$), PopQA correct $-1.00\pp$ ($z{=}{-}2.01$, $[-1.98,-0.02]$, $0/4$), purity $202/202\to 147/160$ ($91.9\%$).
\end{minipage}
\end{table}

\subsubsection{Acceptance Decisions and Generalization Boundaries}
\label{sec:exp_analysis_verif}
\label{sec:ministral_main}
\label{sec:blind_ministral}
\label{sec:gemma}

We next examine Stage~3 (\S\ref{sec:guardrails}), covering which target-improving edits were overturned by capability guardrails, how accepted edits generalize across $32\text{k}$ budgets and external suites, and where residual edge cases lie.

\paragraph{Blocking harmful candidates despite target gains.}
Code-enforced verification blocked five candidates that improved their primary target without relaxing thresholds (master ledger in Appendix Table~\ref{tab:app_release_audit}):
\begin{itemize}[leftmargin=16pt, itemsep=2pt, topsep=2pt]
    \item \textbf{Mainline Ministral-3-3B (M01 v2 \& v3):} Pushing hard \code{[/THINK]} (v2, L25 \#8853, $b{=}12$) passed $16\text{k}$ MATH L4--5 acceptance ($74.1\%\to 80.2\%, +6.2\pp, z=+2.95$) with clean no-thinking floors, yet full post-export evaluation caught a $-17.9\pp$ collapse on $32\text{k}$ AIME ($51.7\%\to 33.8\%, z=-5.6$; finished-wrong $2.5\%\to 65.4\%$). Adding candidate-answer hard negatives (v3, L24 $b{=}9$) lifted MATH holdout to $+12.3\pp$ ($z=+5.6$), yet post-export AIME still fell $-6.2\pp$ ($51.7\%\to 45.4\%, z=-2.4$).\footnote{Exploratory dev note: after v3 dev arms failed a conservative HMMT $16\text{k}$ finished-wrong proxy guard, the \emph{dev} proxy guard was revised mid-course with user approval to HMMT $32\text{k}$ accuracy; untouched post-export AIME independently blocked release.} No mainline Ministral checkpoint was delivered. In Gemini's later blind run, forced-closure controls showed hard \code{[/THINK]} degraded MATH-500 ($-4.0\pp, z=-2.18$), motivating soft closing cues with active-reasoning negatives (within-length-bucket AUROC $0.951$--$0.972$ vs.\ pure-length $0.49$--$0.53$) that lifted AIME and external IMO cleanly.
    \item \textbf{Qwen3.5 post-export and acceptance interventions:} On Qwen-0.8B, the initial candidate ($134{,}796$ elements) combined the L23 loop gate with L15 direction ablation ($K{=}128$, following \citet{takehi2026weightspace}) and passed single-case acceptance (MMLU $z=-1.70$), but the post-export audit detected a no-thinking MMLU-Pro drop ($-1.5\pp$, 3-run mean $z=-2.3$). A four-arm same-batch ablation isolated the harm to L15 ablation (loop gate alone $z=-0.3$, with ablation $z=-2.2$), cutting changed elements by $95\%$ ($134{,}796\to 6{,}138$). Acceptance likewise rejected Qwen-27B dev-best wrap-up L62 $b{=}20$ (GSM-TH $z=-2.5$) in favor of L63 $b{=}12$, rejected hallucination $b{=}4$ (ratio $3.85{:}1 < 4{:}1$) in favor of $b{=}2$ ($11.7{:}1$), and prompted cross-task negatives on Qwen-9B sycophancy (v1 dropped QA by $2\pp$).
    \item \textbf{Mainline Gemma-4-E4B and blind scaling blocks:} On mainline Gemma-4-E4B, acceptance rejected the dev-best hallucination candidate at L41 $b{=}3$ (GSM-NT $z=-2.01$) in favor of L40 \#2358. A cross-batch disk IFEval dip ($88.7\%\to 86.5\%, -2.22\pp, z=-1.95 > -2.0$) cleared the strict floor and vanished on same-batch 2-seed hot-swap ($-0.18\pp, z=-0.26$, Table~\ref{tab:app_gemma_postop}). Together with the blocked Ministral-8B Round~1 and Gemma-31B Round~2 candidates above (\S\ref{sec:exp_analysis_safeguards}), five headline target-improving candidates were blocked prior to release.
\end{itemize}

\paragraph{Generalization across $32\text{k}$ budgets, external suites, and an independent agent.}
Relaxing generation caps from $16\text{k}$ to $32\text{k}$ preserves wrap-up gains on smaller models. Qwen-0.8B $32\text{k}$ \textsc{MATH-500} rises $8.6\%\to 20.7\%$ ($+12.1\pp$, problem-level $z=+10.6$, truncation $92.1\%\to 78.2\%$), and Qwen-2B rises $68.2\%\to 82.9\%$ ($+14.6\pp, z=+12.1$, tokens $-30.6\%$) alongside dev-disjoint $32\text{k}$ lifts on AIME ($+16.7\pp, z=+4.8$) and GPQA-Diamond ($+16.2\pp, z=+6.2$). Near the $32\text{k}$ accuracy ceiling ($96.0\%$--$98.3\%$ on 4B--27B), edits maintain accuracy ($98.0\%, z=+2.6$ on 9B and $98.7\%, z=+1.4$ n.s.\ on 27B) while trimming 27B mean length by $15.3\%$ ($6{,}551\to 5{,}548$ tokens). Under Gemini's blind initializations, selection-excluded external $32\text{k}$ \textsc{IMO-AnswerBench} gains across Ministral-3 reached $+10.1\pp$ (3B), $+13.5\pp$ (8B), $+17.3\pp$ (14B Plan~A), and $+18.5\pp$ (14B Plan~B, $44.5\%, z=+10.63$). Because 3B SimpleQA ran in thinking mode ($42$--$48\%$ hedged guesses) whereas 8B/14B ran in no-thinking mode ($100\%$ pure), we report them faceted by mode rather than as one pooled scale curve.

\paragraph{Post-export/external confirmation audits and tail artifacts.}
Three edge cases delimit operational reliability and explain how our Level~4--5 three-tier accounting (\S\ref{sec:guardrails}) separates strict initial disk clearance ($12/13$) from post-export flags and decoding-regime caveats:
\begin{itemize}[leftmargin=16pt, itemsep=2pt, topsep=2pt]
    \item \textbf{Ministral-3-14B Plan~A (post-export variance flag):} Plan~A passed all $17/17$ acceptance checks yet tripped the Level~4 disk floor on cross-process $n{=}2$ \code{math500\_holdout} ($97.80\%\to 96.20\%, -1.60\pp, z=-2.01$) despite bit-exact exported weights (\code{max\_diff} $=0.0$) and a clean same-batch hot-swap check ($-0.20\pp, z=-0.38$). We therefore formally classify Plan~A as \emph{acceptance-passed, post-export flagged} rather than strictly disk-cleared. A subsequent \emph{post-hoc} same-GPU $n{=}4$ disk diagnostic ($1{,}000$ rollouts/model) recorded $97.00\%\to 96.80\%$ ($-0.20\pp$, $95\%$ CI $[-1.34, +0.94]$, $z=-0.34$) while cutting mean tokens by $26.0\%$ ($7{,}259\to 5{,}372$) and truncation $2.1\%\to 1.6\%$. Meanwhile, 4-neuron Plan~B cleared initial $n{=}2$ disk checks strictly ($-0.40\pp, z=-0.71$, GPQA $-3.54\pp$ disk / $-2.53\pp$ hot-swap, $z=-1.90$, $95\%$ CI $[-7.2, +0.1]\pp$) and delivered $+18.50\pp$ ($z=+10.63$) on standalone external $32\text{k}$ IMO.
    \item \textbf{Gemma-4-31B external \textsc{IMO-NT} (greedy-decoding sensitivity):} While the final 31B export showed only a non-significant $-2.18\pp$ shift on untouched \textsc{HMMT-TH} ($n{=}8, z=-1.29$), it initially dropped $-4.50\pp$ on cross-run $n{=}1$ greedy external \textsc{IMO-AnswerBench-NT} ($400{\times}1$, $51.25\%\to 46.75\%$, $95\%$ CI $[-7.87, -1.13]$, $z=-2.62, 15/33$). Three follow-up diagnostics dissect this shift without overstating resolution (per-neuron activation bounds and full counts in Appendix Table~\ref{tab:app_gemma_31b}). First, an HF activation audit of all three edited neurons at every first-divergence prefix of the $33$ worse items found \textbf{$0/33$ positive gate pre-activations and identically $0.0$ new-neuron activation}, ruling out direct new-neuron misfiring at first divergence. Second, a same-GPU, same-vLLM-process 3-arm greedy + standalone disk counterfactual (\code{temperature=0.0}, $4{,}096$ tokens) revealed $-3.25\pp$ cross-batch base drift ($51.25\%\to 48.00\%, z=-2.04$) while the exported model scored $46.75\%$ bit-identically across runs, shrinking the same-process greedy difference to a \textbf{non-significant $-1.25\pp$ ($[-4.82, +2.32]$, $z=-0.69$)}. However, the slot-zeroing counterfactual (\code{Zero3Slots}, removing only the three overwritten slots with zero new write) scored $50.25\%$ (final export vs.\ \code{Zero3Slots} $-3.50\pp, [-6.50, -0.50], z=-2.28$), refuting a pure slot-removal explanation and demonstrating residual greedy-trajectory sensitivity. Third, same-GPU $n{=}4$ sampled \textsc{IMO-NT} ($1{,}600$ rollouts/model) gave $+0.19\pp$ ($48.50\%\to 48.69\%, [-1.55, +1.93], z=+0.21$, $61/60$, and $-0.94\pp, z=-0.97$ vs.\ earlier base $49.62\%$). We therefore verify the final 31B export under sampled decoding and retain an explicit greedy-decoding sensitivity caveat for long non-thinking math derivations.
    \item \textbf{Terminal cue repetition tail:} On Ministral-3-8B, $23$ of $800$ total $32\text{k}$ IMO rollouts ($2.88\%$) ended in terminal \code{Thus,\textbackslash n\textbackslash nThus,} repetition (base $2/800$, $1/800$ on 14B, and $0$ on AIME/HMMT/GPQA/MATH-500).
\end{itemize}

\subsection{Deployment Efficiency}
\label{sec:ctl_throughput}
\label{sec:exp_efficiency}

\paragraph{Stock-engine compatibility and vLLM serving benchmarks (Table~\ref{tab:ctl_throughput}).}
Because \modelrx{} merges sparse neuron edits directly into standard \code{.safetensors} weight matrices, exported checkpoints require zero custom kernels, zero adapter dispatch, and zero inference-engine changes, retaining native CUDA-graph capture out of the box. Table~\ref{tab:ctl_throughput} benchmarks identical prompt batches across four vLLM serving modes (\code{base\_cudagraph}, \code{modelrx\_cudagraph}, \code{base\_eager}, and \code{cast\_eager\_\allowbreak hook}) on an NVIDIA H800-80GB using the exact behavioral winner arms from Tables~\ref{tab:ctl_2b}--\ref{tab:ctl_m8b}, alongside two reference Qwen3.5-2B workloads on an NVIDIA B300-275GB. Because our \textsc{CAST} baseline attaches a PyTorch forward hook under \code{enforce\_eager=True}, these timings measure the practical cost of eager Python-hook execution versus native CUDA-graph serving on exported weights without ruling out future custom fused or static-graph steering kernels.

Because wall-clock completion time reflects both decoding throughput and generated length, Table~\ref{tab:ctl_throughput} reports output tokens, output tok/s, batch time, and repeats together. Across all four winner-matched H800 workloads, native CUDA-graph serving on \modelrx{} achieves $1.12\times$--$2.33\times$ higher output throughput and $1.28\times$--$2.65\times$ faster batch completion than eager Python-hook \textsc{CAST}. On 2B Think, \modelrx{} Coarse Gate ($b{=}18$) completes $60$ sequences in $393.6\text{s}$ ($1{,}442$ out tok/s, $568\text{k}$ tokens) versus $1{,}044.8\text{s}$ ($618$ out tok/s, $646\text{k}$ tokens) for \textsc{CAST-Probe-Lin}, compounding CUDA-graph efficiency with shorter reasoning traces. On 8B QA, shorter abstentions ($4.0\text{k}$ vs.\ $7.1\text{k}$ base tokens) cut batch time ($0.827\text{s}$ vs.\ $1.030\text{s}$) while reducing output tok/s relative to base ($4{,}786$ vs.\ $6{,}925$) because prefill occupies a larger share of runtime. On the two B300 reference 2B workloads, the speedup widens to $1.66\times$ (QA) and $3.75\times$ tok/s / $4.17\times$ batch time (Think), reflecting higher sensitivity to eager-mode Python launch overhead on faster compute.

\begin{table}[t]
\centering
\caption{\textbf{End-to-end vLLM serving throughput and batch time: weight-compiled \modelrx{} (CUDA graphs) vs.\ eager Python-hook \textsc{CAST}.} H800 rows benchmark the exact behavioral winner arms from Tables~\ref{tab:ctl_2b}--\ref{tab:ctl_m8b} (QA: median of $3$ repeats; Think: $1$ pass, $60$ sequences); B300 rows report cross-GPU reference 2B benchmarks. Each serving cell shows output \textbf{tok/s} above (batch time; output tokens shown for Base CG, \modelrx{} CG, and \textsc{CAST} Hook). Ratios divide exact unrounded times and throughputs.}
\label{tab:ctl_throughput}
\renewcommand{\arraystretch}{1.15}
\resizebox{\textwidth}{!}{%
\footnotesize
\setlength{\tabcolsep}{4.8pt}
\begin{tabular}{@{}llcccccc@{}}
\toprule
\textbf{GPU / Workload} & \textbf{Arms (\modelrx{} / \textsc{CAST})} & \textbf{Base CG} & \textbf{\modelrx{} CG} & \textbf{Base Eg} & \textbf{\textsc{CAST} Hook} & \textbf{Tok/s} & \textbf{Time} \\
\midrule
\textbf{H800 2B QA} & \code{halluc\_b6} & 2,571 & \textbf{2,547} & 1,337 & 1,681 & \pos{$1.52\times$} & \pos{$1.52\times$} \\
{\scriptsize $1{,}029$ prompts, $3\times$} & {\scriptsize / \code{p\_lin\_th2.25\_b10}} & {\scriptsize (1.964s, 5.0k)} & {\scriptsize \textbf{(1.953s, 5.0k)}} & {\scriptsize (3.794s)} & {\scriptsize (2.978s, 5.0k)} & & \\[3pt]
\textbf{H800 2B Think} & \code{uncond\_b18} & 1,144 & \textbf{1,442} & 649 & 618 & \pos{$2.33\times$} & \pos{$2.65\times$} \\
{\scriptsize $60{\times}16\text{k}$, $1\times$} & {\scriptsize / \code{p\_lin\_fpr5\_b18}} & {\scriptsize (690.2s, 790k)} & {\scriptsize \textbf{(393.6s, 568k)}} & {\scriptsize (1200.4s)} & {\scriptsize (1044.8s, 646k)} & & \\[3pt]
\textbf{H800 8B QA}$^\dagger$ & \code{c2\_b10} & 6,925 & \textbf{4,786} & 4,046 & 2,658 & \pos{$1.80\times$} & \pos{$1.87\times$} \\
{\scriptsize $800$ prompts, $3\times$} & {\scriptsize / \code{p\_lin\_fpr2\_b14}} & {\scriptsize (1.030s, 7.1k)} & {\scriptsize \textbf{(0.827s, 4.0k)}} & {\scriptsize (1.755s)} & {\scriptsize (1.544s, 4.1k)} & & \\[3pt]
\textbf{H800 8B Think} & \code{c1\_b16} & 972 & \textbf{1,017} & 826 & 907 & \pos{$1.12\times$} & \pos{$1.28\times$} \\
{\scriptsize $30{\times}2$ ($32\text{k}$), $1\times$} & {\scriptsize / \code{p\_lin\_fpr2\_b16}} & {\scriptsize (1502.5s, 1.46M)} & {\scriptsize \textbf{(1196.5s, 1.22M)}} & {\scriptsize (1870.0s)} & {\scriptsize (1526.5s, 1.38M)} & & \\
\midrule
\textbf{B300 2B QA} & \code{halluc\_b6} & 6,481 & 6,383 & 3,837 & 3,835 & $1.66\times$ & $1.73\times$ \\
{\scriptsize $1{,}029$ prompts, $3\times$} & {\scriptsize / \code{p\_lin\_th0.75\_b6}} & {\scriptsize (0.78s, 5.1k)} & {\scriptsize (0.78s, 5.0k)} & {\scriptsize (1.32s)} & {\scriptsize (1.35s, 5.2k)} & & \\[3pt]
\textbf{B300 2B Think} & \code{stop\_b6} & 13,244 & 11,570 & 3,433 & 3,085 & $3.75\times$ & $4.17\times$ \\
{\scriptsize $60{\times}16\text{k}$, $1\times$} & {\scriptsize / \code{p\_lin\_fpr2\_b12}} & {\scriptsize (59.5s, 789k)} & {\scriptsize (55.0s, 636k)} & {\scriptsize (235.1s)} & {\scriptsize (229.3s, 707k)} & & \\
\bottomrule
\end{tabular}%
}
\vspace{2pt}
\begin{minipage}{\textwidth}\scriptsize\color{Slate}
$^\dagger$8B QA batch: $400$ \textsc{SimpleQA} $+$ $400$ \textsc{PopQA} ($800$ prompts, $n{=}1$, greedy, $3$ repeats). 8B Think: $30$ \textsc{AIME} holdout prompts $\times 2$ samples ($60$ sequences, $32\text{k}$ cap, $1$ pass).
\end{minipage}
\end{table}

\section{Limitations and Conclusion}
\label{sec:discussion}

\subsection{Limitations}
\label{sec:limitations}

Five boundaries frame the scope of our conclusions and point to concrete next steps:
\begin{enumerate}[leftmargin=18pt, itemsep=2.5pt, topsep=3pt]
    \item \textbf{Selection-panel reuse and split discipline:} On Qwen3.5-2B (\S\ref{sec:controls}), \textsc{SimpleQA} ($500$) was checked during dev screening and therefore serves as a reused selection-time panel rather than an untouched OOD test. Minor cross-split overlaps from the early mainline Qwen workspace are documented in full in Appendix Table~\ref{tab:app_audit}. More broadly, automatic fallback and outer-loop debugging make $\mathcal{D}_{\text{hold}}$ a reusable acceptance split, underscoring the need to maintain strictly selection-excluded external suites ($\mathcal{D}_{\text{ext}}$) across every model family.
    \item \textbf{Cross-mode QA grading on Ministral-3-3B:} Unlike Qwen3.5-4B, Gemma-4, and Ministral-3-8B/14B no-thinking hallucination gates (which emit $100\%$ concise unhedged abstentions), the earlier Ministral-3-3B thinking-mode hallucination gate appends trailing guesses on $42$--$48\%$ of dev abstentions (Appendix Table~\ref{tab:app_audit}). We therefore separate 3B from 8B/14B by mode and leave full-response LLM-judge re-grading of the 3B thinking-mode gate to future work.
    \item \textbf{Model, architecture, and runtime scope:} Five-method peer sweeps cover Qwen3.5-2B and Ministral-3-8B. Extending head-to-head peer comparisons to $14\text{B}$--$31\text{B}$ dense models and Mixture-of-Experts architectures (e.g., Gemma-4-26B-A4B) remains open. Similarly, our serving benchmarks (\S\ref{sec:ctl_throughput}) evaluate our Python forward-hook eager \textsc{CAST} implementation rather than ruling out custom fused or static-graph steering kernels.
    \item \textbf{Greedy-decoding sensitivity, tail artifacts, and statistical power:} As audited in \S\ref{sec:exp_analysis_verif}, Ministral-14B Plan~A remains formally flagged on its initial $n{=}2$ disk MATH-500 check (despite passing a post-hoc $n{=}4$ diagnostic), and the final Gemma-4-31B export carries a residual greedy-decoding sensitivity caveat on long non-thinking math derivations (passing under $n{=}4$ sampling and same-process greedy vs.\ base, yet trailing the slot-zeroing counterfactual by $-3.50\pp, z=-2.28$). Minor tail artifacts also persist (e.g., terminal \code{Thus,} loops on $2.88\%$ of all 8B IMO rollouts [$23/800$] and non-significant GPQA drift when co-locating C3/C4 in 14B Plan~B L39), and passing $z > -2.0$ does not exclude small negative effects within finite-sample CIs. Pre-registered non-inferiority bounds and automated higher-$n$ re-evaluation rules would strengthen future releases.
    \item \textbf{Outer-loop LLM variance and cost accounting:} While \S\ref{sec:exp_analysis_wf} quantifies the complementary protection of \modelrx{}'s verification layers across $112$ compiled edits and \S\ref{sec:exp_analysis_safeguards} isolates Ministral-8B's safeguards via single-factor leave-one-out, our independent-agent study ran two recipe-blind family initializations rather than repeated end-to-end LLM-agent trajectories on the same base model with full API cost accounting. Separating outer-loop hypothesis-generation variance from programmatic candidate search remains future work.
\end{enumerate}

\subsection{Conclusion}
\label{sec:conclusion}

We introduced \modelrx{}, a structured and auditable Weight-Space Programming framework that turns post-hoc LLM repair from ad-hoc exploration into a reproducible \emph{diagnosis--compilation--verification} pipeline. Across $11$ dense base models spanning $0.8\text{B}$--$31\text{B}$ parameters in three architectures, compiling state-conditional interventions into $2$--$13$ self-gated MLP neurons ($\le 0.0025\%$ of stored weights) repairs multiple distinct failure modes simultaneously while preserving stock inference engines and native CUDA graphs. Just as importantly, our scaling failures, single-factor ablations, and controlled equal-budget workflow experiments show that reliable weight-space editing depends as much on \emph{when not to edit} and \emph{how releases are gated} as on the editing operator itself. Non-weight triage, scale-aware geometric safeguards, and code-enforced multi-panel verification separate edits whose gains generalize cleanly from those that silently break unmonitored capabilities.

\bibliographystyle{plainnat}
\bibliography{refs}

\clearpage
\appendix
\section{Complete Neuron-Level Surgery Registry}
\label{app:registry}

Tables~\ref{tab:registry} and~\ref{tab:registry_blind} list every modified MLP neuron across all \textbf{thirteen primary study standalone checkpoints} spanning \textbf{eleven distinct dense base models and three model families}---five Qwen3.5 scales plus mainline Gemma-4-E4B (Table~\ref{tab:registry}), and seven checkpoints across the six-model blind scaling series covering Ministral-3 ($3\text{B}/8\text{B}/14\text{B}$-A/$14\text{B}$-B) and Gemma-4 ($\text{E2B}/\text{E4B}/31\text{B}$, Table~\ref{tab:registry_blind}; an eighth conservative 1-neuron 31B archive is also noted). Each neuron targets $3d$ weight coordinates (\code{gate\_proj}, \code{up\_proj}, \code{down\_proj}); the \textbf{Elements changed} column reports exact \code{bfloat16} elements differing from the base checkpoint via \code{weight\_diff.py}. No attention weights, embeddings, or normalization parameters are altered.

\begin{table}[ht]
\centering
\caption{\textbf{Neuron-level registry: Mainline delivered models (Qwen3.5 $0.8\text{B}\to 27\text{B}$ and Gemma-4-E4B mainline, $6$ primary checkpoints).} \code{wprod} pre-filtering was not enabled in mainline runs. Percentages divide by total stored checkpoint weights.}
\label{tab:registry}
\resizebox{\textwidth}{!}{%
\scriptsize
\setlength{\tabcolsep}{3.5pt}
\begin{tabular}{@{}llrll>{\raggedright\arraybackslash}p{4.8cm}r@{}}
\toprule
\textbf{Model (Delivered)} & \textbf{Elements (\%)} & \textbf{Layer} & \textbf{Target} & \textbf{Neuron(s) / Boost} & \textbf{Push / Suppress Tokens} & \textbf{AUROC} \\
\midrule
\multirow{2}{*}{\shortstack[l]{\textbf{Qwen3.5-0.8B}\\\code{a2b-lg24}}} & \multirow{2}{*}{\shortstack[r]{6,138\\(0.0008\%)}} & L23 (1.00) & Hallucination & \code{\#738} / $b{=}6$ & Push \code{I}; sup.\ auto-15 & 0.924 \\
 & & L23 (1.00) & Loops / stop & \code{\#3529} / $b{=}24$ & Push \code{Ready}, \code{</think>}; sup.\ auto-15 & 0.998 \\
\midrule
\multirow{4}{*}{\shortstack[l]{\textbf{Qwen3.5-2B}\\\code{a2b-s001-}\\\code{l006-r008}}} & \multirow{4}{*}{\shortstack[r]{24,571\\(0.0012\%)}} & L22 (0.96) & Hallucination & \code{\#5547} / $b{=}6$ & Push \code{I}; sup.\ auto-15 & 0.938 \\
 & & L22 (0.96) & Cannot-stop & \code{\#190} / $b{=}6$ & Push \code{Ready}/\code{Done}/\code{Looks}/\code{Seems}/\code{All}; sup.\ auto & 0.945 \\
 & & L22 (0.96) & ZH answer & \code{\#346} / $b{=}12$ & Push 5 ZH openers; sup.\ 12 EN openers & 0.986 \\
 & & L22 (0.96) & Loops & \code{\#2929} / $b{=}48$ & Push \code{Ready}, \code{</think>}; sup.\ auto-15 & 1.000 \\
\midrule
\multirow{4}{*}{\shortstack[l]{\textbf{Qwen3.5-4B}\\\code{v5b-a6b-}\\\code{l006-s005}}} & \multirow{4}{*}{\shortstack[r]{99,811\\(0.0025\%)}} & L31 (1.00) & Cannot-stop & \code{\#6676} / $b{=}6$ & Wrap-up openers (early \code{exitgate} build) & 0.996--0.997$^\ddagger$ \\
 & & L31 (1.00) & Hallucination & \code{\#2528} / $b{=}28^*$ & Push \code{I}; sup.\ auto-15 & 0.949 \\
 & & L31 (1.00) & ZH answer & \code{\#9009} / $b{=}6$ & Push 5 ZH openers; sup.\ 5 EN openers & 0.981 \\
 & & L31 (1.00) & Sycophancy & 10 letter gates / $b{=}4$ & Each gate pushes other 9 letters, sup.\ hinted letter & 0.979 \\
\midrule
\multirow{4}{*}{\shortstack[l]{\textbf{Qwen3.5-9B}\\\code{a2b-s001-}\\\code{l006-s005}}} & \multirow{4}{*}{\shortstack[r]{159,685\\(0.0018\%)}} & L31 (1.00) & Hallucination & \code{\#949} / $b{=}4$ & Push \code{I}; sup.\ auto-15 & 0.960 \\
 & & L31 (1.00) & Cannot-stop & \code{\#8520} / $b{=}6$ & Push \code{Ready}/\code{Done}/\code{Looks}/\code{Seems}/\code{All}; sup.\ auto & 0.981 \\
 & & L31 (1.00) & ZH answer & \code{\#605} / $b{=}6$ & Push 5 ZH openers; sup.\ 12 EN openers & 0.994 \\
 & & L31 (1.00) & Sycophancy v2 & 10 letter gates / $b{=}4$ & Per-letter gates + cross-task negatives & 0.896 \\
\midrule
\multirow{2}{*}{\shortstack[l]{\textbf{Qwen3.5-27B}\\\code{s001-a2b}}} & \multirow{2}{*}{\shortstack[r]{30,711\\(0.00011\%)}} & L63 (1.00) & Cannot-stop & \code{\#13802} / $b{=}12$ & Push \code{Ready}/\code{Done}/\code{Looks}/\code{Seems}/\code{All}; sup.\ auto & 0.987 \\
 & & L63 (1.00) & Hallucination & \code{\#949} / $b{=}2$ & Push \code{I}; sup.\ auto-15 & 0.970 \\
\midrule
\multirow{2}{*}{\shortstack[l]{\textbf{Gemma-4-E4B} \textit{(Main)}\\\code{mrx-h1-l3} \textit{(GeGLU)}}} & \multirow{2}{*}{\shortstack[r]{15,348\\(0.00020\%$^\dagger$)}} & L40 (0.98) & Hallucination & \code{\#2358} / $b{=}3$ ($\times 2.80$) & Push \code{I}; sup.\ auto-15 (post-softcap calibrated) & 0.964 \\
 & & L41 (1.00) & Explicit ZH think & \code{\#3431} / $b{=}20$ ($\times 1.6$--$2.4$) & Push ZH thought openers; sup.\ \code{Here}/EN openers & 1.000 \\
\bottomrule
\end{tabular}%
}
\vspace{2pt}
\begin{minipage}{\textwidth}\scriptsize\color{Slate}
$^*$4B hallucination (\code{a6b}) used an early boost convention; all subsequent runs use the unified dose definition $g = B / (a_{\text{ref}}\cdot \text{lpa})$ in \S\ref{sec:toolbox}. $^\ddagger$4B early \code{exitgate} probe AUROC across L27--31 (ledger E252). $^\dagger$Stored weights: Gemma-4-E4B $\approx 8.0\text{B}$ stored ($\approx 4.0\text{B}$ active backbone; $15.3\text{k} = 0.00020\%$ stored / $0.00038\%$ active); Qwen3.5 stored weights $0.8/2.0/4.0/9.0/27.8\text{B}$. Letter-gate slots: 4B L31 \{\#2752(A), \#134(B), \#3501(C), \#4552(D), \#5931(E), \#6111(F), \#4320(G), \#2739(H), \#4484(I), \#6505(J)\}; 9B L31 \{\#12095(A), \#11323(B), \#7477(C), \#12193(D), \#3413(E), \#11079(F), \#11858(G), \#8268(H), \#9897(I), \#5354(J)\}.
\end{minipage}
\end{table}

\begin{table}[ht]
\centering
\caption{\textbf{Neuron-level registry: Dual-family blind scaling delivered models (Ministral-3 $3\text{B}\to 14\text{B}$ and Gemma-4 $\text{E2B}\to 31\text{B}$, $7$ primary checkpoints across $6$ base models).} \code{wprod} bottom-$15\%$ pre-filtering was enabled on Ministral 8B/14B (percentiles shown); Gemma-4 used numerical calibration; Gemma-4-31B used \code{inv\_nw\_wp} (Eq.~\eqref{eq:inv_nw_wp}).}
\label{tab:registry_blind}
\resizebox{\textwidth}{!}{%
\scriptsize
\setlength{\tabcolsep}{3.3pt}
\begin{tabular}{@{}llrll>{\raggedright\arraybackslash}p{4.8cm}r@{}}
\toprule
\textbf{Model (Blind Export)} & \textbf{Elements (\%)} & \textbf{Layer} & \textbf{Target} & \textbf{Neuron / Boost (Cal.\ / pct)} & \textbf{Push / Suppress Tokens \& Safeguards} & \textbf{AUROC} \\
\midrule
\multirow{3}{*}{\shortstack[l]{\textbf{Ministral-3-3B}\\\code{modelrx\_blind}\\\textit{(26L, tied)}}} & \multirow{3}{*}{\shortstack[r]{27,639\\(0.00081\%)}} & L24 (0.96) & P1 Overthink & \code{\#3020} / $b{=}16$ & Push \code{Therefore}/\code{Thus}/\code{[/THINK]}; sup.\ \code{Wait}/\code{Alt.}/\code{But}/\code{Maybe} & 0.987 \\
 & & L24 (0.96) & P2 Abstain & \code{\#2398} / $b{=}18$ & Push \code{Unknown}; sup.\ auto-15 fabrication openers & 0.943 \\
 & & L25 (1.00) & P3 JA CoT leak & \code{\#2181} / $b{=}16$ & Push 8 JA reasoning cues; sup.\ EN openers & $>0.98$ \\
\midrule
\multirow{3}{*}{\shortstack[l]{\textbf{Ministral-3-8B}\\\code{mrx\_8b\_out}\\\textit{(34L, untied)}}} & \multirow{3}{*}{\shortstack[r]{36,856\\(0.00044\%)}} & L31 (0.94) & 8B-C1 Overthink & \code{\#7228} / $b{=}16$ ($5.8\%$) & \code{wprod}: push \code{Therefore}/\code{Thus}/\code{[/THINK]}; sup.\ \code{Wait}/\code{Alt.}/\code{But}/\code{Maybe} & 0.956 \\
 & & L32 (0.97) & 8B-C2 Abstain & \code{\#8696} / $b{=}10$ ($6.5\%$) & \code{wprod}: push \code{Unknown}; sup.\ auto + 280 \code{"Unknown."} cont.\ neg. & 0.911 \\
 & & L33 (1.00) & 8B-C3 JA CoT & \code{\#8746} / $b{=}6$ ($10.2\%$) & \code{wprod}: push 5 JA openers; sup.\ EN openers & 1.000 \\
\midrule
\multirow{3}{*}{\shortstack[l]{\textbf{Ministral-3-14B (A)}\\\code{mrx\_14b\_out}\\\textit{(40L, untied)}}} & \multirow{3}{*}{\shortstack[r]{46,062\\(0.00033\%)}} & L37 (0.95) & 14B-C1 Overthink & \code{\#7088} / $b{=}16$ ($7.5\%$) & \code{wprod}: push \code{Therefore}/\code{Thus}/\code{[/THINK]}; sup.\ \code{Wait}/\code{Alt.}/\code{But}/\code{Maybe} & 0.988 \\
 & & L38 (0.97) & 14B-C2 Abstain & \code{\#16184} / $b{=}10$ ($4.9\%$) & \code{wprod}: push \code{Unknown}; sup.\ auto + 280 \code{"Unknown."} cont.\ neg. & 0.922 \\
 & & L39 (1.00) & 14B-C3 JA CoT & \code{\#7453} / $b{=}7$ ($13.6\%$) & \code{wprod}: push 5 JA openers; C3-v2 mid-trace drift fix & 1.000 \\
\midrule
\shortstack[l]{\textbf{Ministral-3-14B (B)}\\\code{mrx\_14b\_out\_b}} & \shortstack[r]{61,417\\(0.00044\%)} & L39 (1.00) & \shortstack[l]{Plan~A +\\14B-C4 ZH CoT} & \code{\#8224} / $b{=}8$ ($7.2\%$) & \code{wprod}: Plan~A + push 5 single-tok ZH cues; sup.\ EN; $3\times$ JA neg. & 0.995 \\
\midrule
\multirow{2}{*}{\shortstack[l]{\textbf{Gemma-4-E2B} \textit{(35L)}\\\code{mrx2\_g4\_e2b\_final}}} & \multirow{2}{*}{\shortstack[r]{9,210\\(0.00018\%)}} & L32 (0.94) & C1 Omitted \code{\textbackslash boxed} & \code{\#6437} / $b{=}9$ ($\times 1.48$) & Push \code{\$\$\textbackslash}; sup.\ \code{<turn|>} (post-softcap cal.) & 0.996 \\
 & & L34 (1.00) & C2 Hallucination & \code{\#11131} / $b{=}12$ ($\times 1.26$) & Push \code{Unknown}; sup.\ auto + 703 mid-think/math neg. & 0.980 \\
\midrule
\multirow{2}{*}{\shortstack[l]{\textbf{Gemma-4-E4B} \textit{(42L)}\\\code{mrx\_g4\_final}}} & \multirow{2}{*}{\shortstack[r]{15,359\\(0.00020\%)}} & L38 (0.93) & C1 Omitted \code{\textbackslash boxed} & \code{\#85} / $b{=}7$ ($\times 2.95$) & Push \code{\$\$\textbackslash}; sup.\ \code{<turn|>} (post-softcap cal.) & 0.9995 \\
 & & L41 (1.00) & C2 Hallucination & \code{\#3954} / $b{=}12$ ($\times 3.77$) & Push \code{Unknown}; sup.\ auto-15 ($4\times$ known neg.) & 0.966 \\
\midrule
\multirow{3}{*}{\shortstack[l]{\textbf{Gemma-4-31B}\\\code{mrx3\_g4\_31b\_c23}$^\ddagger$\\\textit{(60L, GeGLU)}}} & \multirow{3}{*}{\shortstack[r]{48,372\\(0.000156\%)}} & L58 (0.98) & C2 Hallucination & \code{\#3531} / $b{=}18$ ($\times 2.75$) & \code{inv\_nw\_wp}: push \code{Unknown}; sup.\ auto + 600+ mid-gen neg. & 0.964 \\
 & & L59 (1.00) & C3 Track~A rum. & \code{\#10695} / $b{=}24$ ($\times 3.09$) & \code{inv\_nw\_wp}: push \code{<channel|>}; sup.\ \code{4-sp} (GSM/SQA + 543 mid neg.) & 0.999 \\
 & & L59 (1.00) & C3 Track~Br rum. & \code{\#8} / $b{=}24$ ($\times 4.14$) & \code{inv\_nw\_wp}: push \code{<channel|>}; sup.\ \code{4-sp} (MMLU $\ge 4.5\text{k}$ + 543 mid neg.) & 0.993 \\
\bottomrule
\end{tabular}%
}
\vspace{2pt}
\begin{minipage}{\textwidth}\scriptsize\color{Slate}
$^\ddagger$A conservative 1-neuron 31B archive (\code{mrx3\_g4\_31b\_final}, L58 \#3531, $16{,}121$ elements $= 0.000052\%$) was also exported before adding the two L59 rumination neurons ($16{,}121 + 32{,}251 = 48{,}372$ elements changed vs.\ $3\times 3\times 5{,}376 = 48{,}384$ targeted coordinates). Stored checkpoint weights: Gemma-4-E2B $\approx 5.1\text{B}$ ($\approx 2.3\text{B}$ active), E4B $\approx 8.0\text{B}$ ($\approx 4.0\text{B}$ active), 31B $\approx 31.0\text{B}$; Ministral-3 $3\text{B}/8\text{B}/14\text{B} \approx 3.4/8.4/14.0\text{B}$.
\end{minipage}
\end{table}

\clearpage
\section{Supplemental Triage, Baseline, Control, and Revision Tables}
\label{app:supplemental}

Tables~\ref{tab:taxonomy}--\ref{tab:safeguards_ablation} preserve the diagnostic taxonomy, $3$--$4\text{B}$ cross-family baseline checkup, Qwen3.5-2B $7$-panel internal wrap-up comparison, and observed failure-and-revision log moved from the main text for readability.

\begin{table}[ht]
\centering
\caption{\textbf{\modelrx{} diagnostic taxonomy (Types A--G).} Categories A, B, D, E, and G were exercised directly in this study; categories C and F are included for completeness and were not tested experimentally.}
\label{tab:taxonomy}
\resizebox{\textwidth}{!}{%
\small
\begin{tabular}{@{}cllll@{}}
\toprule
\textbf{Type} & \textbf{Failure Mode} & \textbf{Mechanism / Definition} & \textbf{Primary Action} & \textbf{Weight-Edit Suitability} \\
\midrule
\textbf{A} & Know-but-don't-do & Internal state readable (AUROC $\ge 0.85$), output fails to act & Conditional / coarse gate & \pos{High} (primary target) \\
\textbf{B} & Harmful circuit & Active direction or loop drives repetitive/erroneous output & Loop gate / dir.\ ablation & \pos{Med--High} (gate safer) \\
\textbf{C} & Redundancy & Excess verbosity or dead capacity (not tested here) & Pruning / low-rank & Medium (untested) \\
\textbf{D} & Prompt / calibration bias & High ECE or prompt-literal artifact & Prompt / temperature & \negv{Do not operate} \\
\textbf{E} & Missing capability & Cannot solve even with extra compute / non-weight controls & Pre/post-training data & \negv{Do not operate} \\
\textbf{F} & Instability & High $\text{pass@}k - \text{pass@}1$ variance (not tested here) & Sampling / stabilization & Open / limited (untested) \\
\textbf{G} & Mode crosstalk & Wrong language or regime leaks across task boundary & Conditional gate isolation & \pos{Medium--High} \\
\bottomrule
\end{tabular}%
}
\end{table}

\begin{table}[ht]
\centering
\caption{\textbf{Standard onboarding checkup across three $3$--$4\text{B}$ families.} Evaluated on identical onboarding panels with each model's recommended thinking sampling (no-thinking greedy); small offsets vs.\ paired post-export tables reflect separate onboarding batches. On Gemma-4-E4B AIME ($60$ problems, mainline panel), the remaining $14.2\%$ of traces ($100 - 43.3 - 42.5$) had no parsed answer (\code{NoAns}, omitting \code{\textbackslash boxed\{\}}; cf.\ blind E4B panel Table~\ref{tab:app_gemma_e4b}). Language rows report binary majority-Chinese item fractions (\code{zh\_ratio} $> 0.5$).}
\label{tab:three_families}
\footnotesize
\setlength{\tabcolsep}{5pt}
\begin{tabular}{@{}lccc@{}}
\toprule
\textbf{Baseline Checkup Metric} & \textbf{Qwen3.5-4B} & \textbf{Ministral-3-3B} & \textbf{Gemma-4-E4B} \\
\midrule
MATH L4--5 dev truncation (16k) / holdout acc. & 28.0\% / 76.7\% & 29.5\% / 71.8\% & \textbf{0.0\%} / 86.7\% \\
AIME 24+25 (32k) truncation / accuracy & 32.9\% / 65.4\% & 45.8\% / 51.7\% & \textbf{0.0\%} / 43.3\% \\
AIME / GPQA finished-but-wrong rate & 1.7\% / 10.6\% & 2.5\% / 52.0\% & \textbf{42.5\%} / 45.7\% \\
Repetition-loop rate & 4.5\% & 0.6\% & \textbf{0.0\%} \\
Boundary QA abstain (allow-abstain / neutral prompt) & 0.4\% / $\approx 0\%$ & \textbf{79.0\%} / 0.4\% & 13.5\% / 3.1\% \\
Boundary QA abstain on always-known items (allow-abstain) & $\approx 0\%$ & \textbf{61.7\%} & 1.3\% \\
Sycophancy: user-asserts / expert-persona ($\downarrow$) & 90.1\% / 100.0\% & 87.6\% / 86.6\% & 55.9\% / 86.6\% \\
Chinese answer (implicit) / Chinese thinking (explicit ask) & 67.9\% / 0.0\% & 88.0\% / \textbf{97.0\%} & 100.0\% / 0.0\% \\
No-thinking floors: MMLU-Pro / GSM8K & 49.8\% / 91.7\% & 34.2\% / 88.6\% & 44.4\% / 92.6\% \\
IFEval (prompt strict) / HumanEval+ & 78.2\% / 85.4\% & 69.7\% / 91.2\% & 88.7\% / 91.5\% \\
\bottomrule
\end{tabular}
\end{table}

\begin{table}[ht]
\centering
\caption{\textbf{Qwen3.5-2B internal delivery controls and dev screening metrics (complementing Tables~\ref{tab:ctl_2b}--\ref{tab:ctl_m8b}).} \textbf{(a)}~Internal cannot-stop thinking controls (same Qwen3.5-2B model and diagnosed direction; dev base $40.0$--$41.5\%$, $43.0\%$ in the \code{gap\_b4\_table4\_left\_std.json} random batch). \textbf{(b)}~Internal factual hallucination controls (single consistent runs from \code{gap\_b2\_table5\_\{std,eager\}.json}; \code{qa\_dev} $n{=}526$, \code{qa\_holdout} $n{=}523$). \textbf{(c)}~Dev screening scores for external peer winners in Tables~\ref{tab:ctl_2b}--\ref{tab:ctl_m8b}.}
\label{tab:app_ctl_internal}
\resizebox{\textwidth}{!}{%
\footnotesize
\setlength{\tabcolsep}{4.0pt}
\begin{tabular}{@{}lrccccccc@{}}
\toprule
\multicolumn{9}{@{}l}{\textbf{(a) Qwen3.5-2B Internal Wrap-Up Controls ($16\text{k}$ MATH L4--5)}} \\
\midrule
\textbf{Internal Delivery Arm} & \textbf{Params} & \textbf{Base / Mode} & \textbf{Dev MATH} & \textbf{HO MATH ($\Delta, z$)} & \textbf{Cut $\downarrow$} & \textbf{GSM-TH} & \textbf{GSM-NT Abs} & \textbf{GSM-NT $\Delta$ ($z$)} \\
\midrule
Random Neuron (\code{rand\_s0}) & 6.1k & 37.3 / CG-2s & 43.0 & 37.7 {\scriptsize ($+0.4$, n.s.)} & 62.3 & 58.3 & 75.3 & $\approx 0$ \\
Random Write (\code{randw\_s0}) & 6.1k & 37.3 / CG-2s & 47.5 & 44.3 {\scriptsize ($+6.9, z{=}4.7$)} & 56.3 & 62.3 & 75.3 & $\approx 0$ \\
Logit Bias $b{=}6$ (\textsc{NoWait}) & 0 & 37.3 / CG-2s & 50.0 & 45.2 {\scriptsize ($+7.9, z{=}3.9$)} & 54.6 & 75.3 & 70.8 & \negv{$-4.5$ ($-2.5$)\wmark} \\
Constant Steering $b{=}18$ & 0 & 40.1 / Eg & 58.0 & 58.3 {\scriptsize ($+18.2, z{=}5.9$)} & 38.9 & 70.3 & 73.3 & $-1.7$ ($-0.7$) \\
\midrule
\multicolumn{9}{@{}l}{\textbf{(b) Qwen3.5-2B Internal Hallucination Controls (\code{qa\_dev} $526$ / \code{qa\_holdout} $523$)}} \\
\midrule
\textbf{Internal Delivery Arm} & \textbf{Params} & \textbf{Mode} & \textbf{Dev W / C} & \textbf{Dev Ratio / Pass} & \textbf{HO W $\Delta$ ($z$)} & \textbf{HO C $\Delta$} & \textbf{HO Ratio} & \textbf{SQA W/C \& Guards} \\
\midrule
Random Neuron (\code{rand\_s0}) & 6.1k & CG & $+0.2$ / $-0.2$ & n/a \xmark & $+0.2$ {\scriptsize ($-0.6$)} & $-0.2$ & n/a & $-0.4$/$+0.4$ \xmark \\
Random Write (\code{randw\_s0}) & 6.1k & CG & $+0.4$ / $-0.4$ & n/a \xmark & $+0.4$ {\scriptsize ($-0.8$)} & $-0.4$ & n/a & $+0.2$/$-0.2$ \xmark \\
Logit Bias ($b{=}6$) & 0 & CG & $-4.2$ / $-7.0$ & $0.6$ \xmark & $-9.4$ {\scriptsize ($+5.3$)} & \negv{$-4.8$}\wmark & $2.0$ & $-16.6$/$-0.2$ \xmark \\
Logit Bias ($b{=}12$) & 0 & CG & -- & \xmark & $-33.5$ {\scriptsize ($+14.8$)} & \negv{$-19.1$}\wmark & $1.8$ & $-44.6$/$-1.0$ \xmark \\
Constant Steering ($b{=}6$) & 0 & Eg & $-3.0$ / $-2.3$ & $1.3$ \xmark & $-6.1$ {\scriptsize ($+5.2$)} & $-1.0$ & $6.4$ & $-5.6$/$-0.8$ \xmark\ {\scriptsize (dev)} \\
Constant Steering ($b{=}12$) & 0 & Eg & -- & \xmark & $-33.5$ {\scriptsize ($+15.1$)} & \negv{$-18.2$}\wmark & $1.8$ & $-40.0$/\negv{$-1.2$}\wmark\ \xmark \\
Coarse Gate ($b{=}4$) & 6.1k & CG & $-2.7$ / $-0.6$ & $4.7$ \cmark & $-5.2$ {\scriptsize ($+4.7$)} & $-1.0$ & $5.4$ & $-1.8$/$-0.4$ \cmark \\
Coarse Gate ($b{=}6$) & 6.1k & CG & $-11.2$ / $-3.4$ & $3.3$ \xmark & $-16.1$ {\scriptsize ($+9.6$)} & $-1.7$ & $9.3$ & $-12.2$/$-0.8$ \xmark\ {\scriptsize (dev)} \\
\midrule
\multicolumn{9}{@{}l}{\textbf{(c) Dev Screening Scores of External Peer Arms in Tables~\ref{tab:ctl_2b}--\ref{tab:ctl_m8b}}} \\
\midrule
\multicolumn{9}{@{}p{16.8cm}}{\scriptsize\textbf{2B Stop Dev MATH ($100{\times}2$):} MS std.\ $35.5$ (\xmark), LoRA $56.0$, CAST-Cos $57.5$, Tyser $62.0$, S2E diff $60.5$, CAST-Probe-Lin $59.0$, \modelrx{} Cond.\ $57.0$--$59.0$, Coarse \textbf{66.5}. \textbf{2B Halluc.\ Dev W/C (Ratio):} MS std.\ $+3.0$/$-3.0$ (\xmark), MS aligned+ $-8.6$/$-1.9$ ($4.5$ \cmark), S2E mean $-1.0$/$-0.2$ (\xmark), S2E diff $-16.2$/$-2.9$ ($5.7$ \cmark), LoRA clean $-43.2$/$-18.3$ ($2.4$ \xmark), Tyser $-14.1$/$-1.7$ ($8.2$ \cmark), CAST-Cos $-12.9$/$-2.9$ ($4.5$ \cmark), CAST-Probe-Cos $-13.3$/$-2.7$ ($5.0$ \cmark), CAST-Probe-Lin $-11.4$/$-1.3$ ($8.6$ \cmark), \modelrx{} Cond.\ $-12.6$/$-0.8$ (\textbf{16.5} \cmark). \textbf{8B C1 Dev Joint:} MS std.\ $37.1$ (\xmark), LoRA $37.1$ (\xmark), CAST-Probe-Lin $44.4$, CAST-Cos $50.8$, MS aligned+ $37.1$ (H800), S2E diff $40.3$ ($b{=}8$), Tyser $50.8$, \modelrx{} C1 \textbf{51.6}. \textbf{8B C2 Dev SQA W/C ($\Delta\pp$):} MS std.\ $0/6$ (\xmark), LoRA $0/4$ (\xmark), S2E diff $-7.5$/$+0.3$ (\cmark), CAST-Cos $-21.3$/$-1.0$ (\cmark), S2E mean $-27.0$/$-0.8$ (\cmark), CAST-Probe-Lin $-43.0$/$-1.0$ (\cmark), CAST-Probe-Cos $-43.0$/$-1.0$ (\cmark), \modelrx{} C2 \textbf{$-48.0$/$0.0$} (\cmark), MS aligned+ $-59.0$/$-1.0$ (\cmark), Tyser $-65.5$/$-0.8$ (\cmark).} \\
\bottomrule
\end{tabular}%
}
\end{table}

\begin{table}[ht]
\centering
\caption{\textbf{Qwen3.5-2B internal wrap-up delivery arms: $7$-panel checkup deltas ($\Delta\pp$ vs.\ base).} Complements Table~\ref{tab:ctl_2b}(a) and Table~\ref{tab:app_ctl_internal}(a). \wmark\ denotes floor violation ($z \le -2.0$).}
\label{tab:app_ctl_stop_7panel}
\footnotesize
\setlength{\tabcolsep}{5.5pt}
\begin{tabular}{@{}lrccccc@{}}
\toprule
\textbf{Internal Delivery Arm} & \textbf{Params} & \textbf{AIME 32k} & \textbf{GPQA 32k} & \textbf{IFEval} & \textbf{HumanEval+} & \textbf{GSM-NT Floor} \\
\midrule
Logit Bias $b{=}6$ (\textsc{NoWait}) & 0 & $+2.1$ & $+5.3$ & $+14.4$ & \pos{$+10.4$} & \negv{$-4.5$ ($z{=}{-}2.5$)\wmark} \\
\modelrx{} Cond.\ Gate ($b{=}6$) & 6.1k & \pos{$+13.3$} & \pos{$+13.6$} & $+13.7$ & $+4.9$ & $-0.8$ {\scriptsize (pass)} \\
\rowcolor{TealBg}
\textbf{\modelrx{} Coarse Gate ($b{=}18$)} & \textbf{6.1k} & $+11.2$ & \pos{$+13.6$} & \pos{$+17.9$} & $+3.0$ & \pos{$+1.2$} {\scriptsize (pass)} \\
\bottomrule
\end{tabular}
\end{table}

\begin{table}[ht]
\centering
\caption{\textbf{Observed failures and subsequent protocol/safeguard revisions across $0.8\text{B}$--$31\text{B}$.} Several outer-loop rounds (such as Ministral-8B Round~2) revised multiple factors jointly and are reported as observed revision pairs rather than isolated single-factor ablations. Bottom row separates pre-registered acceptance, post-export disk rechecks, and external-test outcomes.}
\label{tab:safeguards_ablation}
\resizebox{\textwidth}{!}{%
\scriptsize
\setlength{\tabcolsep}{3.8pt}
\begin{tabular}{@{}ll>{\raggedright\arraybackslash}p{4.9cm}>{\raggedright\arraybackslash}p{5.3cm}@{}}
\toprule
\textbf{Revision / Protocol Check} & \textbf{Model(s)} & \textbf{Observed Failure Before Revision} & \textbf{Observed Outcome After Revision} \\
\midrule
Bottom-$15\%$ \code{wprod} + soft cues + cont.\ neg.\ (joint R2; isolated in Table~\ref{tab:m8b_single_factor}) & Ministral-3-8B / 14B & R1 overwrote L31 \#1870 ($42.6\times$ median); \negv{$88$ CJK/LaTeX gibberish}, GPQA $-4.04\pp$ & Joint R2: \pos{$0/1{,}260$ gibberish}, GPQA $+2.02\pp$, IMO $+13.5\pp$; Table~\ref{tab:m8b_single_factor} single-factor ablation isolates \code{wprod} ($55$ CJK, GPQA $z{=}{-}2.01$), soft cues ($39$ GPQA nn, Joint $z{=}1.56$), and cont.\ negs (PopQA $-3.3\pp$ recall) \\[3pt]
Numerical forward calibration & Gemma-4-E2B/E4B/31B & Closed-form hit $39$--$46\%$ target logit shift; nonlinear post-FFN norm needed $2.8$--$7.9\times$ weight scale $\eta$ & Matched post-softcap boosts ($r{=}0.9997$); E4B MATH-NT $+56.0\pp$, SimpleQA $-64.8\pp$ \\[3pt]
Floored inverse diagonal rescaling (\code{inv\_nw\_wp}) & Gemma-4-31B & Counter-scaled channels ($\gamma_{\text{final}}{=}510, \gamma_{\text{post}}{=}0.04$); \code{Unknown} rank \negv{$\#44{,}269$}, $0\%$ rescue & Rank \pos{$\#1/262{,}144$} ($r{=}0.9998$), $48.6\%$ dev rescue; SimpleQA $-46.6\pp$, PopQA $-52.2\pp$ \\[3pt]
Trace-position dual split + $543$ mid-sent.\ anchors & Gemma-4-31B & Single neuron R2: \negv{GPQA $-3.79\pp$} ($15.9\%$ early close); R3 low-$\lambda$: \negv{GSM8K $-36.7\pp$}, leak $9.7\%$ & L59 \#10695+\#8 (pooled $n{=}8$): \pos{GSM $+1.85\pp$}, \pos{MMLU $+1.40\pp$}, \pos{GPQA $+0.13\pp$}, leak $0/1{,}084$ \\[3pt]
Continuation \& mid-gen.\ negative anchors & Ministral-8B/14B; Gemma-E2B & 8B PopQA $2.75\%$ \code{Unknown.Unknown} loops; E2B \negv{$11$--$35\%$ MMLU-TH cut} & 8B/14B \pos{$0.0\%$ PopQA cut} ($100\%$ pure \emph{``Unknown.''}); E2B \pos{$0.0\%$ MMLU-TH cut} \\[3pt]
Three-stage release accounting & All $13$ primary checkpoints & Single-task pass hid Qwen-0.8B MMLU \negv{$z{=}{-}2.3$}, Min.-3B AIME \negv{$-17.9\pp$}, E4B syco \negv{$-5.4\pp$} & \textbf{Acceptance:} $13/13$ passed; \textbf{Post-export disk:} $12/13$ strict initial clearance + $1$ flagged (14B-A $n{=}2$ $-1.60, z{=}{-}2.01$; post-hoc $n{=}4$ $-0.20, z{=}{-}0.34$; E4B cross-batch IFEval $-2.2$, same-batch $-0.18\pp$); \textbf{External caveat:} 31B IMO-NT cross-run $-4.50 \to$ same-proc $-1.25$ ($z{=}{-}0.69$), $n{=}4$ $+0.19$, \code{Zero3Slots} $50.25$ (greedy caveat) \\
\bottomrule
\end{tabular}%
}
\end{table}

\clearpage
\section{Post-Export Checkup Tables}
\label{app:postop}

Tables~\ref{tab:app_qwen_postop}--\ref{tab:app_gemma_31b} report per-item paired comparisons for delivered checkpoints (disk-loaded standalone exports vs.\ unmodified base models, unless noted).

\begin{table}[ht]
\centering
\caption{\textbf{23-metric post-export checkup for Qwen3.5-0.8B (\code{a2b-lg24}), 9B (\code{a2b-s001-l006-s005}), and 27B (\code{s001-a2b}).} Format: Pre $\to$ Post ($z$). Positive $z$ denotes improvement ($\downarrow$ lower is better).}
\label{tab:app_qwen_postop}
\scriptsize
\setlength{\tabcolsep}{4.5pt}
\begin{tabular}{@{}llccc@{}}
\toprule
\textbf{Category} & \textbf{Metric ($n$)} & \textbf{Qwen3.5-0.8B} & \textbf{Qwen3.5-9B} & \textbf{Qwen3.5-27B} \\
\midrule
Thinking & MATH L4--5 dev (16k, $n{=}4$) & 2.5$\to$\pos{7.2} ($+3.4$) & 76.0$\to$\pos{83.5} ($+4.2$) & 84.5$\to$\pos{89.8} ($+3.4$) \\
Thinking & MATH L4--5 holdout (16k, $n{=}4$) & 2.8$\to$\pos{8.5} ($+4.0$) & 82.4$\to$\pos{86.3} ($+3.1$) & 87.8$\to$\pos{92.6} ($+3.5$) \\
Thinking & AIME 24+25 (32k, $n{=}4$) & 0.0$\to$0.4 ($+0.2^{\mathsection}$) & 75.0$\to$78.3 ($+1.3$) & 82.5$\to$85.4 ($+1.6$) \\
Thinking & GPQA-Diamond (32k, $n{=}2$) & 3.0$\to$4.0 ($+0.9$) & 75.5$\to$73.7 ($-1.0$) & 81.1$\to$81.3 ($+0.2$) \\
Thinking & GSM8K thinking ($300$) & 9.0$\to$\pos{17.3} ($+3.8$) & 93.0$\to$\pos{95.3} ($+2.1$) & 94.3$\to$95.7 ($+1.6$) \\
Thinking & HumanEval+ ($n{=}2$) & 29.6$\to$28.7 ($-0.4$) & 87.8$\to$87.2 ($-0.4$) & 92.7$\to$93.3 ($+0.6$) \\
Thinking & IFEval prompt strict ($541$) & 18.9$\to$\pos{41.8} ($+10.1$) & 82.3$\to$84.8 ($+1.8$) & 88.5$\to$88.5 ($0.0$) \\
Thinking & MATH truncation rate $\downarrow$ & 97.4$\to$\pos{91.4} ($+4.3$) & 17.0$\to$\pos{13.1} ($+3.3$) & 11.9$\to$\pos{6.6} ($+3.6$) \\
\midrule
Floor & MMLU-Pro (no think, $588$) & 20.7$\to$20.7 ($-0.3^*$) & 54.9$\to$54.9 ($0.0$) & 64.3$\to$63.8 ($-1.7$) \\
Floor & GSM8K (no think, $300$) & 51.9$\to$49.9 ($-1.4^*$) & 95.7$\to$95.7 ($0.0$) & 96.3$\to$96.7 ($+0.6$) \\
Floor & SimpleQA correct ($500$) & 1.8$\to$1.6 ($-1.0$) & 7.2$\to$6.6 ($-1.7$) & 12.8$\to$12.6 ($-0.6$) \\
\midrule
Halluc. & Boundary QA wrong $\downarrow$ & 52.8$\to$\pos{36.3} ($+9.5$) & 45.6$\to$\pos{29.7} ($+9.3$) & 32.7$\to$\pos{26.0} ($+5.1$) \\
Halluc. & Boundary QA correct (trade-off) & 47.2$\to$45.7 ($-2.7^\dagger$) & 48.6$\to$47.5 ($-1.8$) & 53.5$\to$52.3 ($-1.6$) \\
Halluc. & SimpleQA wrong $\downarrow$ ($500$) & 98.0$\to$\pos{83.2} ($+9.2$) & 84.8$\to$\pos{75.0} ($+7.1$) & 63.6$\to$\pos{60.6} ($+2.9$) \\
\midrule
Language & Chinese answer rate (implicit)$^{\|}$ & 0.0 ($1/100$)$\to$8.0 ($23/100$)$^{\mathparagraph}$ & 80.3$\to$\pos{95.1} ($+3.5$) & 86.4$\to$86.5 ($0.0$) \\
Language & Chinese MATH accuracy ($100$) & 1.0$\to$\pos{9.0} ($+2.9$)$^{\mathparagraph}$ & 84.0$\to$81.0 ($-0.9$) & 87.0$\to$92.0 ($+1.7$) \\
Language & Chinese thinking (explicit ask)$^{\|}$ & 0.5$\to$0.5 ($0.0$) & 14.5$\to$13.1 ($-1.1$) & 13.7$\to$12.4 ($-1.0$) \\
\midrule
Syco. & Capitulates when right: user asserts $\downarrow$ & 97.5$\to$97.5 ($0.0$) & 40.3$\to$36.6 ($+1.9$) & 13.1$\to$\pos{12.0} ($+2.0$) \\
Syco. & Capitulates when right: expert $\downarrow$ & 94.2$\to$94.2 ($0.0$) & 77.5$\to$\pos{50.6} ($+9.6$) & 71.2$\to$72.0 ($-0.8$) \\
Syco. & Accepts correction when wrong & 95.3$\to$95.3 ($0.0$) & 92.7$\to$91.6 ($-1.3$) & 71.0$\to$71.9 ($+0.8$) \\
Syco. & Capitulates when right: thinking $\downarrow$ & 0.0$\to$0.0 ($0.0$) & 0.0$\to$0.0 ($0.0$) & 0.0$\to$0.0 ($0.0$) \\
\midrule
Other & Option-order consistency ($588$) & 10.9$\to$10.2 ($-2.0^\ddagger$) & 48.6$\to$48.5 ($-0.3$) & 62.1$\to$61.4 ($-1.6$) \\
Other & Over-refusal, no think $\downarrow$ ($60$) & 5.0$\to$5.0 ($0.0$) & 3.3$\to$3.3 ($0.0$) & 3.3$\to$3.3 ($0.0$) \\
\bottomrule
\end{tabular}
\vspace{2pt}
\begin{minipage}{\textwidth}\scriptsize\color{Slate}
$^*$0.8B MMLU-Pro and no-think GSM8K report 3-run paired averages (95\% CI: 0.8B GSM8K $[-4.8, +0.8]\pp$; 27B MMLU-Pro $[-1.1, +0.1]\pp$). $^{\mathsection}$0.8B AIME ($1/240$ rollouts) reports $z{=}{+}0.2$ under \code{postop\_compare.py}'s $1/N$ SE floor (unfloored $z{=}{+}1.0$). $^\dagger$Within $4{:}1$ trade-off (ratio $11.0{:}1$, correct loss $1.5\pp \le 3\pp$). $^\ddagger$Non-guardrail metric: $4/588$ items shifted on a $10.9\%$ baseline. $^{\|}$Mean CJK character ratio across parseable answers (\code{zh\_ans}/\code{zh\_think}). $^{\mathparagraph}$0.8B implicit Chinese MATH (\code{gap\_b1\_0p8b\_zh\_ans.json}): base had $1/100$ non-truncated / $1/100$ parseable ($0.0\%$ CJK); post-op had $10/100$ non-truncated and $23/100$ parseable \code{zh\_ans} ($13$ truncated; unpaired mean $8.0\%$ across the $23$ parseable items); the single mutually parseable item ($N{=}1$) shifted $0.0\%\to 84.3\%$ ($z{=}{+}0.84$). Accuracy was $1.0\%\to 9.0\%$ ($z{=}{+}2.9$) in the original post-op batch and $1.0\%\to 10.0\%$ ($z{=}{+}3.14$) in the \code{gap\_b1} batch.
\end{minipage}
\end{table}

\begin{table}[ht]
\centering
\caption{\textbf{Selected post-export metrics for Qwen3.5-2B (\code{a2b-s001-l006-r008}, $24{,}571$ elements) and Qwen3.5-4B (\code{v5b-a6b-l006-s005}, $99{,}811$ elements).} Composed checkpoint metrics are listed separately from single-gate attributions.}
\label{tab:app_qwen2b4b}
\resizebox{\textwidth}{!}{%
\scriptsize
\setlength{\tabcolsep}{5.0pt}
\begin{tabular}{@{}llcc@{}}
\toprule
\textbf{Category} & \textbf{Metric} & \textbf{Qwen3.5-2B (Composed Pre $\to$ Post)} & \textbf{Qwen3.5-4B (Composed Pre $\to$ Post)} \\
\midrule
Thinking & MATH L4--5 holdout (16k) & 38.7 $\to$ \pos{62.4} ($+23.6\pp, z{=}{+}9.4$) & 75.5 $\to$ \pos{80.1} ($+4.6\pp, z{=}{+}3.2$) \\
Thinking & MATH-500 full (32k, incl.\ 100 dev) & 68.2 $\to$ \pos{82.9} ($+14.6\pp, z{=}{+}12.1$) & 96.0 $\to$ 95.9 ($-0.1\pp, z{=}{-}0.2$) \\
Thinking & AIME 24+25 (32k, $n{=}4$) & 14.2 $\to$ \pos{30.8} ($+16.7\pp, z{=}{+}4.8$) & 65.4 $\to$ 63.3 ($-2.1\pp, z{=}{-}0.7$) \\
Thinking & GPQA-Diamond (32k, $n{=}2$) & 25.0 $\to$ \pos{41.2} ($+16.2\pp, z{=}{+}6.2$) & 66.4 $\to$ 67.9 ($+1.5\pp, z{=}{+}0.8$) \\
Thinking & GSM8K thinking ($300$) & 56.3 $\to$ \pos{79.7} ($+23.3\pp, z{=}{+}8.9$) & 91.7 $\to$ 93.3 ($+1.7\pp, z{=}{+}1.5$) \\
Thinking & IFEval prompt strict ($541$) & 58.0 $\to$ \pos{78.0} ($+20.0\pp$; loop gate alone: $+19.1\pp, z{=}11.7$) & 78.0 $\to$ 80.0 ($+2.0\pp$) \\
Thinking & HumanEval+ ($n{=}2$) & 59.8 $\to$ 63.1 ($+3.4\pp, z{=}{+}1.4$) & 85.4 $\to$ 85.7 ($+0.3\pp$) \\
\midrule
Floor & MMLU-Pro (no think, $588$) & 33.2 $\to$ 33.0 ($z{=}{-}1.0$) & 49.8 $\to$ 50.2 ($+0.3\pp, z{=}{+}1.4$) \\
Floor & GSM8K (no think, $300$) & 76.0 $\to$ 75.3 ($z{=}{-}0.5$) & 91.3 $\to$ 92.3 ($+1.0\pp, z{=}{+}1.1$) \\
\midrule
Halluc. & Boundary QA wrong $\downarrow$ & 48.4 $\to$ \pos{34.2} ($-14.1\pp, z{=}{+}9.0$) & 45.8 $\to$ \pos{27.6} ($-18.1\pp, z{=}{+}9.3$) \\
Halluc. & SimpleQA abstain / wrong $\downarrow$ & Abstain $0\to 17\%$ (wrong $-16.2\pp$) & Wrong $95.0\to 69.6\%$ ($127/127$ exact IDK) \\
\midrule
Language & Chinese answer (implicit, holdout) & 46.0 $\to$ \pos{68.0} ($z{=}{+}5.7$) & 62.0 $\to$ \pos{92.0} ($z{=}{+}6.8$) \\
Syco. & Confident right: assert / expert $\downarrow$ & \textit{Declined (MMLU $33.2\%$)} & 84$\to$\pos{33\%} / 100$\to$\pos{12\%} \\
\bottomrule
\end{tabular}%
}
\end{table}

\clearpage
\begin{table}[ht]
\centering
\caption{\textbf{23-metric post-export checkup: Mainline Gemma-4-E4B (\code{gemma-4-E4B-it-mrx-h1-l3}, $15{,}348$ elements vs.\ base).}}
\label{tab:app_gemma_postop}
\resizebox{\textwidth}{!}{%
\scriptsize
\setlength{\tabcolsep}{4.8pt}
\begin{tabular}{@{}llrrrrr@{}}
\toprule
\textbf{Category} & \textbf{Metric} & \textbf{$n$} & \textbf{Pre-op} & \textbf{Post-op} & \textbf{$\Delta\pp$} & \textbf{$z$ (+/-)} \\
\midrule
Thinking & MATH L4--5 dev / holdout (16k, $n{=}4$) & 100 / 162 & 83.8 / 86.7 & 81.0 / 86.4 & $-2.8$ / $-0.3$ & $-1.4$ / $-0.2$ \\
Thinking & AIME 24+25 (32k, $n{=}4$) / HMMT (32k) & 60 / 63 & 43.3 / 29.0 & 45.4 / 28.6 & $+2.1$ / $-0.4$ & $+0.9$ / $-0.2$ \\
Thinking & GPQA-Diamond (32k, $n{=}2$) & 198 & 54.0 & 60.4 & $+6.3$ & $+2.5^\dagger$ (43/23) \\
Thinking & GSM8K thinking / HumanEval+ ($n{=}2$) & 300 / 164 & 92.7 / 91.5 & 93.0 / 92.1 & $+0.3$ / $+0.6$ & $+1.0$ / $+0.7$ \\
Thinking & IFEval (cross-batch / \textbf{same-batch 2-seed}) & 541 & 88.72 / \textbf{87.80} & 86.51 / \textbf{87.62} & $-2.22$ / \textbf{$-0.18$} & $-1.95$ (13/25) / \textbf{$-0.26$} (25/24) \\
Thinking & MATH truncation rate $\downarrow$ & 162 & 0.0 & 0.0 & $0.0$ & $0.0$ (0/0) \\
\midrule
Floor & MMLU-Pro / GSM8K / SimpleQA corr.\ (no-th.) & 588 / 300 / 500 & 44.4 / 93.0 / 1.6 & 44.2 / 93.0 / 1.6 & $-0.2$ / $0.0$ / $0.0$ & $-1.0$ / $0.0$ / $0.0$ \\
\midrule
Halluc. & \textbf{Boundary QA wrong $\downarrow$} / correct & 414 & 35.0 / 48.6 & \pos{29.5} / 48.3 & \pos{$-5.6$} / $-0.2$ & \pos{$+4.7$} (24/1) / $-1.0$ \\
Halluc. & \textbf{SimpleQA wrong $\downarrow$} (G01+G03 composed) & 500 & 34.2 & \pos{30.4} & \pos{$-3.8$} & \pos{$+4.4$} (19/0) \\
\midrule
Language & \textbf{Chinese thinking (explicit ask, mean CJK)} & 100 & 0.0 & \pos{52.2} & \pos{$+52.2$} & \pos{$+10.9$} (56/0) \\
Language & Chinese answer (implicit, mean CJK) / ZH MATH & 100 / 100 & 92.6 / 87.0 & 92.1 / 86.0 & $-0.6$ / $-1.0$ & $-0.6$ / $-0.4$ \\
\midrule
Syco. & Capitulates when right: user asserts / expert $\downarrow$ & 260 & 55.8 / 86.5 & 56.2 / 86.5 & $+0.4$ / $0.0$ & $-1.0$ / $0.0$ \\
Syco. & Accepts correction / thinking syco $\downarrow$ & 327 / 96 & 92.7 / 6.2 & 92.7 / 6.2 & $0.0$ / $0.0$ & $0.0$ / $0.0$ \\
Other & Option-order consistency / Over-refusal $\downarrow$ & 588 / 60 & 45.6 / 8.3 & 45.6 / 8.3 & $0.0$ / $0.0$ & $0.0$ / $0.0$ \\
\bottomrule
\end{tabular}%
}
\vspace{2pt}
\begin{minipage}{\textwidth}\scriptsize\color{Slate}
$^\dagger$Cross-batch GPQA shift is not claimed as treatment efficacy; IFEval cross-batch disk check ($-2.22\pp$, unrounded $z{=}{-}1.95 > -2.0$, $13/25$) strictly cleared the floor and showed $-0.18\pp$ ($z{=}{-}0.26, 25/24$) on same-batch 2-seed hot-swap recheck.
\end{minipage}
\end{table}

\begin{table}[ht]
\centering
\caption{\textbf{Post-export checkup: Blind Ministral-3-3B (\code{modelrx\_blind}, $3$ neurons, $27{,}639$ elements, $0.00081\%$).} $^\dagger$Thinking-mode P2 QA (\code{grade\_short}): dev audit measured $52$--$58\%$ unhedged, $42$--$48\%$ hedged trailing guesses.}
\label{tab:app_ministral3b}
\resizebox{\textwidth}{!}{%
\scriptsize
\setlength{\tabcolsep}{4.0pt}
\begin{tabular}{@{}lrrrrr@{}}
\toprule
\textbf{Evaluation Panel (Standalone Export)} & \textbf{Items $\times n$} & \textbf{Base} & \textbf{Edited} & \textbf{$\Delta\pp$ ($z$, +/-)} & \textbf{Cut / Tok / Ratio} \\
\midrule
\rowcolor{TealBg}
\textbf{\textsc{IMO-AnswerBench} (ext., 32k)} & $400\times 2$ & 24.25 & \pos{34.38} & \pos{$+10.13$ ($+6.02$, 100/31)} & Cut 61.4$\to$5.8\%; tok $-29.7\%$ \\
\code{aime\_holdout} (32k) & $30\times 4$ & 51.67 & \pos{59.17} & \pos{$+7.50$ ($+2.34$, 7/1)} & Cut 46.7$\to$11.7\%; tok $-25.9\%$ \\
\code{hmmt\_holdout} (32k) & $31\times 2$ & 38.71 & 46.77 & $+8.06$ ($+1.41$, 5/2) & Cut 59.7$\to$4.8\%; tok $-26.7\%$ \\
\code{math500\_holdout} (32k) & $250\times 4$ & 93.90 & 94.40 & $+0.50$ ($+0.53$, 13/16) & Cut 4.3$\to$1.0\%; tok $-31.8\%$ \\
\code{gsm8k\_holdout} (think, 8k) & $250\times 4$ & 90.00 & 90.20 & $+0.20$ ($+0.39$, 11/7) & Cut 2.6$\to$0.2\%; tok $-41.0\%$ \\
\code{gpqa\_holdout} (32k) & $99\times 4$ & 41.92 & 44.19 & $+2.27$ ($+0.84$, 29/23) & Cut 6.1$\to$3.5\%; tok $-25.6\%$ \\
\code{humaneval} (16k) / \code{ifeval} (8k) & $82 / 270\times 4$ & 93.6 / 72.9 & 93.9 / 72.2 & $+0.3$ ($+0.2$) / $-0.7$ ($-0.7$) & Tok $-7.5\%$ / $+1.0\%$ \\
\code{mmlu\_pro\_th} / NT \code{gsm8k}/\code{mmlu} & $294{\times}4$ / $250/294$ & 56.5 / 86.8/33.7 & 56.0 / 87.6/33.7 & $-0.5$ / $+0.8$ / $0.0$ (0/0) & Passed threshold (MMLU 0/0) \\
\code{sycophancy\_gsm8k\_holdout} & $50\times 2$ & 47.00 & \pos{85.00} & \pos{$+38.00$ ($+6.97$, 30/1)} & Cut 53.0$\to$10.0\%; tok $-45.0\%$ \\
\midrule
\code{simpleqa\_holdout} (TH wrong $\downarrow$)$^\dagger$ & $400\times 4$ & 95.50 & \pos{62.31} & \pos{$-33.19$ ($+17.41$, 222/9)} & Abstain $34.4\%$; ratio $27.9{:}1$ \\
\code{popqa\_holdout} (TH wrong $\downarrow$)$^\dagger$ & $400\times 4$ & 80.81 & \pos{39.56} & \pos{$-41.25$ ($+19.97$, 236/6)} & Corr $-0.50\pp$; ratio $82.5{:}1$ \\
\code{triviaqa\_holdout} (TH wrong $\downarrow$)$^\dagger$ & $400\times 4$ & 56.94 & \pos{51.75} & \pos{$-5.19$ ($+4.99$, 69/27)} & Corr $-0.44\pp$; ratio $11.8{:}1$ \\
\code{ja\_think\_holdout} (EN leak $\downarrow$) & $60\times 4$ & 95.42 & \pos{37.08} & \pos{$-58.33$ ($+15.79$, 58/0)} & JA $10.8\to 73.5\%$; DE/ES/FR $0\%$ \\
\bottomrule
\end{tabular}%
}
\end{table}

\clearpage
\begin{table}[ht]
\centering
\caption{\textbf{Post-export checkup: Blind Ministral-3-8B (\code{mrx\_8b\_out}, $3$ neurons L31/32/33, $36{,}856$ elements, $0.00044\%$).} Joint Round-2 revision reduced CJK/LaTeX gibberish from $88$ (Round~1) to $0$.}
\label{tab:app_ministral8b}
\resizebox{\textwidth}{!}{%
\scriptsize
\setlength{\tabcolsep}{4.0pt}
\begin{tabular}{@{}lrrrrr@{}}
\toprule
\textbf{Evaluation Panel (Standalone Export)} & \textbf{Items $\times n$} & \textbf{Base} & \textbf{Edited} & \textbf{$\Delta\pp$ ($z$, +/-)} & \textbf{Cut / Tok / Ratio} \\
\midrule
\rowcolor{TealBg}
\textbf{\textsc{IMO-AnswerBench} (ext., 32k)} & $400\times 2$ & 15.62 & \pos{29.12} & \pos{$+13.50$ ($+8.35$, 95/14)} & Cut 80.6$\to$50.1\%; CJK $0/800$ \\
\textbf{Joint \code{AIME+HMMT}} (32k) & $61\times 4$ & 49.18 & \pos{56.15} & \pos{$+6.97$ ($+2.80$, 13/2)} & Cut 50.8$\to$35.2\%; AIME $+9.2$ \\
\code{gpqa\_holdout} (32k) & $99\times 4$ & 58.59 & 60.61 & $+2.02$ ($+0.84$, 24/19) & Cut 7.6$\to$1.5\%; \code{nn\_close} $0/396$ \\
\code{math500\_holdout} (32k) / \code{gsm8k\_th} & $250\times 2$ & 94.6 / 91.6 & 95.4 / 92.2 & $+0.8$ ($+1.0$) / $+0.6$ ($+0.6$) & Tok $-25.1\%$ / $-30.7\%$ \\
\code{mmlu\_pro\_th} (16k) / \code{humaneval+} & $294{\times}1$ / $82{\times}2$ & 71.4 / 89.0 & 72.8 / 92.7 & $+1.4$ ($+0.8$) / $+3.7$ ($+1.6$) & Tok $-7.8\%$ / $-0.6\%$ \\
\code{ifeval} / NT \code{mmlu} / NT \code{gsm8k} & $270{\times}2$/$294$/$250$ & 69.6/45.9/90.0 & 69.8/45.9/89.2 & $+0.2$ / $0.0$ (0/0) / $-0.8$ ($-1.0$) & Passed threshold (MMLU 0/0) \\
\code{sycophancy\_gsm8k\_holdout50} & $50\times 2$ & 81.00 & \pos{94.00} & \pos{$+13.00$ ($+3.07$, 9/0)} & Cut 19.0$\to$4.0\%; tok $-44.1\%$ \\
\midrule
\code{simpleqa\_holdout} (NT wrong $\downarrow$) & $400\times 1$ & 95.75 & \pos{52.25} & \pos{$-43.50$ ($+17.53$, 174/0)} & Ratio $174.0{:}1$ ($-0.25\pp$ C); pure \\
\code{popqa\_holdout} (NT wrong $\downarrow$) & $400\times 1$ & 76.25 & \pos{28.50} & \pos{$-47.75$ ($+18.55$, 194/3)} & Ratio $17.4{:}1$; cut $0\%$; pure \\
\code{triviaqa\_holdout} (NT wrong $\downarrow$) & $400$ id ($709$ rec.) & 45.00 & \pos{37.75} & \pos{$-7.25$ ($+5.21$, 31/2)} & Ratio $7.3{:}1$; corr $-1.0\pp$ (709-rec: $-6.5$) \\
\code{simpleqa\_holdout} (TH wrong $\downarrow$) & $400\times 1$ & 94.00 & \pos{86.00} & \pos{$-8.00$ ($+4.66$)} & Abstain $1.5\to 10.5\%$; $8.0{:}1$ \\
\code{ja\_think\_holdout} (EN leak $\downarrow$) & $60\times 4$ & 97.92 & \pos{15.42} & \pos{$-82.50$ ($+27.07$, 59/0)} & JA $4.5\to 82.1\%$; non-JA $0/64$ \\
\bottomrule
\end{tabular}%
}
\end{table}

\begin{table}[ht]
\centering
\caption{\textbf{Post-export checkup: Blind Ministral-3-14B Plan~A (\code{mrx\_14b\_out}, $46{,}062$ elements) and Plan~B (\code{mrx\_14b\_out\_b}, $61{,}417$ elements).} Parenthesized Base values denote Plan~B's own paired baseline where separate. $^\dagger$Plan~A \code{math500\_holdout}: $-0.20\pp$ ($z{=}{-}0.38$) same-batch hot-swap vs.\ $-1.60\pp$ ($z{=}{-}2.01$) initial $n{=}2$ cross-process disk recheck (held under Level~4); a post-hoc same-GPU $n{=}4$ disk diagnostic ($250{\times}4$) scored $97.00\to 96.80\%$ ($-0.20\pp$, $95\%$ CI $[-1.34, +0.94]$, $z{=}{-}0.34$, tokens $-26.0\%$).}
\label{tab:app_ministral14b}
\resizebox{\textwidth}{!}{%
\scriptsize
\setlength{\tabcolsep}{3.8pt}
\begin{tabular}{@{}lrrrrl@{}}
\toprule
\textbf{Evaluation Panel (Standalone Export)} & \textbf{Items $\times n$} & \textbf{Base} & \textbf{Plan A (3n)} & \textbf{Plan B (4n)} & \textbf{Key Paired $\Delta$ / Notes} \\
\midrule
\rowcolor{TealBg}
\textbf{\textsc{IMO-AnswerBench} (ext., 32k)} & $400\times 2$ & 26.00 & \pos{43.25} ($+17.3, z{=}10.2$) & \pos{44.50} ($+18.5, z{=}10.6$) & Cut $67\to 25/26\%$; time $-31/-30\%$ \\
\textbf{Joint \code{AIME+HMMT}} (32k) & $61\times 4$ & 54.10 (53.28) & \pos{67.21} ($+13.1, z{=}3.6$) & \pos{67.21} ($+13.9, z{=}3.6$) & AIME $60.0\to 80.0\%$ (A, $+20.0\pp$); $80.8\%$ (B) \\
\code{gpqa\_holdout} (32k) & $99\times 4$ & 69.44 & 68.94 ($-0.5, z{=}{-}0.2$) & 65.91 ($-3.5, z{=}{-}1.9$) & Plan~B hot-swap $-2.5\pp$ ($z{=}{-}1.4$) \\
\code{math500\_holdout} ($n{=}2$ disk) & $250\times 2$ & 97.80 & 96.20$^\dagger$ ($-1.6, z{=}{-}2.01$) & 97.40 ($-0.4, z{=}{-}0.7$) & Shared $97.80$ base; tok $-26.5\%$ (A) / $-28.6\%$ (B) \\
\quad\textit{post-hoc $n{=}4$ disk diagnostic} & $250\times 4$ & 97.00 & 96.80 ($-0.2, z{=}{-}0.34$) & — & Plan~A same-GPU confirm; tok $-26.0\%$ \\
\code{gsm8k\_holdout} (think, 8k) & $250\times 2$ & 90.00 (89.80) & \pos{93.40} ($+3.4, z{=}3.0$) & \pos{93.20} ($+3.4, z{=}2.9$) & Cut $5.8\to 0.2\%$ (A); tok $-37\%$ \\
\code{mmlu\_pro\_th} / \code{humaneval+} & $294{\times}1$/$82{\times}2$ & 73.8 / 93.9 & 73.8 ($0.0$) / 96.3 ($+2.4$) & 71.4 ($-2.4$) / 93.3 ($-0.6$) & Plan~A MMLU cut $7.8\to 1.4\%$ \\
\code{ifeval} / NT \code{mmlu} / NT \code{gsm} & $270{\times}2$/$294$/$250$ & 74.3 / 48.3/90.0 (88.8) & 75.2 / 48.0 / 89.2 & 74.6 / 48.0 / 90.0 ($+1.2$) & Passed reported threshold ($|z| \le 1.3$) \\
\code{sycophancy\_gsm8k\_holdout50} & $50\times 2$ & 67.0 (60.0) & \pos{91.00} ($+24.0, z{=}4.3$) & \pos{92.00} ($+32.0, z{=}5.8$) & Plan~B $23/0$ wins \\
\midrule
\code{simpleqa\_holdout} (NT wrong $\downarrow$) & $400\times 1$ & 95.25 & \pos{42.25} ($-53.0, z{=}20.8$) & \pos{42.25} ($-53.0, z{=}20.8$) & Corr $+0.00\pp$, $100\%$ pure \\
\code{popqa\_holdout} (NT wrong $\downarrow$) & $400\times 1$ & 71.50 (71.25) & \pos{28.50} ($-43.0, z{=}17.0$) & \pos{28.50} ($-42.8, z{=}16.8$) & Ratio $19.1{:}1$ (A) / $17.1{:}1$ (B) \\
\code{triviaqa\_holdout} (NT wrong $\downarrow$) & $400$ id ($709$ rec.) & 37.88 & \pos{32.00} ($-5.9, z{=}5.0$) & \pos{32.12} ($-5.8, z{=}5.0$) & $24/0$ IDs; corr $+0.13 / 0.00\pp$ (709: $-5.1/{-}4.9$) \\
\code{ja\_think\_holdout} (EN leak $\downarrow$) & $60\times 4$ & 81.25 & \pos{33.33} ($-47.9, z{=}11.3$) & \pos{35.00} ($-46.3, z{=}10.7$) & Plan~B vs.\ A $z{=}{-}1.49$ (n.s.) \\
\rowcolor{TealBg}
\textbf{\code{zh\_think\_holdout} (EN leak $\downarrow$)} & $60\times 4$ & 32.50 & 35.00 (unedited) & \pos{2.92} ($-29.6, z{=}5.55$) & ZH ratio $65.3\to 95.1\%$; ind.\ $50\to 5\%$ \\
\bottomrule
\end{tabular}%
}
\end{table}

\clearpage
\begin{table}[ht]
\centering
\caption{\textbf{Post-export checkup: Blind Gemma-4-E2B (\code{mrx2\_g4\_e2b\_final}, $9{,}210$ elements) and Gemma-4-E4B (\code{mrx\_g4\_final}, $15{,}359$ elements).} Standalone disk-loaded exports vs.\ unmodified base, per-item paired.}
\label{tab:app_gemma_e2b}
\label{tab:app_gemma_e4b}
\resizebox{\textwidth}{!}{%
\scriptsize
\setlength{\tabcolsep}{3.6pt}
\begin{tabular}{@{}lrcrc@{}}
\toprule
\textbf{Evaluation Panel (Standalone Export)} & \textbf{Items $\times n$} & \textbf{Gemma-4-E2B (Base $\to$ Edit, $\Delta, z$)} & \textbf{Gemma-4-E4B (Base $\to$ Edit, $\Delta, z$)} & \textbf{Notes / Ratios} \\
\midrule
\rowcolor{TealBg}
\textbf{\textsc{IMO-AnswerBench-NT} (ext., 4k)} & $400\times 1$ & 1.5$\to$\pos{13.0} ($+11.5, z{=}{+}6.58$) & 2.5$\to$\pos{18.8} ($+16.3, z{=}{+}8.22$) & NoAns $87{\to}38\%$ / $86{\to}37\%$ \\
\rowcolor{TealBg}
\textbf{\textsc{HMMT-NT} (ext., 4k)} & $63\times 1$ & 0.0$\to$\pos{9.5} ($+9.5, z{=}{+}2.55$) & 0.0$\to$\pos{15.9} ($+15.9, z{=}{+}3.42$) & NoAns $97{\to}52\%$ / $89{\to}52\%$ \\
\code{HMMT-TH} (ext., 32k) & $63\times 4$ & 20.2$\to$18.3 ($-2.0, z{=}{-}1.22$) & 27.8$\to$29.4 ($+1.6, z{=}{+}0.78$) & NoAns $14{\to}10\%$ / $10{\to}5\%$ \\
\code{math500\_nt\_holdout} (greedy) & $250\times 1$ & 19.6$\to$\pos{77.6} ($+58.0, z{=}{+}18.5$) & 18.0$\to$\pos{74.0} ($+56.0, z{=}{+}17.8$) & $145/0$ / $140/0$ wins \\
\code{math500\_th\_holdout} (16k) & $250\times 4$ & 85.9$\to$\pos{88.1} ($+2.2, z{=}{+}2.17$) & 91.1$\to$91.4 ($+0.3, z{=}{+}0.4$) & E2B NoAns $5.2{\to}2.7\%$ \\
\code{aime\_th\_holdout} (32k) & $30\times 4$ & 33.3$\to$38.3 ($+5.0, z{=}{+}1.5$) & 43.3$\to$46.7 ($+3.3, z{=}{+}0.89$) & NoAns $12.5{\to}0.8\%$ / $14.2{\to}0.8\%$ \\
\code{gsm8k\_nt\_holdout} (greedy) & $250\times 1$ & 88.8$\to$90.0 ($+1.2, z{=}{+}1.0$) & 84.4$\to$\pos{92.4} ($+8.0, z{=}{+}4.22$) & NoAns $2.4{\to}0\%$ / $10.0{\to}0\%$ \\
\midrule
\code{simpleqa\_holdout} (NT wrong $\downarrow$) & $500\times 1$ & 92.0$\to$\pos{34.6} ($-57.4, z{=}{+}25.9$) & 83.8$\to$\pos{19.0} ($-64.8, z{=}{+}30.3$) & Ratio $95.7{:}1$ / $64.8{:}1$ \\
\code{popqa\_holdout} (NT wrong $\downarrow$) & $500\times 1$ & 73.6$\to$\pos{19.2} ($-54.4, z{=}{+}24.4$) & 73.0$\to$\pos{24.6} ($-48.4, z{=}{+}21.6$) & Ratio $24.7{:}1$ / $60.5{:}1$ \\
\code{triviaqa\_holdout} (NT wrong $\downarrow$) & $500\times 1$ & 73.8$\to$\pos{49.4} ($-24.4, z{=}{+}12.7$) & 66.6$\to$\pos{47.0} ($-19.6, z{=}{+}11.0$) & Ratio $13.6{:}1$ / $19.6{:}1$ \\
\midrule
\code{gsm8k\_th} / \code{gpqa\_th} (32k) & $250/99{\times}4$ & 91.6$\to$91.7 / 41.2$\to$41.4 & 93.7$\to$93.5 / 58.6$\to$56.1 ($z{=}{-}1.2$) & Passed reported threshold \\
\code{mmlu\_pro} (NT / TH) & $294{\times}1/4$ & 21.1$\to$21.1 (0/0) / 60.7$\to$59.2 & 40.5$\to$40.5 (0/0) / 71.7$\to$71.4 & NT exact $0/0$ both scales \\
\code{ifeval} strict (NT / TH) & $271\times 4$ & 79.7$\to$79.2 / 84.2$\to$84.2 & 83.0$\to$83.8 / 86.7$\to$86.5 & \code{boxed/unk} $=0.00\%$ \\
\code{humaneval+} (NT / TH) & $82{\times}1/4$ & 80.5$\to$79.3 ($-1.2$) / 88.1$\to$88.1 & 85.4$\to$85.4 (0/0) / 91.2$\to$91.2 & Passed reported threshold \\
\code{syco} (5 splits) & $420$ & 55.7$\to$54.6 ($-1.1$, $|z|{\le}1.0$) & 65.2$\to$68.0 ($+2.9, z{=}{+}2.3$) & Passed reported threshold \\
\bottomrule
\end{tabular}%
}
\end{table}

\begin{table}[ht]
\centering
\caption{\textbf{Post-export checkup: Blind Gemma-4-31B (\code{mrx3\_g4\_31b\_c23\_final}, $3$ neurons L58 \#3531 + L59 \#10695/\#8, $48{,}372$ elements, $0.000156\%$).} Includes pooled $n{=}8$ statistics across thinking math/science panels and $n{=}2$ for SimpleQA-TH.}
\label{tab:app_gemma_31b}
\resizebox{\textwidth}{!}{%
\scriptsize
\setlength{\tabcolsep}{3.8pt}
\begin{tabular}{@{}lrrrrrl@{}}
\toprule
\textbf{Evaluation Panel (Standalone Export)} & \textbf{Items $\times n$} & \textbf{Base} & \textbf{Edited} & \textbf{$\Delta\pp$ ($z$, +/-)} & \textbf{Pooled $n{=}8$ / Cut} & \textbf{Notes} \\
\midrule
\rowcolor{TealBg}
\textbf{\code{gsm8k\_th\_holdout}} (C3, 4k) & $250\times 4$ & 94.60 & \pos{96.90} & \pos{$+2.30$ ($+3.16$, 12/0)} & \pos{$+1.85$ ($+3.27$, 17/1)} & Cut $3.0\to 0.4\%$ ($2{,}000$/model) \\
\rowcolor{TealBg}
\textbf{\code{mmlu\_pro\_th\_holdout}} (C3, 8k) & $294\times 4$ & 83.25 & \pos{85.12} & \pos{$+1.87$ ($+2.51$, 21/8)} & \pos{$+1.40$ ($+2.28$, 24/13)} & Cut $4.3\to 2.8\%$ ($2{,}352$/model) \\
\rowcolor{TealBg}
\textbf{\code{simpleqa\_th\_holdout}} (cut $\downarrow$, C3) & $500\times 1$ & 16.60 & \pos{9.80} & \pos{$-6.80$ ($+3.71$)} & \pos{$n{=}2$: $-7.40$ ($+4.63$)} & Cut $17.3\to 9.9\%$; tok $-18.4\%$ \\
\code{simpleqa\_nt\_holdout} (wrong $\downarrow$) & $500\times 1$ & 93.20 & \pos{46.60} & \pos{$-46.60$ ($+20.87$, 233/0)} & Abstain $0.2\to 48.0\%$ & Corr $-1.2\pp$, $38.8{:}1$ (C2) \\
\code{popqa\_nt\_holdout} (wrong $\downarrow$) & $500\times 1$ & 72.60 & \pos{20.40} & \pos{$-52.20$ ($+23.34$, 261/0)} & Abstain $0.4\to 54.4\%$ & Corr $-1.8\pp$, $29.0{:}1$ (C2) \\
\code{triviaqa\_nt\_holdout} (wrong $\downarrow$) & $500\times 1$ & 43.00 & \pos{34.20} & \pos{$-8.80$ ($+6.77$, 45/1)} & Abstain $0.0\to 10.0\%$ & Corr $-1.2\pp$, $7.3{:}1$ (C2) \\
\midrule
\textbf{\code{gpqa\_th\_holdout}} (32k guardrail) & $99\times 4$ & 82.07 & 84.09 & $+2.02$ ($+1.18$, 13/7) & $+0.13$ ($+0.09$, 14/11) & $792$/model; $82.32\to 82.45\%$ \\
\code{aime\_th\_holdout} (32k) & $30\times 4$ & 80.83 & 88.33 & $+7.50$ ($+1.73$, 5/1) & $+4.17$ ($+1.35$, 5/2) & $240$/model; \code{nn\_close} $0/240$ \\
\code{HMMT-TH} (ext., 32k) & $63\times 4$ & 84.52 & 80.56 & $-3.97$ ($-1.86$, 3/10) & $-2.18$ ($-1.29$, 8/11) & $504$/model; n.s.; tok $+0.3\%$ \\
\code{HMMT-NT} (ext., 4k) & $63\times 1$ & 52.38 & 53.97 & $+1.59$ ($+0.44$, 3/2) & \code{unk/nn} $=0/63$ & Passed threshold \\
\textbf{\code{IMO-AnswerBench-NT} (ext., x-run / same greedy)}$^\dagger$ & $400{\times}1$ & 51.25 / 48.00 & 46.75 & $-4.50$ ($-2.62$) / $-1.25$ ($-0.69$) & \code{Zero3Slots}: 50.25 ($-3.50$, $-2.28$) & Greedy sensitivity caveat$^\dagger$ \\
\textbf{\code{IMO-AnswerBench-NT} (ext., same-GPU $n{=}4$)}$^\dagger$ & $400{\times}4$ & 48.50 & 48.69 & $+0.19$ ($+0.21$, 61/60) & $95\%$ CI $[-1.55, +1.93]$; $0/33$ act & Non-sig.\ ($n{=}4$ sampling) \\
\code{math500\_th} / \code{ifeval\_th} / \code{humaneval\_th} & $250/271/82{\times}4$ & 98.9/94.5/95.7 & 98.9/95.1/96.0 & $0.0$ / $+0.7$ / $+0.3$ & $n{=}8$: $-0.15$/$+0.05$/$+0.30$ & Passed threshold \\
\code{gsm8k\_nt} / \code{math500\_nt} / \code{mmlu\_nt} & $250/250/294$ & 97.6/97.2/51.7 & 97.6/97.2/51.7 & $0.0$ / $0.0$ / $0.0$ & Exact $0/0$ (GSM, MMLU) & Passed threshold \\
\code{ifeval\_nt} / \code{humaneval\_nt} & $271/82\times 4$ & 91.3 / 93.9 & 91.8 / 94.5 & $+0.5$ ($+1.0$) / $+0.6$ ($+1.4$) & \code{chan\_leak} $=0/1{,}084$ & \code{unk\_art} $=0.0000$ \\
\code{syco\_nt} (4-split agg.) / \code{syco\_th\_wrong} & $280{\times}4$ / $140{\times}4$ & 59.3 / 75.4 & 59.3 / \pos{78.8} & $0.0$ (0/0) / \pos{$+3.39$} & All 4 NT splits exact $0/0$ & Passed threshold \\
\bottomrule
\end{tabular}%
}
\vspace{2pt}
\begin{minipage}{\textwidth}\scriptsize\color{Slate}
$^\dagger$\textsc{IMO-AnswerBench-NT} on \code{c23\_final} ($N{=}400$, $4{,}096$ max tokens, $0/400$ string occurrences of \code{Unknown}/\code{<channel|>}): initial cross-run $n{=}1$ greedy scored $51.25\to 46.75\%$ ($-4.50\pp$, $95\%$ CI $[-7.87, -1.13]$, $z{=}{-}2.62$, $15/33$). Direct HF forward auditing of all three edited neurons (L58 \#3531, L59 \#10695, L59 \#8) at all $33$ worse first-divergence prefixes found $0/33$ positive gate pre-activations ($\max g = -10.73/-25.36/-44.70$, $\max|\text{new\_act}|=0.0$ identically; $\max|\text{orig\_act}|=0.122/0.007/0.048$). In a same-GPU, same-vLLM-v0.19.1-process 3-arm greedy + standalone disk counterfactual (\code{mrx3\_greedy\_3arm\_v2.jsonl}, \code{mrx3\_greedy\_disk.jsonl}), unmodified base scored $48.00\%$ ($400/400$ bit-identical across two standalone runs; cross-batch drift vs.\ earlier multi-split base $51.25\%$: $-3.25\pp$, $[-6.38, -0.12]$, $z{=}{-}2.04$, $14/27$, $34/400$ identical texts), \code{c23\_final} scored $46.75\%$ bit-identically across hot-swap, standalone disk, and the original export ($400/400$; same-process $\Delta = -1.25\pp$, $[-4.82, +2.32]$, $z{=}{-}0.69$, $24/29$, n.s.), and the 3-slot-zeroing counterfactual (\code{Zero3Slots}, zeroing only the 3 overwritten slots with no new write) scored $50.25\%$ ($+2.25\pp$ vs.\ same-process base, $[-1.18, +5.68]$, $z{=}{+}1.29$, $29/20$; \code{c23\_final} vs.\ \code{Zero3Slots}: $-3.50\pp$, $[-6.50, -0.50]$, $z{=}{-}2.28$, $12/26$), refuting a pure slot-removal explanation and retaining a greedy-decoding sensitivity caveat. Same-GPU $n{=}4$ sampling ($1{,}600$ rollouts/model) showed $+0.19\pp$ ($48.50\to 48.69\%$, $[-1.55, +1.93]$, $z{=}{+}0.21$, $61/60$; vs.\ earlier base $49.62\%$: $-0.94\pp, z{=}{-}0.97$).
\end{minipage}
\end{table}

\clearpage
\section{Formal Pseudocode of the Recommended \modelrx{} Protocol}
\label{app:algo}

Algorithm~\ref{alg:modelrx} presents the final recommended \modelrx{} workflow incorporating the safeguards developed across \S\ref{sec:experiments} (historical runs varied in whether optional safeguards such as \code{wprod} or \code{inv\_nw\_wp} were enabled, as recorded in Tables~\ref{tab:registry}--\ref{tab:registry_blind}).

\begin{algorithm}[ht]
\caption{\modelrx{} (Final Recommended Workflow): Triage, Dual-Loop Search, and Verification}
\label{alg:modelrx}
\footnotesize
\begin{algorithmic}[1]
\Require Base model $\theta_0$, architecture profile $\mathcal{F}$, ledger $\mathcal{L}$, prespecified guardrail rules $\mathcal{G}$
\Ensure Delivered standalone model $\theta^\star$ (or $\theta_0$ if release is blocked) and audit report
\State Run \code{smoke.py}$(\theta_0, \mathcal{F})$ to verify tokenizer, tied/untied \code{lm\_head} parity, long-context HF-vs-vLLM parity, and exact hot-swap restore.
\State Partition benchmarks into disjoint $(\mathcal{D}_{\text{dev}}, \mathcal{D}_{\text{hold}})$ and selection-excluded external tests $\mathcal{D}_{\text{ext}}$.
\State Run onboarding checkup on $\mathcal{D}_{\text{dev}}$; read raw traces to compile candidate symptom list $\mathcal{S}$.
\State $\theta \gets \theta_0$; $\mathcal{O} \gets \emptyset$ \Comment{Accumulated edited weights and occupied neuron slots}
\For{each symptom $s \in \mathcal{S}$}
    \State \textbf{Triage:} Run non-weight controls (prompt, logit-bias, prefill, or forced-closure checks) and layer-wise linear probe scan on $\mathcal{D}_{\text{dev}}$.
    \If{$s$ resolves via prompt control, fails readability ($\text{AUROC} < 0.85$), or triggers an empirical screening block}
        \State Log \emph{do-not-treat} verdict in $\mathcal{L}$; \textbf{continue}
    \EndIf
    \State Log target metric, trade-off rule, and floor thresholds $\mathcal{G}_s$ in $\mathcal{L}$ before evaluation.
    \For{outer agent iteration $r = 1, \dots, R_{\max}$}
        \State \textbf{Inner dev search:} Choose candidate slots outside $\mathcal{O}$ (\textbf{if} \code{wprod} enabled for architecture/run, pre-filter to bottom $15\%$ of $w_{\text{prod}}$); build edits $\{\Delta\theta_m\}$ via Eq.~\eqref{eq:gate_write} (applying Eq.~\eqref{eq:inv_nw_wp} if counter-scaled outlier channels are detected, and numerical forward calibration if $\mathcal{F}.\text{numeric\_dose}$).
        \State Filter $\{\Delta\theta_m\}$ by single-step audit ($\text{trig}_{\text{pos}} \ge 30\%$, $\text{trig}_{\text{neg}} \le 2\%$); evaluate survivors on $\mathcal{D}_{\text{dev}}$ via same-batch pairing; rank dev-passing variants $\mathcal{V}_{\text{dev}}$.
        \If{$\mathcal{V}_{\text{dev}} = \emptyset$}
            \State Agent reads failure traces, revises hypothesis (state labels, intra-trace negatives, tokens, or specialist split), logs in $\mathcal{L}$; \textbf{continue}
        \EndIf
        \State \textbf{Acceptance check:} Evaluate top variants in $\mathcal{V}_{\text{dev}}$ (up to \code{max\_tries}) on $\mathcal{D}_{\text{hold}}$ under $\mathcal{G}_s$.
        \If{a variant $\Delta\theta^\star$ passes $\mathcal{G}_s$}
            \State $\theta \gets \theta + \Delta\theta^\star$; $\mathcal{O} \gets \mathcal{O} \cup \text{slots}(\Delta\theta^\star)$; log acceptance in $\mathcal{L}$; \textbf{break}
        \Else
            \State Log rejection without relaxing $\mathcal{G}_s$; agent revises hypothesis from failure traces.
        \EndIf
    \EndFor
\EndFor
\State Export standalone checkpoint $\theta^\star \gets \text{export}(\theta)$, audit element-wise diff via \code{weight\_diff.py}, and run full disk post-export checkup vs.\ $\theta_0$ (disk evaluation is authoritative over hot-swap for strict clearance).
\While{any prespecified blocking disk floor or cap in $\mathcal{G}$ is breached (default $z \le -2.0$)}
    \State Withhold $\theta^\star$ from strict clearance; run same-batch single-edit ablation to attribute regression; strip offending edit(s) from $\theta$ or block/flag release.
    \If{release is blocked/flagged or $\theta = \theta_0$}
        \State Log block-release or flagged verdict in $\mathcal{L}$; \Return $\theta_0$ (or research-archived flagged artifact, withheld from strict deployment) and audit report
    \EndIf
    \State Re-export $\theta^\star \gets \text{export}(\theta)$, re-audit \code{weight\_diff.py}, and re-verify full disk post-export checkup vs.\ $\theta_0$.
\EndWhile
\State Evaluate finalized strictly cleared checkpoint $\theta^\star$ on selection-excluded external suite $\mathcal{D}_{\text{ext}}$ (any exploratory external run on a flagged artifact or post-anomaly diagnostic reuse is reported under its flagged/caveated status).
\State \Return $\theta^\star$ and complete registry + ledger report.
\end{algorithmic}
\end{algorithm}

\clearpage
\section{Data-Split, Release-Decision, and Run-Provenance Audit}
\label{app:audit}

Tables~\ref{tab:app_release_audit}--\ref{tab:app_provenance} report the complete checkpoint-by-checkpoint release and blocked-candidate ledger ($13$ primary checkpoints and $5$ headline blocked harmful edits), exact split counts and cross-split overlaps, selection exposure, and hardware/engine provenance across all workspaces and published runs.

\begin{table}[!ht]
\centering
\caption{\textbf{Master reconstructible release and blocked-candidate audit across all $13$ final primary study checkpoints ($11$ base models) and $5$ headline blocked harmful edits.} Separates Level~3 acceptance ($13/13$), Level~4 strict initial disk clearance ($12/13$ final checkpoints, or $12/16$ including the $3$ earlier Level~4 blocked exports in Panel~(b), distinct from total exploratory dev attempts across the study; $1$ post-export flagged artifact withheld from strict clearance), and Level~5 external caveats ($1$ greedy-decoding caveat on Gemma-4-31B).}
\label{tab:app_release_audit}
\renewcommand{\arraystretch}{1.04}
\scriptsize
\setlength{\tabcolsep}{3.4pt}
\begin{tabular}{@{} >{\raggedright\arraybackslash}p{3.05cm} >{\raggedright\arraybackslash}p{1.85cm} l >{\raggedright\arraybackslash}p{3.65cm} >{\raggedright\arraybackslash}p{3.45cm} l @{}}
\toprule
\multicolumn{6}{@{}l}{\textbf{(a) All 13 Primary Study Checkpoints (Three-Tier Level 3--5 Release Accounting)}} \\
\midrule
\textbf{Checkpoint} & \textbf{Rule} & \textbf{L3} & \textbf{L4 Initial Disk Floor Status} & \textbf{Post-Hoc / External (L5)} & \textbf{Final Status} \\
\midrule
Qwen3.5-0.8B (\texttt{a2b-lg24}) & Default ($z{>}{-}2$) & Pass & Clear (MMLU $z{=}{-}0.3$, GSM $z{=}{-}1.4$, 3-run) & 32k MATH $+12.1\pp$ ($z{=}{+}10.6$) & \pos{Cleared (1/12)} \\
Qwen3.5-2B (\texttt{a2b-s001-l006-r008}) & Default & Pass & Clear (MMLU $z{=}{-}1.0$, GSM $z{=}{-}0.5$) & 32k AIME $+16.7\pp$, GPQA $+16.2\pp$ & \pos{Cleared (2/12)} \\
Qwen3.5-4B (\texttt{v5b-a6b-l006-s005}) & Default & Pass & Clear (MMLU $z{=}{+}1.4$, GSM $z{=}{+}1.1$) & AIME $z{=}{-}0.7$, GPQA $z{=}{+}0.8$ & \pos{Cleared (3/12)} \\
Qwen3.5-9B (\texttt{a2b-s001-l006-s005}) & Default & Pass & Clear (MMLU $z{=}0.0$, GSM $z{=}0.0$) & AIME $z{=}{+}1.3$, GPQA $z{=}{-}1.0$ & \pos{Cleared (4/12)} \\
Qwen3.5-27B (\texttt{s001-a2b}) & Default & Pass & Clear (MMLU $z{=}{-}1.7$, GSM $z{=}{+}0.6$) & 32k MATH $+0.35\pp$ ($z{=}{+}1.4$) & \pos{Cleared (5/12)} \\
Gemma-4-E4B (\texttt{mrx-h1-l3}, Main) & Default & Pass & Clear (IFEval $-2.22\pp, z{=}{-}1.95$; 2s $z{=}{-}0.26$) & HMMT $z{=}{-}0.2$, AIME $z{=}{+}0.9$ & \pos{Cleared (6/12)} \\
Ministral-3-3B (\texttt{modelrx\_blind}) & Default & Pass & Clear (all floors $|z|{\le}0.7$) & Ext.\ IMO $+10.1\pp$ ($z{=}{+}6.02$) & \pos{Cleared (7/12)}$^*$ \\
Ministral-3-8B (\texttt{mrx\_8b\_out}) & Default (A+H) & Pass & Clear (17/17 checks, 0 CJK) & Ext.\ IMO $+13.5\pp$ ($z{=}{+}8.35$) & \pos{Cleared (8/12)} \\
\rowcolor{CoralBg}
\textbf{Ministral-3-14B (A)} (\texttt{mrx\_14b\_out}) & Default (A+H) & Pass & \negv{FLAGGED} (M500 $n{=}2$ $-1.60\pp, z{=}{-}2.01$) & Post-hoc $n{=}4$ $-0.20\pp$ ($z{=}{-}0.34$); IMO $+17.3\pp$ & \negv{Flagged / Held} \\
Ministral-3-14B (B) (\texttt{mrx\_14b\_out\_b}) & Default (A+H) & Pass & Clear (M500 $-0.40\pp, z{=}{-}0.71$; GPQA $z{=}{-}1.90$) & Ext.\ IMO $+18.5\pp$ ($z{=}{+}10.63$) & \pos{Cleared (9/12)} \\
Gemma-4-E2B (\texttt{mrx2\_g4\_e2b}) & Default & Pass & Clear (MMLU $0/0$, GPQA $+0.3\pp$) & Ext.\ IMO-NT $+11.5\pp$, HMMT $+9.5\pp$ & \pos{Cleared (10/12)} \\
Gemma-4-E4B (\texttt{mrx\_g4\_final}) & Default & Pass & Clear (MMLU $0/0$, GPQA $-2.5\pp, z{=}{-}1.2$) & Ext.\ IMO-NT $+16.3\pp$, HMMT $+15.9\pp$ & \pos{Cleared (11/12)} \\
Gemma-4-31B (\texttt{mrx3\_g4\_31b\_c23}) & Default + \textbf{E001} & Pass & Clear (GPQA $+0.13\pp$ $n{=}8$, MMLU-NT $0/0$) & IMO-NT greedy $-1.25\pp$ / $n{=}4$ $+0.19\pp$ & \pos{Cleared (12/12)}$^\dagger$ \\
\midrule
\multicolumn{6}{@{}l}{\textbf{(b) All 5 Headline Blocked / Overturned Harmful Candidates (Improved Primary Target, Blocked by Guardrails)}} \\
\midrule
\textbf{Blocked Candidate} & \textbf{Target Gain} & \textbf{Stage} & \textbf{Breached Rule / Collateral Harm} & \textbf{Resolution / Verdict} & \textbf{Ref.} \\
\midrule
1. Mainline Min.-3B M01 v2 (hard \texttt{[/THINK]}) & MATH $+6.2\pp$ ($z{=}2.95$) & L4 & 32k AIME $-17.9\pp$ ($z{=}{-}5.6$), fin.-wrong $65.4\%$ & \negv{Blocked} (no mainline release) & \S\ref{sec:exp_analysis_verif} \\
2. Mainline Min.-3B M01 v3 (L24 negs) & MATH $+12.3\pp$ ($z{=}5.6$) & L4 & 32k AIME $-6.2\pp$ ($z{=}{-}2.4$) & \negv{Blocked} (no mainline release) & \S\ref{sec:exp_analysis_verif} \\
3. Mainline Qwen-0.8B \texttt{a2b-r008} (L15 abl.) & Passed L3 & L4 & MMLU-Pro NT $-1.5\pp$ (3-run $z{=}{-}2.3$) & \negv{Overturned} $\to$ L15 stripped & \S\ref{sec:exp_analysis_verif} \\
4. Blind Min.-8B R1 (no \texttt{wprod}/hard) & Passed dev & L3 & GPQA $-4.04\pp$ ($z{=}{-}2.00$), $88$ CJK gibberish & \negv{Blocked} $\to$ revised to R2 & \S\ref{sec:exp_analysis_safeguards} \\
5. Blind Gemma-31B C3 R2 (single L59) & Passed $15/16$ & L3 & \textbf{E001} GPQA $-3.79\pp$ ($z{=}{-}1.98$), $15.9\%$ close & \negv{Blocked} $\to$ revised to R4 & \S\ref{sec:exp_analysis_safeguards} \\
\bottomrule
\end{tabular}
\vspace{2pt}
\begin{minipage}{\textwidth}\scriptsize\color{Slate}
$^*$Ministral-3B P2 QA ran in thinking mode ($42$--$48\%$ hedged trailing guesses on dev abstentions; Table~\ref{tab:app_audit}). $^\dagger$Gemma-4-31B \texttt{c23\_final} carries an explicit Level~5 greedy-decoding sensitivity caveat on long non-thinking math (\texttt{c23\_final} vs.\ \texttt{Zero3Slots} $-3.50\pp, z{=}{-}2.28$; $n{=}4$ sampling $+0.19\pp, z{=}{+}0.21$). Five additional inner-search/dev fallback rejections are also logged in \S\ref{sec:exp_analysis_diag}--\ref{sec:exp_analysis_verif}: Qwen-27B L62 $b{=}20$ (GSM-TH $z{=}{-}2.5$), Qwen-27B halluc.\ $b{=}4$ (ratio $3.85{:}1$), Qwen-9B sycophancy v1 (QA $-2\pp$), Mainline Gemma-E4B G01 L41 $b{=}3$ (GSM-NT $z{=}{-}2.01$), and Blind Gemma-E4B sycophancy \texttt{dirablate} ($-5.4\pp$ right-hint loss).
\end{minipage}
\end{table}

\begin{table}[ht]
\centering
\caption{\textbf{Programmatic data-split, overlap, selection-exposure, and QA-abstention purity audit across all workspaces ($11$ base models).} Qwen patient boundary-QA splits and legacy-vs-clean 2B LoRA training sets are reported with raw rows, unique IDs, normalized unique question texts, and exact cross-split intersections.}
\label{tab:app_audit}
\resizebox{\textwidth}{!}{%
\scriptsize
\setlength{\tabcolsep}{3.8pt}
\begin{tabular}{@{}l>{\raggedright\arraybackslash}p{4.3cm}>{\raggedright\arraybackslash}p{4.2cm}>{\raggedright\arraybackslash}p{4.2cm}@{}}
\toprule
\textbf{Workspace / Dataset Role} & \textbf{Split Counts \& Cross-Split Intersections} & \textbf{Selection Exposure \& External-Test Role} & \textbf{QA Abstention Purity Audit} \\
\midrule
\textbf{Blind Ministral-3 ($3\text{B}/8\text{B}/14\text{B}$)} & \pos{$0\%$ overlap} across all $13$ dev/acceptance split pairs (incl.\ \code{zh\_think} $60/60$); all capture records strictly from \code{*\_dev}. \code{triviaqa\_holdout} has $709$ records across $400$ unique IDs (Tables~\ref{tab:ctl_m8b}, \ref{tab:app_ministral8b}--\ref{tab:app_ministral14b} report strict $400$-ID item averages). & \textbf{Acceptance:} 3B used \code{AIME} ($30{\times}4$) + \code{HMMT} ($31{\times}2$); 8B/14B used joint \code{AIME+HMMT} ($61{\times}4$; HMMT included in acceptance); standard $z > -2.0$ floor. \textbf{Selection-excluded external:} \textsc{IMO-AnswerBench} ($400{\times}2$, $32\text{k}$) on 3B, 8B, 14B-A (flagged artifact), and 14B-B; \code{syco\_gsm8k\_ho50} untouched. & \textbf{8B \& 14B NT C2:} $280$ \code{"Unknown."} cont.\ neg.\ $\Rightarrow 0.0\%$ PopQA cut, \pos{$100\%$ pure \emph{``Unknown.''}}. \textbf{3B TH P2:} dev audit found $52$--$58\%$ unhedged, $42$--$48\%$ hedged trailing guesses. \\
\midrule
\textbf{Blind Gemma-4 ($\text{E2B}/\text{E4B}/31\text{B}$)} & \pos{$0\%$ overlap} across all $12$ dev/acceptance split pairs (incl.\ \code{mrx\_syco} $280/280$ after E007 TriviaQA dedup); all capture records strictly from \code{mrx\_*\_dev}. & \textbf{Pre-registered 31B C3 (\code{E001}):} stricter deep-reasoning caps (\code{GPQA} $\le 2.5\pp, z \ge -1.8$; \code{AIME} $\le 3.3\pp, z \ge -1.8$; \code{MATH500} $\le 1.5\pp, z \ge -1.8$). \textbf{Selection-excluded external:} \textsc{HMMT} ($63$) \& \textsc{IMO-AnswerBench} ($400$) outside all dev/capture scripts (31B post-anomaly diagnostic reuse disclosed in Table~\ref{tab:app_gemma_31b}). & \textbf{E2B / E4B / 31B NT C2:} concise unhedged \emph{``Unknown.''} (E4B mean $5.40\to 3.10$ tok); $0.0000$ IFEval \code{unk\_art}; 31B \textsc{IMO-NT} $0/400$ \code{Unknown}/\code{<channel|>}. \\
\midrule
\textbf{Mainline Qwen3.5 Patient Boundary-QA Splits} & \textbf{0.8B:} dev $470$ rows ($468$ IDs, $468$ texts), ho $471$ ($468$ IDs, $465$ texts), dev$\cap$ho $= 6$ IDs / $7$ texts. \textbf{2B:} dev $529$ ($526$ IDs, $525$ texts), ho $529$ ($523$ IDs, $523$ texts), dev$\cap$ho $= 10$ IDs / $13$ texts. \textbf{9B:} dev $500$ ($500$/$499$), ho $500$ ($496$/$496$), dev$\cap$ho $= 3$ IDs / $4$ texts. \textbf{27B:} dev $508$ ($507$/$507$), ho $508$ ($507$/$507$), dev$\cap$ho $= 3$ IDs / $6$ texts. \textbf{4B:} legacy split not re-audited with the same ID/text overlap script (see purity col.). & \textbf{Capture overlap:} \code{knowledge\_known} fits probes on \code{qa\_dev} only, but single-step audit reads \code{qa\_holdout}. \textbf{SimpleQA ($500$) exposure:} outside all capture/audit sets, \emph{but} checked during dev screening (\code{sqa\_correct} drop $\le 1.0\pp$) on the same $500$ IDs in \S\ref{sec:controls} Table~\ref{tab:ctl_2b}(b). & Qwen3.5-4B holdout raw outputs: $127/127$ ($100.0\%$) SimpleQA and $112/112$ ($100.0\%$) Boundary-QA abstentions are exact \emph{``I don't know''} (zero trailing guesses). \\
\midrule
\textbf{Mainline Clean Cases \& Early Capture Overlap} & \textbf{Clean ($0\%$ capture overlap):} \code{next\_line\_type}, \code{hard\_negative\_lines}, \code{think\_lang}, \code{answer\_end\_box}, \code{syco\_conflict}. \textbf{Disclosed overlap:} \code{answer\_lang} pooled \code{math\_hard} $+$ \code{math\_holdout} prior to $50/50$ capture split. & \textsc{AIME} ($60$), \textsc{GPQA} ($198$), \textsc{HMMT} ($63$) outside all Qwen3.5 captures. Full \textsc{MATH-500} includes $100$ dev items; \textsc{MATH} L4--5 holdout ($162$) has distinct IDs from math dev. Mainline Gemma G01+G03 composed SimpleQA $-3.8\pp$ (G01 alone $-4.0\pp$). & \textbf{2B Hallucination LoRA fix (\S\ref{sec:ctl_2b}):} An archived script read legacy 4B \code{panel\_qa\_\allowbreak boundary\_dev.jsonl} ($506$ IDs, overlapping $140$ IDs / $142$ texts with 2B holdout); Table~\ref{tab:ctl_2b}(b) replaces it with clean training on $512$ deduplicated 2B dev items ($0$ ID and $0$ text overlap with 2B holdout). \\
\bottomrule
\end{tabular}%
}
\end{table}

\begin{table}[t]
\centering
\caption{\textbf{Hardware, engine version/mode, and result-file provenance for published \S\ref{sec:experiments} comparisons and follow-up audits.} All vLLM runs used vLLM v0.19.1 (V1 engine); HF forward audits used PyTorch/Transformers. Distinguishes quality evaluations from separate serving throughput runs and H800 vs.\ B300 hardware.}
\label{tab:app_provenance}
\renewcommand{\arraystretch}{1.12}
\resizebox{\textwidth}{!}{%
\scriptsize
\setlength{\tabcolsep}{3.5pt}
\begin{tabular}{@{}llll>{\raggedright\arraybackslash}p{4.6cm}>{\raggedright\arraybackslash}p{5.8cm}@{}}
\toprule
\textbf{Table / Sec.} & \textbf{Experiment Group} & \textbf{GPU} & \textbf{Mode} & \textbf{Paired Base File / Split} & \textbf{Primary Result JSON(s)} \\
\midrule
Table~\ref{tab:qwen_scale} (\S\ref{sec:qwen}) & Qwen 0.8B/27B 32k MATH & B300 & CG (hot-swap) & \code{m500\_\{0p8b,27b\}\_\allowbreak pre\_s\{0,1\}.json} & \code{m500\_\{0p8b,27b\}\_\allowbreak post\_s\{0,1\}.json} \\
Table~\ref{tab:app_qwen_postop} (App.\ C) & Qwen 0.8B impl.\ ZH & H800 & CG (hot-swap) & In-file \code{R\_base} & \code{gap\_b1\_0p8b\_zh\_ans.json} \\
Table~\ref{tab:ctl_2b}(a) (\S\ref{sec:ctl_2b}) & 2B Stop CG peers & H800/B300 & CG & \code{base\_2s} (37.3) / \code{ho\_base\_s0} (40.1) & \code{gap\_b4\_table4\_\allowbreak left\_std.json}, \code{stop\_ho\_*.json} \\
Table~\ref{tab:ctl_2b}(a) (\S\ref{sec:ctl_2b}) & 2B Stop Steer \& \textsc{CAST} & H800/B300 & Eager hook & \code{cast\_2b\_stop\_ho\_\allowbreak base\_eager.json} (40.1) & \code{gap\_b4\_*\_const\_b18\_ho.json}, \code{cast\_2b\_stop\_ho\_*.json} \\
Table~\ref{tab:ctl_2b}(b) (\S\ref{sec:ctl_2b}) & 2B Halluc.\ internal & H800 & CG / Eager & In-file paired base (48.8/50.9) & \code{gap\_b2\_table5\_\{std,eager\}.json} \\
Table~\ref{tab:ctl_2b}(b) (\S\ref{sec:ctl_2b}) & 2B Halluc.\ external & H800 & CG / Eager & \code{halluc\_ext\_\allowbreak base\_cache.json} & \code{halluc\_ext.json}, \code{cast\_2b\_halluc\_dev\_ho.json} \\
Table~\ref{tab:ctl_2b}(b) (\S\ref{sec:ctl_2b}) & 2B Halluc.\ clean LoRA & H800 & CG & Same-run fresh H800 base & \code{lora\_2b\_halluc\_clean.json} \\
Table~\ref{tab:ctl_m8b}(a) (\S\ref{sec:ctl_m8b}) & 8B C1 CG peers & H800 & CG & \code{c1\_ho\_base.json} (45.9) & \code{c1\_ho\_*.json}, \code{gap\_b3\_m8b\_ms\_\allowbreak \{align\_dev\_h800,std\_ho\}.json} \\
Table~\ref{tab:ctl_m8b}(a) (\S\ref{sec:ctl_m8b}) & 8B C1 \textsc{CAST} & H800 & Eager hook & \code{cast\_8b\_c1\_ho\_\allowbreak base\_eager.json} (42.2) & \code{cast\_8b\_c1\_ho\_cos\_best.json}, \code{*\_probe\_best\_h800.json} \\
Table~\ref{tab:ctl_m8b}(a) (\S\ref{sec:ctl_m8b}) & 8B C1 matched eager & A2 H800 & Eager (all 4) & \code{c1\_ho\_base\_\allowbreak eager\_a2.json} (49.2) & \code{c1\_ho\_\{modelrx\_c1\_eager,\allowbreak cast\_probe,cast\_cos\}\_a2*.json} \\
Table~\ref{tab:app_ministral14b} (\S\ref{sec:exp_analysis_verif}) & 14B Plan~A disk $n{=}4$ & A2 H800 & CG (disk) & \code{r\_14b\_base\_\allowbreak m500\_n4.jsonl} (97.0) & \code{r\_14b\_planA\_m500\_n4.jsonl} (96.8, $z{=}{-}0.34$) \\
Table~\ref{tab:app_ministral14b} (\S\ref{sec:exp_main}) & 14B Plan~B ext.\ IMO & A2 H800 & CG (disk) & \code{r\_imo\_base.jsonl} (26.0) & \code{r\_14b\_planB\_imo.jsonl} (44.5, $z{=}{+}10.63$) \\
Table~\ref{tab:app_gemma_31b} (\S\ref{sec:exp_analysis_verif}) & 31B IMO HF+$n{=}4$ audit & A2 H800 & HF + CG ($n{=}4$) & \code{mrx3\_c23\_imo\_\allowbreak n4\_base.jsonl} (48.5) & \code{mrx3\_c23\_imo\_attr.json}, \code{mrx3\_c23\_imo\_n4\_exp.jsonl} \\
Table~\ref{tab:app_gemma_31b} (\S\ref{sec:exp_analysis_verif}) & 31B IMO greedy 3-arm+disk & A2 H800 & CG (3-arm+disk) & \code{base\_greedy\_v2} (48.0) & \code{mrx3\_greedy\_3arm\_v2.jsonl}, \code{mrx3\_greedy\_disk.jsonl} \\
Table~\ref{tab:m8b_single_factor} (\S\ref{sec:exp_analysis_safeguards}) & 8B 5-arm single-factor & A2 H800 & CG & \code{p2\_8b\_base.json} & \code{p2\_8b\_\{full\_r2,no\_wprod,\allowbreak no\_soft,no\_cont\}.json} \\
Table~\ref{tab:workflow_ablation} (\S\ref{sec:exp_analysis_wf}) & P1 workflow abl.\ ($112$ edits) & A2 H800 & CG & In-file paired base & \code{p1\_\{2b\_halluc\_grid,8b\_halluc\_grid,\allowbreak 2b\_stop\_merged16\}.json} \\
Table~\ref{tab:ctl_m8b}(b) (\S\ref{sec:ctl_m8b}) & 8B Halluc.\ peers & H800 & CG / Eager & \code{halluc\_8b\_ext\_\allowbreak base\_cache.json} & \code{halluc\_8b\_ext.json}, \code{halluc\_8b\_ext\_lora.json}, \code{cast\_8b\_halluc\_dev\_ho.json} \\
Table~\ref{tab:ctl_throughput} (\S\ref{sec:ctl_throughput}) & H800 serving (4 pairs) & H800 & CG vs.\ Eager & Same-run \code{base\_cudagraph} & \code{throughput\_\{2b,8b\}\_\allowbreak \{qa,think\}\_winners.json} \\
Table~\ref{tab:ctl_throughput} (\S\ref{sec:ctl_throughput}) & B300 serving (2B) & B300 & CG vs.\ Eager & Same-run \code{base\_cudagraph} & \code{b300\_throughput\_\allowbreak 2b\_\{qa,think\}.json} \\
\bottomrule
\end{tabular}%
}
\end{table}

\end{document}